\documentclass[11pt]{article}

\usepackage[letterpaper,margin=1in]{geometry}
\usepackage{amsmath,amssymb,amsthm,mathtools,bm}
\usepackage{graphicx,xcolor,booktabs,array,flafter}
\usepackage{tikz}
\usetikzlibrary{positioning,calc,arrows.meta,decorations.pathreplacing}
\usepackage{microtype}
\RequirePackage[numbers,sort&compress]{natbib}
\usepackage{titletoc}
\usepackage{hyperref}
\usepackage{colortbl}
\usepackage[capitalize,noabbrev,nameinlink]{cleveref}
\usepackage{url}

\hypersetup{
  colorlinks=true,
  linkcolor=blue!55!black,
  citecolor=blue!55!black,
  urlcolor=blue!55!black,
  pdfauthor={Anonymous Authors},
  pdftitle={Pure Differential Privacy for Vertically Distributed Covariance Estimation}
}
\newtheorem{theorem}{Theorem}[section]
\newtheorem{lemma}[theorem]{Lemma}
\newtheorem{proposition}[theorem]{Proposition}
\newtheorem{corollary}[theorem]{Corollary}
\newtheorem{fact}[theorem]{Fact}
\theoremstyle{definition}
\newtheorem{definition}[theorem]{Definition}
\theoremstyle{remark}
\newtheorem{remark}[theorem]{Remark}

\crefname{theorem}{Theorem}{Theorems}
\crefname{lemma}{Lemma}{Lemmas}
\crefname{proposition}{Proposition}{Propositions}
\crefname{corollary}{Corollary}{Corollaries}
\crefname{definition}{Definition}{Definitions}
\crefname{remark}{Remark}{Remarks}
\newcommand{\wtO}{\widetilde O}
\newcommand{\R}{\mathbb R}
\newcommand{\E}{\mathbb E}
\newcommand{\PP}{\mathbb P}
\newcommand{\Prob}{\mathbb P}

\newcommand{\op}{\mathrm{op}}
\newcommand{\TV}{\operatorname{TV}}
\newcommand{\KL}{\operatorname{D}}
\newcommand{\Cov}{\operatorname{Cov}}
\newcommand{\Var}{\operatorname{Var}}
\newcommand{\Dist}{\mathcal L}

\newcommand{\tr}{\operatorname{tr}}

\newcommand{\F}{\mathcal F_{\sigma}}
\newcommand{\G}{\mathcal G_{\sigma}}
\newcommand{\HW}{\mathcal H_{\sigma,h}}
\newcommand{\cK}{\mathcal K}
\newcommand{\Ssym}{\mathbb S}
\newcommand{\Ksig}{\mathcal K_\sigma}
\newcommand{\Risk}{\mathcal R_v}
\newcommand{\epsX}{\varepsilon_X}
\newcommand{\epsY}{\varepsilon_Y}

\newcommand{\raw}{\mathrm{raw}}
\newcommand{\vol}{\mathrm{vol}}

\newcommand{\rate}{\sqrt{\frac d m}+\sqrt{\frac{dp}{m\epsX^2}}+\sqrt{\frac{dq}{m\epsY^2}}}
\newcommand{\qgem}{$\mathsf{Q\text{-}GEM}$}
\DeclareMathOperator{\diag}{diag}
\allowdisplaybreaks[1]

\DeclareMathOperator{\clip}{Clip}
\DeclareMathOperator{\Proj}{Proj}

\newcommand{\opnorm}[1]{\left\| #1 \right\|_{\mathrm{op}}}

\title{
Tight Bounds for Vertically Distributed Differentially Private Covariance Estimation via a Quasi-Gaussian Exponential Mechanism
}
\author{Raoof Zare Moayedi, Mohammad Hossein Yassaee, Paniz Halvachi and Amir Najafi\thanks{Raoof Z. Moayedi is with Department of Mathematical Sciences, Sharif University of Technology (SUT).
Mohammad H. Yassaee is with the Department of Electrical Engineering, SUT. Paniz Halvachi was with the department of Computer Engineering, SUT. She is now with the school of School of Informatics, the university of Edinburgh.
Amir Najafi is with the department of Computer Engineering, SUT.
 }}

\begin{document}
\maketitle

\begin{abstract}
The standard Gaussian mechanism does not satisfy pure differential
privacy (DP), while Laplace mechanisms can incur substantial error
in high dimensions. We introduce the Quasi-Gaussian Exponential
Mechanism (\qgem), which satisfies pure DP for every input by
clipping individual alignment scores. 
\qgem {\em statistically} simulates the Gaussian mechanism in the sense that, for independent centered
sub-Gaussian observations, its conditional output law is close
in total variation to that of the Gaussian mechanism, on average over the data.
This shows that \qgem inherits the statistical benefits of the Gaussian mechanism while preserving pure DP.

We apply \qgem~to two covariance estimation problems. For vertically
partitioned sub-Gaussian data with feature dimensions $p$ and $q$ and
privacy budgets $\varepsilon_X$ and $\varepsilon_Y$, we establish
the minimax sample complexity
$\widetilde\Theta\left(\frac{d}{\alpha^2}
(\frac{p}{\varepsilon_X^2}+\frac{q}{\varepsilon_Y^2})\right)$
for normalized expected operator-norm error $\alpha$, where $d=p+q$. 
In the centralized setting, localized \qgem~achieves sample complexity
$\widetilde \Theta(d/\alpha^2+d^{3/2}/(\alpha\varepsilon)+d^2/\varepsilon)$
for Hanson--Wright data, whereas
$\widetilde\Theta(d/\alpha^2+d^2/(\alpha\varepsilon))$ samples are necessary 
over the general sub-Gaussian class.   In comparison, for an equal privacy budget, our vertical sample complexity is reduced to $\widetilde\Theta\left(\frac{d^2}{(\alpha\varepsilon)^2}\right)$, which is strictly larger than the sample complexity of centralized covariance estimation even for the broader class of sub-Gaussian data. We prove the tightness of the results in the vertical setting by utilizing a conditional strong data processing inequality for certain mixed Gaussian channel  to find bounds matching the upper bounds up to logarithmic factors.

\end{abstract}
\clearpage
\newcommand{\Anote}[1]{\color{blue}~Amir:~#1~\color{black}}
\setcounter{tocdepth}{2}
\tableofcontents
\clearpage

\section{Introduction}
\label{sec:intro}
Covariance matrices are widely used in principal component analysis,
canonical correlation analysis, whitening, and Gaussian modeling
\cite{koltchinskii2017concentration,vershynin2018high}.
In the classical setup, a statistician observes $m$ independent
records $Z_1,\dots,Z_m$ drawn from an unknown distribution on
$\mathbb{R}^d$ and seeks an estimator $\widehat{\Sigma}$ of the
population covariance matrix $\Sigma=\operatorname{Cov}(Z)$
with small operator-norm error
$\|\widehat{\Sigma}-\Sigma\|_{\mathrm{op}}$.
For directionally $\sigma$-sub-Gaussian data (every projection
onto a unit vector is $\sigma$-sub-Gaussian) and $m\gtrsim d$,
the empirical covariance achieves expected error
$O(\sigma^2\sqrt{d/m})$, and this rate is minimax optimal
over this class.
We study how this problem changes when the records are sensitive
and must be protected by pure differential privacy (DP), both
when a single curator observes the full records and when the
records are vertically partitioned across parties.

\begin{figure}[t]
\centering
\resizebox{0.92\linewidth}{!}{
\begin{tikzpicture}[
    font=\normalsize,
    >=Stealth,
    node distance=0.55cm and 0.75cm,
    party/.style={
        draw,
        rounded corners=6pt,
        minimum width=2.55cm,
        minimum height=0.70cm,
        align=center,
        fill=blue!5
    },
    mech/.style={
        draw,
        rounded corners=6pt,
        minimum width=2.15cm,
        minimum height=0.80cm,
        align=center,
        fill=orange!8
    },
    transcript/.style={
        draw,
        rounded corners=6pt,
        minimum width=1.25cm,
        minimum height=0.55cm,
        align=center,
        fill=gray!5
    },
    analyst/.style={
        draw,
        rounded corners=6pt,
        minimum width=3.00cm,
        minimum height=1.00cm,
        align=center,
        fill=green!8
    },
    arrow/.style={->,thick}
]

\node[align=center] (lefttext) at (0,0)
    {same matched records\\disjoint feature sets};

\node[party,right=1.05cm of lefttext,yshift=0.45cm] (Xparty)
    {\(X\)-party: \(X^m\)};

\node[party,below=0.35cm of Xparty] (Yparty)
    {\(Y\)-party: \(Y^m\)};

\draw[
    decorate,
    decoration={brace,amplitude=5pt,mirror},
    thick
]
    ($(Xparty.west)+(-0.18,0.36)$) --
    ($(Yparty.west)+(-0.18,-0.36)$);

\node[mech,right=0.75cm of Xparty] (MX)
    {\(M_X\)\\[-2pt]\(\varepsilon_X\)-pure DP};

\node[mech,right=0.75cm of Yparty] (MY)
    {\(M_Y\)\\[-2pt]\(\varepsilon_Y\)-pure DP};

\node[transcript,right=0.55cm of MX] (TX)
    {\(T_X\)};

\node[transcript,right=0.55cm of MY] (TY)
    {\(T_Y\)};

\coordinate (midT) at ($(TX.east)!0.5!(TY.east)$);

\node[analyst,right=0.75cm of midT] (analyst)
    {analyst\\[-1pt]
     \(\widehat{\Sigma}=\widehat{\Sigma}(T_X,T_Y)\)};

\coordinate (analystX) at ($(analyst.west)+(0,0.27)$);
\coordinate (analystY) at ($(analyst.west)+(0,-0.27)$);

\draw[arrow] (Xparty) -- (MX);
\draw[arrow] (Yparty) -- (MY);
\draw[arrow] (MX) -- (TX);
\draw[arrow] (MY) -- (TY);
\draw[arrow] (TX.east) -- (analystX);
\draw[arrow] (TY.east) -- (analystY);

\end{tikzpicture}
}
\caption{Vertically partitioned setting. The two parties hold
disjoint feature sets of the same $m$ matched records.
They send local messages $T_X\sim M_X(\cdot\mid X^m)$ and
$T_Y\sim M_Y(\cdot\mid Y^m)$, where $M_X$ and $M_Y$ satisfy
pure DP with privacy budgets $\varepsilon_X$ and
$\varepsilon_Y$, respectively. The analyst estimates the
covariance matrix $\Sigma$ from $(T_X,T_Y)$ alone.}
\label{fig:vertical-model}
\end{figure}
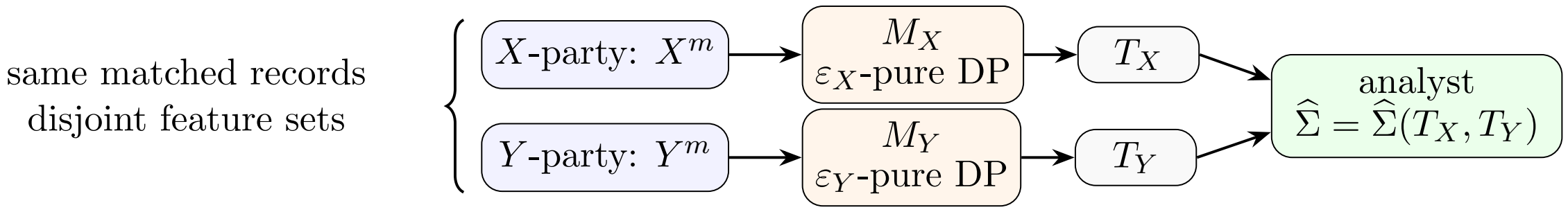

In the vertically partitioned setting, two parties hold data about
the same $m$ individuals, matched by a public index: the $X$-party
observes $X_i\in\mathbb{R}^p$ and the $Y$-party observes
$Y_i\in\mathbb{R}^q$ for $i=1,\dots,m$, so a full record is
$Z_i=(X_i,Y_i)\in\mathbb{R}^d$ with $d=p+q$.
For example, one clinic may hold blood-test results and another imaging measurements for the same patients, or one platform may hold browsing histories and another purchase records for the same users.
The covariance matrix has the block form
\[
\Sigma=
\begin{pmatrix}
\Sigma_{XX} & \Sigma_{XY}\\
\Sigma_{XY}^\top & \Sigma_{YY}
\end{pmatrix},
\qquad
\Sigma_{XY}=\E[(X-\E X)(Y-\E Y)^\top].
\]
The cross-covariance block $\Sigma_{XY}$ depends on the joint
distribution of $X$ and $Y$. Since neither party can form the
cross-products $X_iY_i^\top$ from its own table alone, estimating
this block requires combining information from both parties.
Each party sends one local message to the analyst, computed
solely from its own table using independent private randomness.
Each party releases one private message computed from its own table
alone: $T_X$ for the $X$-party and $T_Y$ for the $Y$-party.
Each message satisfies pure DP under replacement of one local record,
with privacy budget $\varepsilon_X$ for the $X$-party and
$\varepsilon_Y$ for the $Y$-party
\citep{dwork2006calibrating}. The analyst estimates $\Sigma$
from $(T_X,T_Y)$ alone, as illustrated in \cref{fig:vertical-model}.

Pure $\varepsilon$-DP requires that, for every pair of datasets
differing in one record, the probabilities of any output event
differ by at most a multiplicative factor of $e^\varepsilon$.
This guarantee must hold for all input datasets, including those
that are unlikely under the statistical model. Unlike approximate
$(\varepsilon,\delta)$-DP, pure DP allows no additive slack
$\delta$. For standard additive-noise mechanisms, the noise scale
depends on the sensitivity of the statistic, namely the largest
change in the statistic when one record is replaced.

The classical Gaussian mechanism calibrates noise to the
$\ell_2$ sensitivity and achieves approximate DP
\citep[Appendix~A]{dwork2014algorithmic}. When replacing a record
changes the statistic, the corresponding output distributions
are Gaussian with distinct means. For any finite positive noise
variance, their likelihood ratio becomes arbitrarily large in
the tails. Increasing the noise variance makes the tail events
that violate the pure-DP bound rarer, but cannot eliminate them.
Approximate DP can accommodate these events through its additive
slack $\delta$, whereas pure DP cannot.

A common alternative under pure DP is the entrywise Laplace
mechanism, which adds noise with exponential tails calibrated to
the $\ell_1$ sensitivity. For a scalar statistic, the $\ell_1$ and
$\ell_2$ sensitivities coincide, whereas for an $r$-dimensional
statistic, the former can be as large as $\sqrt{r}$ times the latter.
For a $d\times d$ matrix released entrywise, the vectorized statistic
has dimension $r=d^2$, and this factor can be as large as $d$.
Such dimension-dependent noise costs can substantially increase
the sample complexity of covariance estimation, as illustrated
by the Laplace baseline in \cref{app:baselines}.

\begin{center}
\emph{Can we get the statistical benefits of Gaussian noise under pure differential privacy?}
\end{center}

To answer this question, we introduce the Quasi-Gaussian
Exponential Mechanism (\qgem), a pure-DP mechanism that approximates
an ideal Gaussian release. The idea is easiest to describe for a
batch of $b$ records represented by vectors
$W_1,\dots,W_b\in\mathbb{R}^r$, and we write
$S_W=\sum_{i=1}^b W_i$. The ideal Gaussian release is
$\widetilde U=cS_W+\xi$, where $c>0$ is public and
$\xi\sim N(0,I_r)$ is independent of the data.
Its conditional density can be written as
\[
 f_{\widetilde U\mid W}(u)
 \ \propto\
 \underbrace{e^{-\|u\|_2^2/2}}_{\text{Gaussian base density}}\;
 \prod_{i=1}^b
 \underbrace{e^{c\langle u,W_i\rangle}}_{\text{record }i\text{'s contribution}}.
\]
Each factor favors candidate outputs $u$ aligned with $W_i$.
However, replacing one record can change its contribution
by an arbitrarily large amount, leading to unbounded likelihood
ratios.

\qgem~keeps this form while bounding each record's contribution.
It restricts candidate outputs to a public ball
$\{\|u\|_2\le H\}$ and clips each alignment $\langle u,W_i\rangle$
to $[-T,T]$ for a public threshold $T$. The radius $H$ is
calibrated as in \eqref{eq:Hc}.
Replacing one record changes the ratio of the unnormalized
densities by at most $e^{2cT}$. The normalizing constants
contribute at most another factor of $e^{2cT}$. Hence, choosing
$c=\varepsilon/(4T)$ ensures pure $\varepsilon$-DP for every
input dataset.

The statistical advantage comes from clipping the alignment
$\langle u,W_i\rangle$ rather than the record itself.
For centered, directionally $\sigma$-sub-Gaussian records
and a fixed candidate $u$ in the output ball, the alignment
has sub-Gaussian parameter at most $\sigma H$. By contrast,
a bound based on the record norm, which can be of order
$\sigma\sqrt r$, gives an alignment bound of order
$\sigma H\sqrt r$. Clipping the alignment thus permits a
smaller threshold and a larger coefficient $c$, improving
the signal relative to the Gaussian noise.

We show that, for independent centered sub-Gaussian records,
the conditional output law of \qgem~is close in total variation
to that of the ideal Gaussian release, on average over the data
(\cref{subsec:qgem}). This allows us to analyze the estimator
under the ideal Gaussian release and transfer its error
guarantees to the private estimator (\cref{sec:estimator}).
\qgem~is the basis of our main upper bounds in both the
vertically partitioned and centralized settings.
The same clipping principle can also be applied to other
additive per-record scores when suitable concentration bounds
are available for their alignments.

In the centralized setting, the alignment scores involve quadratic
forms. For centered $Z$, these take the form
$\langle ZZ^\top,B\rangle=Z^\top BZ$.
Directional sub-Gaussianity controls linear functionals, but does not
in general guarantee sharp concentration of these quadratic forms.
The Hanson--Wright condition (\cref{def:hw}) provides this additional
concentration through the Gaussian-type tail bound
\[
\Pr\{|Z^\top BZ-\operatorname{tr}(\Sigma B)|\ge t\}
\lesssim
\exp\left(-c\min\left\{
\frac{t^2}{\sigma^4\|B\|_F^2},
\frac{t}{\sigma^2\|B\|_{\mathrm{op}}}
\right\}\right)
\]
for every nonzero symmetric matrix $B$ and $t>0$.

For suitable constants, the Hanson--Wright class is strictly larger
than the Gaussian class. It includes Gaussian vectors, linear images
of vectors with independent, centered sub-Gaussian coordinates
\cite{Rudelson2013}, and vectors satisfying the convex concentration
property \cite[Theorem~2.3]{Adamczak2015}, such as points drawn
uniformly from solid ellipsoids.

Under pure DP and operator-norm loss, this stronger concentration
allows localized \qgem~to achieve the privacy terms
$d^{3/2}/(\alpha\epsilon)+d^2/\epsilon$, up to logarithmic factors
(\cref{thm:lqgem-operator}), whereas a privacy term of order
$d^2/(\alpha\epsilon)$ is necessary over the general sub-Gaussian
class (\cref{Thm:central-pure-minimax}).
This explains the separation in \cref{tab:sample-complexity}
in suitable accuracy regimes. The improvement comes from
quadratic-form concentration rather than Gaussianity itself.

\begin{table}[!htb]
\centering
\small
\setlength{\belowcaptionskip}{5pt}
\caption{{\bf Sample complexity of differentially private covariance estimation: centralized versus vertically partitioned data.} In the centralized setting, under pure DP and operator-norm loss, general sub-Gaussian covariance estimation is harder than Gaussian covariance estimation in the high-accuracy regime. Requiring separate pure DP for vertically partitioned data can make even Gaussian estimation harder than centralized estimation over the general sub-Gaussian class. This gap persists when one party holds all but one coordinate. For a balanced split, switching from operator-norm to Frobenius-norm loss increases the dimension dependence from quadratic to cubic, up to logarithmic factors. The table also includes scalar correlation estimation for \(p=q=1\). Here \(d=p+q\), \(\alpha\) is the target error, \(\varepsilon\) is the privacy parameter, and tildes suppress logarithmic factors.
}
\label{tab:sample-complexity}
\setlength{\tabcolsep}{3pt}
\renewcommand{\arraystretch}{1.15}
\begin{tabular}{|@{}
>{\raggedright\arraybackslash}p{\dimexpr.150\linewidth-2\tabcolsep\relax}|
>{\raggedright\arraybackslash}p{\dimexpr.155\linewidth-2\tabcolsep\relax}
>{\raggedright\arraybackslash}p{\dimexpr.150\linewidth-2\tabcolsep\relax}
>{\raggedright\arraybackslash}p{\dimexpr.130\linewidth-2\tabcolsep\relax}
>{\raggedright\arraybackslash}p{\dimexpr.105\linewidth-2\tabcolsep\relax}
>{\raggedright\arraybackslash}p{.210\linewidth}|@{}}
\toprule \hline
\textbf{Paper}
& \textbf{Setting}&\textbf{Class}
& \textbf{Privacy }
& \textbf{Loss}
& \textbf{Sample complexity}
\\ \hline

Folklore
& Centralized & Sub-Gaussian
&None & Operator
& $\Theta\!\left(d/\alpha^2\right)$
\\[2pt]\hline
\cite{kamath2019learning}
& Centralized & Gaussian&
Concentrated  &  Frobenius
& $\widetilde O\!\left(\dfrac{d^2}{\alpha^2}
  +\dfrac{d^2}{\alpha\varepsilon}\right)$
\\[2pt]\hline
\cite{bun2019private}\hrule \cite{hopkins2023robustness}&Centralized&Gaussian&Pure& Frobenius&$\widetilde O\!\left(\dfrac{d^2}{\alpha^2}
  +\dfrac{d^2}{\alpha\varepsilon}\right)$
\\[2pt]\hline
\cite{kamath2022lower}
& Centralized & Gaussian&Approximate& Operator
& $\Omega\!\left(\dfrac{d^{3/2}}{\alpha\varepsilon}\right)$,
  $\alpha\lesssim d^{-1/2}$
\\[2pt]\hline
\cite{narayanan2023lower}
& Centralized &Gaussian&  Approximate &  Operator
& $\widetilde\Omega\!\left(\dfrac d{\alpha^2}
  +\dfrac{d^{3/2}}{\alpha\varepsilon}\right)$
  \\[2pt]\hline
  \cite{portella2025lower}
& Centralized &Gaussian&  Approximate &  Frobenius
& $\widetilde\Omega\!\left(\dfrac {d^2}{\alpha^2}
  +\dfrac{d^{2}}{\alpha\varepsilon}\right)$
  \\[2pt]\hline
\cite{brown2023affine}
& Centralized &Sub-Gaussian&  Approximate &  Operator
& $\widetilde O\!\left(\dfrac d{\alpha^2}
  +\dfrac{d^{3/2}}{\alpha\varepsilon}\right)$
\\[2pt]\hline
\cite{dorsi2026pure}
 & Centralized & Bounded& Pure & Operator
 & $\Theta\!\left(\dfrac{d^2}{\alpha^2}+\dfrac {d^2}{\alpha\varepsilon}\right)$
\\[2pt]

\hline
\cref{Thm:central-pure-minimax}
& Centralized
&Sub-Gaussian& 
   Pure 
& Operator
& $\Omega\!\left(\dfrac{d}{\alpha^2}+
  \dfrac{d^2}{\alpha\varepsilon}\right)$
\\[2pt]

\hline 

\cref{thm:lqgem-operator}
& Centralized
&{ Hanson-Wright}& 
   Pure 
& Operator
& $\widetilde O\!\left(\dfrac{d}{\alpha^2}+
  \dfrac{d^{3/2}}{\alpha\varepsilon}+\dfrac{d^2}{\varepsilon}\right)$

\\[2pt]\hline\hline
\cite{chakraborty2025correlation}
& Vertical\newline$p=q=1$&
& Approximate\newline (Separately)
& \--
& $\widetilde\Theta\!\left(
    \dfrac1{\alpha^2\varepsilon^2}\right)$
\\
\hline

\cref{cor:operator-vertical-sc}
& Vertical,\newline
  (Arbitrarily) 
&Sub-\newline Gaussian& 
   Pure (Separately)
& Operator
& $\widetilde\Theta\!\left(
  \dfrac{d^2}{\alpha^2\varepsilon^2}\right)$

\\
\hline 

\cref{rem:vertical}
& Vertical,\newline
  (Balanced,$p=q=d/2$)
&(Sub-)\newline Gaussian& 
   Pure (Separately)
& Frobenius
& $\widetilde\Theta\!\left(
  \dfrac{d^3}{\alpha^2\varepsilon^2}\right)$
\\ \hline
\bottomrule
\end{tabular}
\par\vspace{4pt}
\begin{minipage}{\linewidth}
\footnotesize\raggedright

\smallskip
\textsuperscript{$\dagger$}Noninteractive scalar correlation with RMSE
at most $\alpha$; normalized Gaussian or fixed-tail sub-Gaussian data;
$\varepsilon_X=\varepsilon_Y=\varepsilon$.
\end{minipage}
\end{table}

\paragraph{Main results.}
In the vertically partitioned setting, we obtain matching upper and
lower bounds for the minimax expected operator-norm risk over the
class $\F$ of directionally $\sigma$-sub-Gaussian distributions.
For privacy budgets $0<\epsilon_X,\epsilon_Y\leq 1$,
\begin{equation}
\label{eq:intro-rate}
\inf_{M_X,M_Y,\widehat{\Sigma}}\;\sup_{P\in\F}\;
\mathbb{E}_P\,\|\widehat{\Sigma}(T_X,T_Y)-\Sigma\|_{\mathrm{op}}
\;=\;
\widetilde{\Theta}\!\left(
\sigma^{2}\,\Big(1\wedge\sqrt{\tfrac{d}{m}}
\big(1+\tfrac{\sqrt{p}}{\epsilon_X}
+\tfrac{\sqrt{q}}{\epsilon_Y}\big)\Big)\right).
\end{equation}
Here $\Sigma$ denotes the covariance matrix of $P$, and the infimum
ranges over admissible local mechanisms satisfying their respective
pure-DP guarantees and estimators based on their messages.
The upper bound follows from the Q-GEM estimator of \cref{thm:upper},
and the matching lower bound from \cref{thm:lower}.
The notation $\widetilde{\Theta}$ suppresses logarithmic factors.

Consequently, for sufficiently small $\alpha>0$, the sample complexity
for achieving worst-case expected operator-norm error at most
$\alpha\sigma^2$ is
$m=\widetilde{\Theta}\!\big(\tfrac{d}{\alpha^2}
\big(1+\tfrac{p}{\epsilon_X^2}+\tfrac{q}{\epsilon_Y^2}\big)\big)$.
With equal budgets $\epsilon_X=\epsilon_Y=\epsilon$, this becomes
$\widetilde{\Theta}(d^2/(\alpha\epsilon)^2)$.
\cref{tab:sample-complexity} summarizes our bounds together with
related results from the literature. Two comparisons are particularly
useful.

\begin{itemize}
\item
In the centralized pure-DP setting, our Hanson--Wright upper bound
$\widetilde{O}(d/\alpha^2+d^{3/2}/(\alpha\epsilon)+d^{2}/\epsilon)$
is smaller, in suitable high-accuracy regimes, than the lower bound
$\Omega(d/\alpha^2+d^{2}/(\alpha\epsilon))$
over the general sub-Gaussian class.
This establishes a separation between general sub-Gaussian data
and Gaussian data under pure DP.

\item
Even for Gaussian data, separate record-level pure DP in the
vertically partitioned setting can increase the sample complexity
relative to the centralized setting.
For Frobenius-norm loss, the dimension dependence increases from
quadratic to cubic for a balanced split, with fixed accuracy and
equal, fixed privacy budgets.
For operator-norm loss, the centralized sample complexity over the
general sub-Gaussian class is
$\widetilde\Theta(d/\alpha^2+d^2/(\alpha\varepsilon))$,
whereas the vertical sample complexity over Gaussian data is
$\widetilde\Theta(d^2/(\alpha\varepsilon)^2)$.
The latter can be larger even when $p=1$ and $q=d-1$.
\end{itemize}

\paragraph{Proof overview.}
For the upper bound, our estimator uses products of matched batch sums
to estimate the cross-covariance. For a batch $I\subseteq[m]$ of size $B$,
let $S_X=\sum_{i\in I}X_i$ and $S_Y=\sum_{i\in I}Y_i$.
Records are independent and centered\footnote{For simplicity, we assume
here that the data are centered.}, so cross-terms between different
records vanish in expectation and $\E[S_XS_Y^\top]=B\,\Sigma_{XY}$.
Choosing the batch size involves a trade-off: summing all records in
a single batch leaves only one normalized product, whose fluctuation
does not in general shrink as $m$ grows, while per-record releases
carry too much noise in each product. Disjoint matched batches provide
many independent products while allowing each release to aggregate
many records. Each party therefore privatizes its batch sums, and
the same identity holds when independent centered Gaussian noise
is added:
\[
 \E\!\left[\frac{\widetilde U\widetilde V^\top}{Bc_Xc_Y}\right]
 =\Sigma_{XY},
 \qquad
 \widetilde U=c_XS_X+\xi_X,\ \ \widetilde V=c_YS_Y+\xi_Y,
\]
where the Gaussian noises are independent of each other and of the data.
Q-GEM supplies pure-DP releases that are close in total variation
to these ideal Gaussian releases, on average over the data.
The analyst averages the rescaled products of the private releases;
the diagonal blocks are estimated analogously after subtracting
the known Gaussian noise covariance. A record replacement affects
at most one batch per party, so each message satisfies pure DP
at its own budget.

The main difference from the Laplace baseline is the batch size
needed to keep the normalized noise at the data scale.
For an $r$-dimensional Q-GEM release on a batch of size $b$,
the coefficient is $c\approx\varepsilon/(\sigma H)$ and the output
ball has radius $H\approx\sqrt r+\varepsilon\sqrt b$, suppressing
logarithmic factors. After rescaling to a normalized batch sum,
the Gaussian noise in the ideal release has standard deviation
of order $\sigma(1+\sqrt r/(\varepsilon\sqrt b))$ per direction.
Thus, batches of size $b\gtrsim r/\varepsilon^2$ suffice to keep
the normalized noise at the data scale $\sigma$, up to logarithmic
factors. In the spherical Laplace baseline, clipping records at a
norm of order $\sigma\sqrt r$ gives normalized noise variance of
order $r^2\sigma^2/(b\varepsilon^2)$ per direction, requiring
$b\gtrsim r^2/\varepsilon^2$ up to logarithmic factors
(\cref{le:overall,app:baselines}).
For fixed $m$, smaller batches leave more independent products
to average, which accounts for the improved sample complexity.

For the lower bound, we construct centered Gaussian distributions
with covariance matrices of the form
\[
\Gamma=\frac{\tau^2}{2}
\begin{pmatrix}
I_p & \delta C\\
\delta C^\top & I_q
\end{pmatrix},
\qquad \|C\|_{\mathrm{op}}\leq 1,
\]
where $\tau^2$ is a fixed multiple of $\sigma^2$ and
$0<\delta\leq 1/2$. For the operator-norm lower bound, we take
$C=ab^\top$, where $a\in\mathbb{R}^p$ and $b\in\mathbb{R}^q$
are unit vectors.

As $C$ varies, both marginal laws remain fixed while the
cross-covariance $\Sigma_{XY}$ varies. Consequently, neither party's
message alone contains information about the unknown cross-covariance.
This information is available only through the dependence between
the two messages. Pure DP bounds the information that each message
reveals about its local table. A conditional strong data-processing
inequality for the mixed Gaussian channel \citep{rahmani2025conditional} between the two parties'
observations then bounds how much the message can reveal about the
cross-covariance when combined with the other party's observations.
A Fano-type argument converts this information bound into the stated
minimax lower bound. In particular, each party's privacy term remains
necessary even when the analyst receives the other party's raw table,
without any restriction on the estimator or the dimension of the
private message.

The main contribution of this work is Q-GEM. By clipping each
record's alignment in the sampling score, the mechanism controls
worst-case likelihood ratios and satisfies pure DP. Its statistical
accuracy depends on the typical scale of these alignments under
the data model.

We apply Q-GEM to covariance estimation in both the vertically
partitioned and centralized settings. To the best of our knowledge,
the matching upper and lower bounds in~\eqref{eq:intro-rate} give
the first minimax characterization, up to logarithmic factors, of
the operator-norm risk for estimating the full population covariance
of sub-Gaussian data from matched, vertically partitioned records
under separate record-level pure DP with noninteractive communication.
In the centralized setting, localized Q-GEM attains optimal rates
over the general sub-Gaussian class and yields improved rates for
the Hanson--Wright class in suitable accuracy regimes.

The clipped-alignment construction may also be useful for other
estimation problems in which statistics are sums of per-record
contributions and the corresponding alignments satisfy suitable
concentration bounds. The conditional strong data-processing
technique used in our lower bound may also be useful in settings
where the unknown parameter affects the dependence between
observations but leaves their marginal laws unchanged.

\subsection{Main contributions}
\label{sec:contributions}
Below, we summarize the main contributions of the paper.
\begin{enumerate}
\item 
We introduce the {\em Quasi-Gaussian Exponential Mechanism (\qgem)}, which releases
an $r$-dimensional statistic by sampling from a spherical Gaussian
base distribution restricted to a public ball and exponentially
tilted by clipped per-record alignment scores (Eq.~\eqref{eq:qgem}).
The mechanism satisfies pure $\epsilon$-DP for every input.
For independent, centered sub-Gaussian records and a suitable
clipping parameter, its release is close in total variation to a
scaled batch sum plus independent Gaussian noise, on average over
the data (\cref{prop:linear}). 
For the batched releases considered here, $b\gtrsim r/\epsilon^2$
suffices to keep the normalized noise at the data scale, up to
logarithmic factors, rather than the dimension-squared batch size
of the spherical Laplace baseline (\cref{le:overall,app:baselines}).

\item 
We prove {\em matching} upper and lower bounds~\eqref{eq:intro-rate},
up to logarithmic factors, for the operator-norm risk of covariance
estimation from vertically partitioned data under separate
record-level pure DP and noninteractive communication
(\cref{thm:upper,thm:lower,cor:operator-vertical-sc}).
We also establish tight sample complexity bounds for Frobenius-norm
loss (\cref{cor:vertical-frobenius-sample-complexity}).
Each party's privacy term remains necessary even when the analyst
observes the other party's raw table.
We identify regimes in which covariance estimation over Gaussian
data in the vertically partitioned setting requires more samples
than centralized estimation over the general sub-Gaussian class
under pure DP (\cref{rem:vertical,tab:sample-complexity}).

\item 
For unbounded data with unknown mean, we 
provide
a multi-round localized version of Q-GEM that starts with a crude approximation of covariance matrix and iteratively refines the covariance approximation at each round. In particular, it  halves a bound
on the operator-norm error at each round with high probability
(\cref{lem:lqgem-stage}). 
For the general sub-Gaussian class, this gives operator-norm sample
complexity
$\widetilde{O}(d/\alpha^{2}+d^{2}/(\alpha\varepsilon))$
(\cref{thm:lqgem-operator-expectation}), together with the matching
lower bound $\Omega(d/\alpha^{2}+d^{2}/(\alpha\epsilon))$
(\cref{Thm:central-pure-minimax}).
For the Hanson--Wright class, which includes Gaussian data, localized \qgem yields the strictly better
 upper bound
$\widetilde{O}(d/\alpha^{2}+d^{3/2}/(\alpha\epsilon)+d^{2}/\epsilon)$.
 in suitable accuracy
regimes and matches known lower bounds for Gaussian data, up to
logarithmic factors, in the stated accuracy regimes
(see \cref{tab:sample-complexity}).
We also obtain tight bounds for Frobenius-norm loss
(\cref{cor:lqgem-frobenius,Thm:central-pure-minimax}).
\end{enumerate}
\subsection{Related work}
\label{sec:related}

\paragraph{Vertically partitioned estimation.}
The closest work is that of Chakraborty et al. \cite{chakraborty2025correlation}, who estimate
the correlation between two scalar attributes under separate DP budgets by
adding Laplace noise to batch averages of signs and clipped observations,
obtaining the rate $\widetilde{\Theta}(1/(\alpha^{2}\epsilon^{2}))$; our
\cref{thm:lower} and \cref{cor:operator-vertical-sc} recover
this rate as the $p=q=1$ case of the general $d$-dimensional picture and
identify the optimal mechanism as Q-GEM rather than Laplace. A complementary
line studies vertically distributed estimation under \emph{communication}
constraints rather than privacy: \cite{hadar2019distributed},
\cite{hadar2019communication}, and \cite{rahmani2024distributed,rahmani2025conditional} quantify
the communication bottleneck for distributed correlation and covariance 
estimators; these works release the communication
bottleneck but assume a trusted fusion center, whereas we assume no trusted
party and impose the privacy constraint on each message separately. Other
vertical-partition settings include vertically federated learning and
privacy-preserving record linkage \citep{xu2019vertical,ranbaduge2022vfl,
bao2025towards,mohammed2014secure,tajeddine2020sharing,tang2021publication,
zhang2025verticalpca}, and vertically partitioned PCA
\citep{zhang2025verticalpca}; these either target different functionals or
weaker privacy notions, and none characterizes the minimax rate of the full
covariance. In the broader local-privacy literature,
Duchi et al. \cite{duchi2018minimax} established the price of local DP for mean-type
parameters, and  Amorino and  Gloter \cite{amorino2025componentwise} study componentwise local DP
for covariance, where each coordinate is protected independently; our model
differs in that each party is a trusted curator of its own table, so the
constraint is record-level rather than per-coordinate, which is both more
realistic for institutional data sharing and, as our bounds show, statistically
strictly milder.

\paragraph{Private covariance estimation in the centralized model.}
The non-private sample complexity of covariance estimation in operator norm is classical
folklore \citep{koltchinskii2017concentration,vershynin2018high}, with
Frobenius-norm case in Ashtiani et al. \cite{ashtiani2020near}. Under approximate or
concentrated DP, \cite{amin2019covariance}, \cite{biswas2020coinpress},
\cite{dong2022revisited}, \cite{kamath2019learning}, and
\cite{kamath2022unbounded} estimate Gaussians and their covariances,
\cite{alabi2023gaussian} and \cite{brown2023affine} treat unbounded and
general sub-Gaussian data. Using fingerprinting argument, several complementary lower bounds are reported in
\cite{kamath2022lower}, \cite{narayanan2023lower}, and
\cite{portella2025lower}. For pure DP with bounded data,
\cite{dorsi2026pure} recently obtained $\Theta(d^{2}/\alpha^{2}
+d^{2}/(\alpha\epsilon))$. \cref{tab:sample-complexity} positions our
centralized Hanson--Wright result against these bounds; the salient point is
the high-accuracy separation between the sub-Gaussian and Hanson--Wright
classes under pure DP, is visible in the $d^{3/2}/(\alpha\epsilon)$ versus
$d^{2}/(\alpha\epsilon)$ privacy terms.

\paragraph{Exponential mechanisms.}
Q-GEM belongs to the exponential-mechanism family of McSherry and Talwar
\cite{mcsherry2007mechanism}, with the qualitative difference that its
base measure is Gaussian rather than uniform, so that the mechanism inherits
Gaussian concentration rather than the base measure's diameter. Related
posterior-sampling and convex-optimization viewpoints appear in
\cite{wang2015posterior}, \cite{gopi2022privateconvex}, and
\cite{lin2024tractable}. In particular, Lin et al. \cite{lin2025purifying} purify approximate-DP
mechanisms to pure DP by post-processing, a complementary route to our
direct pure-DP construction.

\subsection{Paper Organization}
The paper is organized as follows. \cref{sec:model} fixes the vertical
and centralized models and the distribution classes, including the
Hanson--Wright family. \cref{sec:upper} is devoted to upper bound for vertical setting. In particular,  \cref{subsec:qgem} develops Q-GEM and its
near-Gaussian release property, and \cref{sec:estimator}
constructs the vertical estimator and proves the upper
bound~\eqref{eq:intro-rate}. \cref{sec:central} builds the
localized Q-GEM estimator for the centralized model and states its guarantees for the sub-Gaussian class and the Hanson-Wright class.
 \cref{sec:lower} proves the
minimax lower bounds, for both models, via a generalized Fano inequality. For the vertical setting, it also employs the conditional strong data-processing
inequality. Appendices collect the detailed proofs.

\section{Preliminaries and Problem Setup}\label{sec:model}
We consider $m$ independent observations $Z_1,\ldots,Z_m$ drawn
from an unknown law $P$ on $\R^d$. We specify the distribution
classes, privacy constraints, and minimax risks for covariance
estimation in the centralized and vertically partitioned settings.

\paragraph{Notation.}
For a real matrix $A$, write
$
 \|A\|_{\mathrm{op}}
 =\sup_{\|v\|_2=1}\|Av\|_2,
 \quad
 \|A\|_{\mathrm F}
 =\left(\sum_{i,j}A_{ij}^2\right)^{1/2}.
$
For symmetric matrices of the same size, $A\preceq B$ means that
$B-A$ is positive semidefinite. All logarithms are natural.
For probability measures on a common measurable space,
$\TV(P,Q)=\sup_E|P(E)-Q(E)|$, where the supremum is over measurable
events; $\KL(P\|Q)$ denotes relative entropy, and $I(U;V)$ denotes
mutual information. Constants $c,C>0$ are universal, while
subscripts indicate possible dependence on the corresponding
parameters; for example, $c_K,C_K>0$ may depend only on $K$.
A tilde on asymptotic notation suppresses logarithmic factors
in the relevant parameters. The notation $\widetilde O_K$
additionally suppresses constants depending only on $K$.

\subsection{Distribution classes}

We use the moment-generating-function (MGF) definition of
sub-Gaussianity \citep{vershynin2018high}. A real random
variable $U$ is \emph{$\sigma$-sub-Gaussian}, for $\sigma\ge0$, if
$
 \E e^{\lambda (U-\E U)}
 \le \exp\!\left(\frac{\lambda^2\sigma^2}{2}\right)
 \,\,\text{for every }\lambda\in\R.
$
Here $\sigma$ is the sub-Gaussian parameter.

\begin{definition}[Directional sub-Gaussianity]
A random vector $W\in\R^r$ is directionally $\sigma$-sub-Gaussian if
\begin{equation}\label{eq:psi-vec}
 \E e^{\lambda\langle v,W-\E W\rangle}
 \le \exp\!\left(\frac{\lambda^2\sigma^2}{2}\right)
 \qquad\text{for every }\lambda\in\R
 \text{ and }v\in\mathbb{S}^{r-1}.
\end{equation}
Thus every projection onto a unit vector is $\sigma$-sub-Gaussian.
\end{definition}

For a law $P$ on $\R^d$ and $Z\sim P$, write
$\Sigma(P)=\Cov_P(Z)$ for its covariance matrix.
If $Z$ is centered, then $\Sigma(P)=\E_P[ZZ^\top]$.
Let $\F$ be the class of laws of directionally $\sigma$-sub-Gaussian
vectors on $\R^d$, and let $\G\subseteq\F$ be the Gaussian subclass.
The MGF bound gives $\Sigma(P)\in\Ksig$ for $P\in\F$, where
$\Ksig=\{M=M^\top:0\preceq M\preceq\sigma^2 I_d\}$.

\begin{definition}[Centered Hanson--Wright concentration]
\label{def:hw}
For fixed public $h\geq1$, the class $\HW\subseteq\F$ consists of laws
$P$ satisfying the following bound for every symmetric matrix $B$
and $t\geq1$, with $Z\sim P$ and $\Sigma=\Sigma(P)$:
\begin{equation}
 \PP\left(
 \left|(Z-\E_P Z)^\top B(Z-\E_P Z)-\tr(B\Sigma)\right|>
 h\sigma^2(\|B\|_F\sqrt t+\|B\|_\op t)\right)
 \leq2e^{-t}.
 \label{eq:hw}
\end{equation}
The constant $h$ is dimension-independent. The inequality is two-sided,
centered at the actual expectation, and includes indefinite matrices.
\end{definition}

\begin{remark}
For $h\geq2$, all Gaussians $N(\mu,\Sigma)$ with
$0\preceq\Sigma\preceq \sigma^2I_d$ belong to $\HW$.
Indeed, writing $Z-\mu=\Sigma^{1/2}g$ with $g\sim N(0,I_d)$,
the centered quadratic form has the same distribution as
$\sum_k a_k(g_k^2-1)$, where the $a_k$ are eigenvalues of
$\Sigma^{1/2}B\Sigma^{1/2}$. Its log moment-generating function is
at most
\[
 \frac{\theta^2\sum_k a_k^2}{1-2|\theta|\max_k|a_k|}
 \quad\text{when }2|\theta|\max_k|a_k|<1.
\]
Chernoff's inequality gives threshold
$2\|\Sigma^{1/2}B\Sigma^{1/2}\|_F\sqrt t+
2\|\Sigma^{1/2}B\Sigma^{1/2}\|_\op t$.
Since $\|\Sigma\|_{\mathrm{op}}\leq\sigma^2$, this proves the
claim with $h=2$, including singular covariances.

The class $\HW$ also contains non-Gaussian distributions.
For example, if $Z=AU$ and the coordinates of $U$ are independent,
centered, and have sub-Gaussian parameter at most $K$, then the
Hanson--Wright inequality of Rudelson and Vershynin
\cite{Rudelson2013}, applied to $A^\top B A$, gives \eqref{eq:hw}
for $\sigma\geq CK\|A\|_{\mathrm{op}}$ and universal $h$,
even when $A$ is rank deficient.

The condition also holds, at a suitable scale $\sigma$, for
distributions satisfying the convex concentration property (CCP)
\cite[Definition~2.2 and Theorem~2.3]{Adamczak2015}.
An example is the linear image under $A$ of a uniform point in
the Euclidean unit ball $B_2^d$. When $A$ is nonsingular, this is
the uniform volume law on the solid ellipsoid $AB_2^d$.
A uniform point in $B_2^d$ has the distribution of the projection
of a uniform point on the unit sphere in $\R^{d+2}$ and thus
inherits spherical concentration.
Adamczak's inequality for vectors with convex concentration
\cite[Theorem~2.3]{Adamczak2015} then gives \eqref{eq:hw} for
$\sigma^2\geq C\|\Sigma\|_{\mathrm{op}}$, where
$\Sigma=AA^\top/(d+2)$.
The convex concentration property can also follow from stronger
concentration assumptions, such as suitable modified log-Sobolev
or transportation cost inequalities.
\end{remark}

\subsection{Privacy and estimation models}
\label{subsec:system-model}

For a data domain $\mathcal Z$, write $D\sim D'$ when
$D,D'\in\mathcal Z^m$ differ in at most one record. The replacement
may be any element of $\mathcal Z$.
Write $M(\cdot\mid D)$ for the output law of a randomized mechanism
$M$ on input $D$.

\begin{definition}[Pure differential privacy]\label{def:pure-dp}
For $\varepsilon\ge 0$, a mechanism $M$ is $\varepsilon$-differentially
private ($\varepsilon$-DP) \citep{dwork2006calibrating} if, for every
ordered pair $D\sim D'$ and every measurable output event $E$,
\begin{equation}\label{eq:dp}
  M(E\mid D)\le e^\varepsilon M(E\mid D').
\end{equation}
\end{definition}

We also use zero-concentrated differential privacy in the
lower-bound analysis.

\begin{definition}[Zero-concentrated differential privacy]
\label{def:zcdp}
For $\rho\ge 0$, a mechanism $M$ is $\rho$-zero-concentrated
differentially private ($\rho$-zCDP) if, for every ordered pair
$D\sim D'$ and every $\alpha>1$,
\begin{equation}\label{eq:zcdp}
  D_\alpha\!\left(M(\cdot\mid D)\,\middle\|\,M(\cdot\mid D')\right)
  \le \alpha\rho,
\end{equation}
where $D_\alpha$ is the R\'enyi divergence of order $\alpha$,
\citep{bun2016concentrated}.
\end{definition}

\begin{fact}[Pure DP implies zCDP, {\citep{bun2016concentrated}}]
Every $\varepsilon$-DP mechanism is also
$(\varepsilon^2/2)$-zCDP.
\end{fact}

\paragraph{Centralized setting.}
A trusted curator observes the complete dataset
$
    D=(Z_1,\ldots,Z_m)\in(\mathbb{R}^d)^m
$
and releases an $\varepsilon$-DP randomized estimate
$\widehat{\Sigma}=\mathcal{M}_{\mathrm{cen}}(D)$.

\paragraph{Vertically partitioned setting.}
As illustrated in \cref{fig:vertical-model}, two data holders
observe disjoint coordinates of the same $m$ individuals.
Let $d=p+q$ and partition $Z=(X,Y)$, where $X\in\R^p$ comprises
the first $p$ coordinates and $Y\in\R^q$ the last $q$ coordinates.
The $X$-party observes $X^m=(X_1,\ldots,X_m)\in(\R^p)^m$,
and the $Y$-party observes $Y^m=(Y_1,\ldots,Y_m)\in(\R^q)^m$.
Adjacency is defined separately on the local data domains
$\R^p$ and $\R^q$.
The matching between the two tables is public. The analyst receives
private messages from the parties and estimates the full population
covariance $\Sigma(P)$.

Each party produces one message using only its local table and
private randomness. The two sources of randomness are independent
of each other and of the data. Thus, for every fixed pair of input
tables $(x^m,y^m)$, the joint output distribution factors as
\[
 \Dist(T_X,T_Y\mid X^m=x^m,Y^m=y^m)
 =M_X(\cdot\mid x^m)\otimes M_Y(\cdot\mid y^m).
\]
The messages may nevertheless be statistically dependent through
the observations. All message spaces are assumed to be standard Borel.

We consider two privacy models with budgets
$\varepsilon_X,\varepsilon_Y\in(0,1]$.
In the pure-DP model, $M_X$ and $M_Y$ satisfy
$\varepsilon_X$-DP and $\varepsilon_Y$-DP, respectively.
In the zCDP model, they satisfy
$(\varepsilon_X^2/2)$-zCDP and $(\varepsilon_Y^2/2)$-zCDP,
respectively. These guarantees are required for all local input
datasets. Let $\mathcal P^{(a)}(\varepsilon_X,\varepsilon_Y)$
denote the class of such pairs $(M_X,M_Y)$ under criterion
$a\in\{\mathrm{DP},\mathrm{zCDP}\}$.
The analyst observes $\Pi=(T_X,T_Y)$ and applies an estimator
$\widehat\Sigma(\Pi)$ taking values in the real symmetric
$d\times d$ matrices. The estimator may use additional independent
randomness.

Replacing one full matched record can change one row in each local
table. By composition, the transcript is then
$(\varepsilon_X+\varepsilon_Y)$-DP in the DP model and
$((\varepsilon_X^2+\varepsilon_Y^2)/2)$-zCDP in the zCDP model.
The estimate inherits these guarantees by post-processing.
Conversely, if the whole transcript $\Pi$ satisfies $\varepsilon$-DP
with respect to replacement of one full record in $Z^m$, then each
local message must satisfy $\varepsilon$-DP with respect to
replacement of one local record. This follows by post-processing,
by considering full datasets that differ in only one party's row.
The same implication holds for zCDP with the same privacy parameter.

\paragraph{Minimax risks.}
For both settings, we consider the distribution class
$\mathcal C\in\{\F,\HW,\G\}$ and loss
$\ell\in\{\mathrm{op},\mathrm F\}$.
The centralized minimax risk is defined as
\begin{equation}\label{eq:risk-cent}
 \mathcal{R}_c(m,\varepsilon;d,\ell,\mathcal C)
 \coloneqq
 \inf_{\substack{
   \widehat\Sigma:\varepsilon-DP
 }}
 \sup_{P\in\mathcal C}
 \E_P\bigl\|\widehat\Sigma(D)-\Sigma(P)\bigr\|_\ell.
\end{equation}
For $a\in\{\mathrm{DP},\mathrm{zCDP}\}$, the minimax risk in
the vertically partitioned setting is defined as
\begin{equation}\label{eq:risk}
 \begin{aligned}
 \Risk^{(a)}(m,\varepsilon_X,\varepsilon_Y;p,q,\ell,\mathcal C) :=
 \inf_{\substack{
   (M_X,M_Y)\in\mathcal P^{(a)}(\varepsilon_X,\varepsilon_Y)\\
   \widehat\Sigma
 }}~
 \sup_{P\in\mathcal C}
 \E_P\bigl\|\widehat\Sigma(\Pi)-\Sigma(P)\bigr\|_\ell.
 \end{aligned}
\end{equation}
In the centralized setting, the infimum ranges over admissible
$\varepsilon$-DP mechanisms. In the vertically partitioned setting,
it ranges over admissible pairs of local mechanisms and all
estimators based on their messages. In both cases, the mechanisms
and estimators may depend on the known problem parameters, but
not on the unknown distribution $P$.
The expectations include the observations and all mechanism and
estimator randomness.

Unless a privacy superscript is shown, $\Risk$ denotes
$\Risk^{(\mathrm{DP})}$. Since every pure-DP protocol satisfies the
corresponding zCDP budgets, $\Risk^{(\mathrm{zCDP})}\le
\Risk^{(\mathrm{DP})}$ for either loss at fixed arguments.
For fixed $p,q$ and $\mathcal C\in\{\F,\HW,\G\}$, write
$m_v(\alpha,\varepsilon_X,\varepsilon_Y;\ell;\mathcal C)$ for the
smallest $m$ with
$\Risk(m,\varepsilon_X,\varepsilon_Y;p,q,\ell,\mathcal C)
\le\sigma^2\alpha$.

\section{Q-GEM and Vertically Partitioned Covariance Estimation}
\label{sec:upper}

In this section, we introduce the \emph{Quasi-Gaussian Exponential
Mechanism} (\qgem) and use it to construct a noninteractive protocol
for vertically partitioned covariance estimation under separate
record-level pure DP. The mechanism clips the alignment of each
record with a candidate output, ensuring pure DP for every input
table. Under the sub-Gaussian model, its release distribution is
close in total variation, on average over the batch, to that of a
scaled batch sum plus independent Gaussian noise. Using the fact that
suitably normalized products of matched batch sums recover the
corresponding covariance entries in expectation, we construct an
estimator of the full covariance matrix.

Let $L\ge1$ be the alignment-clipping parameter and $B$ the common
batch size. Set
\begin{align}
 L&=\left\lceil~3\sqrt{\log\!\left(3m\right)}~\right\rceil
 \label{eq:L}\\
 B&=\left\lceil 32 L^2\left(1+
 \frac{p+L^2}{\varepsilon_X^2}+
 \frac{q+L^2}{\varepsilon_Y^2}\right)\right\rceil.
 \label{eq:B}
\end{align}

\begin{theorem}[Achievable risk]\label{thm:upper}
There is a noninteractive protocol whose
local messages satisfy $\varepsilon_X$-pure DP and $\varepsilon_Y$-pure DP,
respectively, and whose estimator satisfies
\begin{equation}\label{eq:upper}
 \sup_{P\in\F}\E_P
 \|\widehat\Sigma-\Sigma(P)\|_{\op}
 \le C\sigma^2\left(\sqrt{\frac{dB}{m}}\wedge1\right).
\end{equation}
The construction is information-theoretic; no polynomial-time sampler
is established.
\end{theorem}

When $\sqrt{dB/m}<1/4$, the protocol uses
$n=\lfloor m/(2B)\rfloor\asymp m/B$ independent batch summaries,
after pairing records to remove the unknown mean. This gives the
factor $\sqrt{d/n}$. The cap follows by outputting zero when
$\sqrt{dB/m}$ is large. Since
$B=\widetilde O(1+p/\varepsilon_X^2+q/\varepsilon_Y^2)$,
\eqref{eq:upper} gives the upper-bound rate in \eqref{eq:intro-rate}.
The pure-DP implication in \cref{sec:model} also makes this protocol
admissible under the stated zCDP budgets.

\subsection{Baseline Protocols}
\label{sec:baseline_batching}

We first compare the Laplace and Gaussian baselines to motivate
batching and the release mechanism introduced in the next subsection.
For simplicity, consider centered jointly Gaussian observations with
$p=q=d/2$, $\Sigma_{XX}=\Sigma_{YY}=I_{d/2}$, and equal privacy budgets
$\varepsilon_X=\varepsilon_Y=\varepsilon$. Our goal is to estimate
$\Sigma_{XY}=\E[XY^\top]$ in operator norm.

To bound sensitivity, use the truncation map
$\clip_j(u)=u\mathbb{I}\{\|u\|_j\le\alpha_j\}$. The radii are
$\alpha_1=O(d\sqrt{\log(md)})$ for $j=1$ and
$\alpha_2=O(\sqrt{d+\log m})$ for $j=2$, with sufficiently
large constants. Gaussian concentration ensures that truncation
leaves all records unchanged with high probability. Entrywise Laplace
noise of scale $O(\alpha_1/\varepsilon)$ guarantees pure
$\varepsilon$-DP, whereas isotropic Gaussian noise with standard
deviation $O(\alpha_2/\varepsilon)$ guarantees
$\frac12\varepsilon^2$-zCDP. We use $j=1$ and $j=2$ for these
respective baselines.

In \emph{per-record privatization}, each party independently
perturbs every truncated record, and the analyst averages their
outer products. For $m\gtrsim d$, the statistical error is
$O(\sqrt{d/m})$, while the contribution of the independent noise
vectors $E_{X,i}$ and $E_{Y,i}$ satisfies
\[
\opnorm{\frac1m\sum_{i=1}^m E_{X,i}E_{Y,i}^\top}
=
\widetilde O\left(
\frac{\alpha_j^2}{\varepsilon^2}\sqrt{\frac dm}
\right)
\]
with high probability
\citep{vershynin2018high,zhivotovskiy2024dimension,
adamczak2010quantitative}.
Even for Gaussian noise, the bound on this term is larger than
the statistical-error bound by a factor of order $d/\varepsilon^2$,
up to logarithmic factors.

At the opposite extreme, \emph{aggregate-vector privatization}
releases a single perturbed normalized sum per party:
$\widetilde X=m^{-1/2}\sum_i\clip_j(X_i)+E_X$, and similarly for
$\widetilde Y$ with noise $E_Y$. Sensitivity decreases to
$O(\alpha_j/\sqrt m)$, giving
\[
\E\opnorm{E_XE_Y^\top}
=O\left(\frac{d\alpha_j^2}{m\varepsilon^2}\right).
\]
However, for Gaussian data, the untruncated normalized sums have the
same joint distribution as a single observation $(X,Y)$. Their outer
product therefore has only one effective observation and expected
operator-norm error $\Theta(d)$, even without privacy noise.

An intermediate approach partitions the $m=nk$ records into
$n$ disjoint batches of size $k$. Each party perturbs the
normalized batch sums, and the analyst averages their outer
products:
\[
\widetilde X^{(\ell)}
=\frac1{\sqrt k}\sum_{i\in\mathcal B_\ell}\clip_j(X_i)+E_{X,\ell},
\qquad
\widehat\Sigma_{XY}
=\frac1n\sum_{\ell=1}^n
\widetilde X^{(\ell)}(\widetilde Y^{(\ell)})^\top,
\]
with $\widetilde Y^{(\ell)}$ defined analogously.
The noise scale becomes $O(\alpha_j/(\varepsilon\sqrt k))$,
while parallel composition preserves privacy across batches.
For $n\gtrsim d$, the resulting error satisfies
\[
\opnorm{\widehat\Sigma_{XY}-\Sigma_{XY}}
=
\widetilde O\left[
\sqrt{\frac dn}
\left(
1+\frac{\alpha_j}{\varepsilon\sqrt k}
+\frac{\alpha_j^2}{\varepsilon^2k}
\right)
\right]
\]
with high probability. Choosing
$k\asymp\alpha_j^2/\varepsilon^2$ balances the statistical
and privacy contributions, yielding
$\widetilde O(\alpha_j\sqrt{d/(m\varepsilon^2)})$.

For fixed operator-norm accuracy, these bounds give sample
complexities of $\widetilde O(d^3/\varepsilon^2)$ and
$\widetilde O(d^2/\varepsilon^2)$ for the batched Laplace and
Gaussian baselines, respectively. In \Cref{app:baselines}, we also
analyze a batched protocol with spherical Laplace noise. Our analysis
gives the same dimension dependence: $\widetilde O\left(d^3/(\alpha\varepsilon)^2\right)$
samples suffice for expected operator-norm error $\alpha\sigma^2$
when $p=q=d/2$.

Batching addresses the trade-off between the number of batches and
the noise in each release, but leaves a dimension-dependent gap
between the pure-DP and zCDP baselines. This raises the following question:

\begin{center}
\emph{Is this gap inherent to pure DP, or an artifact of the
Laplace baseline?}
\end{center}

Our bound in \eqref{eq:intro-rate} shows that the gap is not
inherent to pure DP: $\widetilde O(d^2/\varepsilon^2)$ samples
also suffice under pure DP. To attain this rate, we use a different
release mechanism, which we introduce next.

\subsection{The Quasi-Gaussian Exponential Mechanism}
\label{subsec:qgem}

The batched Gaussian protocol has the smaller sample-complexity
bound, but the unbounded likelihood ratios of Gaussian releases
rule out pure DP. In \qgem, we use an exponential mechanism based
on the Gaussian target density. Rather than clipping the norm of each
record, we clip its alignment with a candidate output in a public
ball. This bounds the influence of each record on the sampling
score and guarantees pure DP for every input. Under the sub-Gaussian
model, the resulting release is close in total variation to the
Gaussian target, on average over the batch.

We now describe one local release of \qgem, used by either party.
Fix positive integers $r,b$, a public scale $\sigma>0$, a privacy
budget $0<\varepsilon\le1$, and a clipping parameter $L\ge1$.
For a batch $W=(W_1,\ldots,W_b)\in(\R^r)^b$, write
$S_W=\sum_{i=1}^bW_i$. The \emph{Gaussian target} is
$cS_W+\xi$, where $c>0$ is a public coefficient and
$\xi\sim N(0,I_r)$ is independent of the batch. Expanding its
conditional density gives
\[
 \exp\!\left(-\frac12\|u-cS_W\|_2^2\right)
 \propto
 \exp\!\left(-\frac12\|u\|_2^2\right)
 \exp\!\left(c\sum_{i=1}^b\langle u,W_i\rangle\right).
\]
The omitted factor is independent of $u$. Each record influences this
density through its alignment $\langle u,W_i\rangle$ with the candidate
output. Distinct Gaussian shifts have unbounded likelihood ratios,
so this target does not satisfy pure DP. We bound each record's
influence by clipping its alignment contribution to the exponent.

We restrict candidate outputs to the public ball $\|u\|_2\le H$.
For a fixed candidate $u$ in this ball, the alignment
$\langle u,W_i\rangle$ has sub-Gaussian parameter at most $\sigma H$
under the centered sub-Gaussian model. This motivates clipping each
alignment at $\sigma HL$. Define $\clip_L(t):=\max\{-L,\min(t,L)\}$
and set
\begin{equation}\label{eq:Hc}
 H=H_{r,b,\varepsilon}
   :=8(\sqrt r+L)+\frac{\varepsilon\sqrt b}{4L},
 \qquad
 c=c_{r,b,\varepsilon}
   :=\frac{\varepsilon}{4L\sigma H}.
\end{equation}
The coefficient $c$ ensures that each clipped alignment contributes
at most $\varepsilon/4$ in absolute value to the exponent.
\Cref{app:design} explains how the radius controls the Gaussian target.

Let $\gamma_r=N(0,I_r)$ and let $\gamma_{r,H}$ denote its
conditional distribution on the ball $\{u:\|u\|_2\le H\}$.
Given the batch $W$, \qgem~samples from the law $P^{(W)}$ with
density
\begin{equation}\label{eq:qgem}
 \frac{dP^{(W)}}{d\gamma_{r,H}}(u)
 =\frac1{Z_W}\exp\!\left\{
 \frac{\varepsilon}{4L}\sum_{i=1}^b
 \clip_L\!\left(\frac{\langle u,W_i\rangle}{\sigma H}\right)\right\}.
\end{equation}
Write $s_W(u)$ for the exponent and
$Z_W=\int e^{s_W(u)}\,d\gamma_{r,H}(u)$ for its normalizing
constant. The score is measurable and satisfies
$|s_W(u)|\le b\varepsilon/4$, so the density defines a measurable
release for every input batch. For comparison, write
$R^{(W)}=N(cS_W,I_r)$ for the conditional law of the Gaussian target.

\begin{lemma}[Privacy of \qgem]\label[lemma]{lem:channelprivacy}
For positive integers $r,b$, $\sigma>0$, $L\ge1$, and
$0<\varepsilon\le1$, the \qgem~release in \eqref{eq:qgem} is
$\varepsilon$-pure DP on $(\R^r)^b$ under replacement of one record.
\end{lemma}
\begin{proof}
Replacing one record changes $s_W(u)$ by at most
$(\varepsilon/(4L))2L=\varepsilon/2$ for every candidate $u$.
The ratio of unnormalized densities and the reverse ratio of
normalizing constants are each at most $e^{\varepsilon/2}$.
Their product bounds the density ratio by $e^\varepsilon$.
\end{proof}

For utility, we need two further guarantees: the private release
law must approximate the Gaussian target $R^{(W)}$ on average over
the batch, and the Gaussian noise in the target must remain controlled
after normalization.

\begin{proposition}[Gaussian approximation in total variation]
\label[proposition]{prop:linear}
Let $r,b$ be positive integers, $L\ge1$, and $0<\varepsilon\le1$.
Suppose $W_1,\ldots,W_b\in\R^r$ are independent centered
$\sigma$-sub-Gaussian vectors in the sense of \eqref{eq:psi-vec}.
With $H,c$ as in \eqref{eq:Hc},
\begin{equation}\label{eq:linear}
 \E_W\TV(P^{(W)},R^{(W)})\le 10be^{-L^2/3},
\end{equation}
where $\E_W$ averages over the random batch.
\end{proposition}

The proof in \cref{app:channel} compares the two distributions
on the part of the output ball where no alignment is clipped.
Their densities are proportional on this region. The sampled output
depends on the record whose alignment is tested, so a tail bound
for a fixed candidate is insufficient. For the private output,
replacing that record by zero gives a comparison output independent
of the tested record, and privacy transfers the tail bound to the
original release. For the Gaussian target, separating the tested
record's contribution leaves an independent sum, and a norm bound
controls the remaining self-interaction. A vector norm bound also
controls the probability that the Gaussian target leaves the output
ball.

\begin{lemma}\label[lemma]{le:overall}
Under the same assumptions as in \cref{prop:linear}, if
$b\ge 32 L^2(r+L^2)/\varepsilon^2$, then the normalized Gaussian
target $(cS_W+\xi)/(c\sqrt b)$ is $10\sigma$-sub-Gaussian.
\end{lemma}

The proof is given in \Cref{app:batchalgebra}. The normalized
data term $S_W/\sqrt b$ is $\sigma$-sub-Gaussian
\citep{vershynin2018high} (see also \cref{lem:sg-independent-sum}).
The lemma shows that, for sufficiently large $b$, the independent
Gaussian noise $\xi/(c\sqrt b)$ increases the sub-Gaussian parameter
by at most a constant factor.

\subsection{The Estimator and Its Analysis}
\label{sec:estimator}
\label{sec:utility}

To handle an unknown mean, we use fixed disjoint pairs of records
and form
\[
 Z_i^\Delta=\frac{Z_{2i}-Z_{2i-1}}{\sqrt{2}}
 =(X_i^\Delta,Y_i^\Delta),
 \qquad i=1,\ldots,\lfloor m/2\rfloor.
\]
Each party forms its own block using the public matching. The paired
observations are i.i.d. and centered, with covariance matrix $\Sigma$,
and preserve sub-Gaussianity with the same parameter $\sigma$.
Throughout, $m$ denotes the original number of records.

We now apply \qgem~to matched batches of the paired observations.
Set $\rho=\sqrt{dB/m}$. If $\rho\ge1/4$, both parties release
constants and the analyst outputs zero. Otherwise, put
$n=\lfloor m/(2B)\rfloor$ and partition the first $nB$ paired
records into fixed disjoint batches $I_1,\ldots,I_n$ of size $B$,
ignoring the remaining records. Both parties use these same indices.
Since $m/B>16d$,
\begin{equation}\label{eq:batchcount}
 \frac{m}{4B}\le n\le\frac{m}{2B}.
\end{equation}

Write $S_{X,\ell}=\sum_{i\in I_\ell}X_i^\Delta$ and
$S_{Y,\ell}=\sum_{i\in I_\ell}Y_i^\Delta$. For batch $\ell$, the
parties sample $U_\ell,V_\ell$ from \eqref{eq:qgem} using parameters
$(p,B,\varepsilon_X)$ and $(q,B,\varepsilon_Y)$, respectively.
All releases use independent randomness and are thus independent
conditional on the entire dataset. The party messages are
$T_X=(U_1,\ldots,U_n)$ and $T_Y=(V_1,\ldots,V_n)$.
Let $c_X=c_{p,B,\varepsilon_X}$ and
$c_Y=c_{q,B,\varepsilon_Y}$.

The corresponding ideal releases are
$\widetilde U_\ell=c_XS_{X,\ell}+\xi_{X,\ell}$ and
$\widetilde V_\ell=c_YS_{Y,\ell}+\xi_{Y,\ell}$, where
$\xi_{X,\ell}\sim N(0,I_p)$ and $\xi_{Y,\ell}\sim N(0,I_q)$.
The noises are independent across parties and batches and independent
of the data. For the cross-covariance block, the ideal releases satisfy
$\E\widetilde U_\ell\widetilde V_\ell^\top
=Bc_Xc_Y\Sigma_{XY}$. This gives the estimator
\begin{equation}\label{eq:crossest}
 \widehat\Sigma_{XY}
 =\frac1{nBc_Xc_Y}\sum_{\ell=1}^nU_\ell V_\ell^\top.
\end{equation}

For the diagonal blocks, the ideal second moments are
\[
 \E\widetilde U_\ell\widetilde U_\ell^\top
 =Bc_X^2\Sigma_{XX}+I_p,
 \qquad
 \E\widetilde V_\ell\widetilde V_\ell^\top
 =Bc_Y^2\Sigma_{YY}+I_q.
\]
We therefore subtract the known Gaussian noise contribution and rescale:
\begin{equation}\label{eq:diagest}
 \widehat\Sigma_{XX}
 =\frac1{nBc_X^2}\sum_{\ell=1}^n
       (U_\ell U_\ell^\top-I_p),\quad
 \widehat\Sigma_{YY}
 =\frac1{nBc_Y^2}\sum_{\ell=1}^n
       (V_\ell V_\ell^\top-I_q).
\end{equation}
These corrections are exact in the ideal experiment. To analyze the
actual private estimator, we use the approximation in total variation
after projection.

Define the concatenated normalized release and the known covariance
of the ideal Gaussian noise by
\[
 W_\ell=
 \begin{pmatrix}U_\ell/(c_X\sqrt B)\\V_\ell/(c_Y\sqrt B)\end{pmatrix},
 \qquad
 D_{\mathrm{noise}}=\diag\!\left(\frac{I_p}{Bc_X^2},\frac{I_q}{Bc_Y^2}\right).
\]
Combining the three blocks gives the symmetric raw estimator
\[
 \widehat\Sigma^{\raw}
 =\begin{pmatrix}
   \widehat\Sigma_{XX}&\widehat\Sigma_{XY}\\
   \widehat\Sigma_{XY}^\top&\widehat\Sigma_{YY}
  \end{pmatrix}
 =\frac1n\sum_{\ell=1}^nW_\ell W_\ell^\top-D_{\mathrm{noise}}.
\]
To enforce the known covariance constraint, set
\begin{equation}\label{eq:projection}
 \widehat\Sigma=\Proj_{\Ksig}(\widehat\Sigma^{\raw}),
\end{equation}
where $\Proj_{\Ksig}$ clips eigenvalues to $[0,\sigma^2]$.
By \cref{lem:projection}, the operator-norm error of the projected
estimator is at most twice that of the raw estimator and is always
bounded by $\sigma^2$. This bounded loss allows us to transfer the
ideal risk bound using total variation.

\paragraph{Privacy.}
Each party computes its message from its local table without
communicating with the other party. Replacing one original local
record changes at most one paired record and hence at most one
batch release. By \cref{lem:channelprivacy} and parallel composition,
$T_X$ is $\varepsilon_X$-pure DP and $T_Y$ is $\varepsilon_Y$-pure DP.
The analyst's operations are post-processing of the two messages.
Constant messages in the zero-estimator branch are $0$-DP. Privacy
holds on all local input datasets.

\paragraph{Risk analysis.}
Assume $\rho<1/4$. Fix $P\in\F$ and write $\Sigma=\Sigma(P)$.
We first analyze the ideal experiment and then transfer its risk
bound to the private transcript. The ideal normalized summary is
\begin{equation}\label{eq:normalized}
 \widetilde W_\ell
 =\frac1{\sqrt B}\sum_{i\in I_\ell}Z_i^\Delta+
 \begin{pmatrix}
  \xi_{X,\ell}/(c_X\sqrt B)\\
  \xi_{Y,\ell}/(c_Y\sqrt B)
 \end{pmatrix}.
\end{equation}
Its covariance matrix is $\Sigma+D_{\mathrm{noise}}$.
The batch size in \eqref{eq:B} satisfies the condition in
\cref{le:overall} for both local releases. The calculation in its
proof gives
\[
 \frac{1}{c_X\sqrt B},\ \frac{1}{c_Y\sqrt B}\le9\sigma,
 \qquad D_{\mathrm{noise}}\preceq81\sigma^2 I_d.
\]
The normalized joint batch sum is $\sigma$-sub-Gaussian and is
independent of the Gaussian noise, whose sub-Gaussian parameter
is at most $9\sigma$. Thus each $\widetilde W_\ell$ is centered and
$\sqrt{82}\sigma$-sub-Gaussian, and in particular
$10\sigma$-sub-Gaussian. The vectors are independent across batches.

The following outer-product bound allows dependence within each
pair, but requires independence across pairs, so the two factors
can be identical (see \cite[Proposition~C.2]{rahmani2024distributed}
and \cite[Theorem~4.7.1]{vershynin2018high}).
\begin{lemma}[Sub-Gaussian outer products]\label[lemma]{lem:crossconcentration}
Let $n,a,b$ be positive integers and let
$(A_\ell,D_\ell)\in\R^a\times\R^b$, $\ell=1,\ldots,n$,
be independent pairs. Suppose $A_\ell$ is centered and
$s_A$-sub-Gaussian and $D_\ell$ is centered and $s_D$-sub-Gaussian,
with $s_A,s_D\ge0$. Dependence within each pair is allowed. Then
\begin{equation}\label{eq:crossconcentration}
 \E\left\|\frac1n\sum_{\ell=1}^n
 (A_\ell D_\ell^\top-\E A_\ell D_\ell^\top)\right\|_{\op}
 \le 32s_As_D\max\left(\sqrt{\frac{a+b}{n}},\frac{a+b}{n}\right).
\end{equation}
\end{lemma}

Define
$\widetilde\Sigma^{\raw}
=n^{-1}\sum_{\ell=1}^n\widetilde W_\ell\widetilde W_\ell^\top-D_{\mathrm{noise}}$.
Since $\E\widetilde W_\ell\widetilde W_\ell^\top=\Sigma+D_{\mathrm{noise}}$,
this ideal estimator is unbiased. Applying
\cref{lem:crossconcentration} with the identical pair
$(\widetilde W_\ell,\widetilde W_\ell)$ and using $n>4d$ gives
\begin{equation}\label{eq:rawrisk-app}
 \E\|\widetilde\Sigma^{\raw}-\Sigma\|_{\op}
 \le 3200\sigma^2\sqrt{\frac{2d}{n}}
 \le C\sigma^2\sqrt{\frac dn}.
\end{equation}

It remains to transfer this bound to the private transcript.
Let $\Pi=(T_X,T_Y)$ be the actual transcript and
$\widetilde\Pi=((\widetilde U_\ell)_{\ell=1}^n,
(\widetilde V_\ell)_{\ell=1}^n)$ the ideal transcript.
Conditional on the entire dataset, each law factors into $2n$
release laws. The total-variation distance between these conditional
product laws is bounded by the sum of the distances between the
corresponding factors. Averaging this bound over the dataset and
using \cref{prop:linear} gives
\[
 \TV(\Dist(\Pi),\Dist(\widetilde\Pi))
 \le20nBe^{-L^2/3}
 \le20m e^{-L^2/3}\le m^{-2}.
\]
Here $nB\le m$ and $L$ is chosen as in \eqref{eq:L}.
Define the projected ideal estimator by
$\widetilde\Sigma=\Proj_{\Ksig}(\widetilde\Sigma^{\raw})$.
Both projected estimators have loss in $[0,\sigma^2]$, so this
total-variation bound contributes at most $\sigma^2m^{-2}$ to the
expected error. Combining the projection and concentration bounds
yields
\[
 \E\|\widehat\Sigma-\Sigma\|_{\op}
 \le2\E\|\widetilde\Sigma^{\raw}-\Sigma\|_{\op}
       +\sigma^2m^{-2}
 \le C\sigma^2\sqrt{\frac{dB}{m}}
 \qquad(\rho<1/4).
\]
The last step uses \eqref{eq:batchcount} and $dB\ge1$.
In the remaining branch, the zero estimator has error at most
$\sigma^2\le4\sigma^2(\rho\wedge1)$. These bounds are uniform over
$P\in\F$ and prove \cref{thm:upper}; \cref{app:upper} supplies the
omitted details.

\section{Localized Q-GEM for Centralized Covariance Estimation}
\label{sec:central}

In \cref{subsec:qgem}, \qgem~clips the alignment between a candidate
output and an individual feature vector. In the centralized setting,
the curator can form outer products directly. Their alignments with
candidate matrices are quadratic forms. Directional sub-Gaussianity
gives sub-exponential tails for centered quadratic forms, while the
Hanson--Wright condition in \eqref{eq:hw} gives sharper tail bounds.

To refine a pilot estimate $M$, we form centered paired observations
$Z_i^\Delta=(Z_{2i}-Z_{2i-1})/\sqrt 2$ and apply \qgem~to the residuals
$W_i=Z_i^\Delta(Z_i^\Delta)^\top-M$ from a fresh batch. The mean
residual is $\Sigma-M$. The clipping threshold accounts for both
fluctuations of the centered quadratic forms and a bound on the
current error $\|\Sigma-M\|_{\op}$. The second contribution decreases
as the pilot improves. We state the sample-complexity bounds first
and then show how iterating the one-stage release attains them.

\subsection{Sample Complexity}
\label{subsec:lqgem-results}

Define
\begin{equation}
 a_L=\begin{cases}
 dL,&\F,\\
 \sqrt{dL}+L,&\HW\text{ (including a Gaussian subclass)}.
 \end{cases}
 \label{eq:tailfactor}
\end{equation}
The choice of $a_L$ depends only on the assumed distribution class,
which is public. The constants in this section may depend on the
fixed public $h$ in the Hanson--Wright case and are universal in
the general sub-Gaussian case.

\begin{theorem}[Operator-norm guarantee]
\label{thm:lqgem-operator}
Fix $0<\varepsilon\le1$, $0<\alpha\le1$, and $0<\beta<1$. Put
$
 J_\alpha=\max\{1,\lceil\log_2(1/\alpha)\rceil\},\,\,
 L=C_0\log\left(\frac{C_0d}{\varepsilon\alpha\beta}\right).
$
For sufficiently large constants $C,C_0$, the exact-sampling algorithm
in \cref{subsec:lqgem-proof} is $\varepsilon$-pure DP and, on i.i.d.
observations from a distribution in the specified class, returns
$\widehat\Sigma\in\Ksig$
with
$
 \Prob(\|\widehat\Sigma-\Sigma\|_\op>\sigma^2\alpha)\leq\beta
$
provided the number of original observations satisfies
\begin{equation}
 m\geq C\left\{
 \frac{d+L}{\alpha^2}+
 \frac{d+L}{\varepsilon}\left(dJ_\alpha+\frac{a_L}{\alpha}\right)
 \right\}.
 \label{eq:lqgem-opbound}
\end{equation}
The mean is unrestricted and the covariance may be singular.
\end{theorem}

Suppressing logarithmic factors in $d$, $\alpha^{-1}$,
$\varepsilon^{-1}$, and $\beta^{-1}$, the following sample sizes suffice:
\begin{equation}
 m_\op=\begin{cases}
 \wtO(d/\alpha^2+d^2/(\varepsilon\alpha)),&\F,\\
 \wtO(d/\alpha^2+d^2/\varepsilon+d^{3/2}/(\varepsilon\alpha)),
 &\HW.
 \end{cases}
 \label{eq:lqgem-oprates}
\end{equation}
In the Hanson--Wright class, the $d^2/\varepsilon$ term dominates
$d^{3/2}/(\varepsilon\alpha)$ when $\alpha>1/\sqrt d$, so it cannot
be dropped uniformly over $\alpha$.

\begin{corollary}[Expected operator-norm guarantee]
\label{thm:lqgem-operator-expectation}
For $0<\varepsilon\le1$ and $0<\alpha\le1$, put
$
 J_\alpha=\max\{1,\lceil\log_2(1/\alpha)\rceil\},\,\,
 L=C_0\log\!\left(\frac{8C_0d}{\varepsilon\alpha^2}\right),
$
and define $a_L$ as in \eqref{eq:tailfactor}. For sufficiently large
constants $C,C_0$, the exact-sampling algorithm in
\cref{subsec:lqgem-proof}, run with accuracy parameter $\alpha/2$
and failure probability $\alpha/4$, is $\varepsilon$-pure DP and returns
$\widehat\Sigma\in\Ksig$ with
$\E\|\widehat\Sigma-\Sigma\|_\op\leq\sigma^2\alpha$, provided $m$
satisfies \eqref{eq:lqgem-opbound} with the value of $L$ above
and a sufficiently large constant $C$.
\end{corollary}
\begin{proof}
Apply \cref{thm:lqgem-operator} with accuracy $\alpha/2$ and
failure probability $\alpha/4$. Its logarithmic factor is the $L$
above, and $J_{\alpha/2}\leq J_\alpha+1\leq 2J_\alpha$, so the stated
sample size suffices after increasing $C$. The theorem gives privacy
and bounds the probability of error exceeding $\sigma^2\alpha/2$ by
$\alpha/4$. Since both $\widehat\Sigma$ and $\Sigma$ belong to $\Ksig$,
\cref{lem:projection} gives
$\|\widehat\Sigma-\Sigma\|_\op\leq\sigma^2$. Therefore,
\[
 \E\|\widehat\Sigma-\Sigma\|_\op
 \leq \frac{\sigma^2\alpha}{2}
      +\sigma^2\frac{\alpha}{4}
 \leq\sigma^2\alpha.
\]
\end{proof}

For $d\ge2$ and sufficiently small $\alpha$, the expected-error rates
in \eqref{eq:lqgem-oprates} are tight up to logarithmic factors. The
lower bound for $\F$ is proved in \cref{subsec:c-lower}. For the
Hanson--Wright class, a Gaussian subclass at a constant fraction of
the spectral scale gives the nonprivate term,
and \cite{kamath2022lower} establishes the privacy term
$d^{3/2}/(\varepsilon\alpha)$ under approximate DP in the high-accuracy
regime $\alpha\lesssim d^{-1/2}$. The term $d^2/\varepsilon$ follows
from a constant-separation operator-norm packing of well-conditioned
Gaussian covariances and pure-DP group privacy (cf.\ \cite{bun2019private}).
The cited Gaussian lower bounds are stated for mean-square loss. An
expected-error guarantee gives a constant-confidence guarantee by
Markov's inequality. After projection onto $\Ksig$, repeating an
estimator with fixed success probability above $1/2$ on disjoint
batches and selecting an estimate near a majority of the outputs
gives mean-square error $O(\sigma^4\alpha^2)$ with only a logarithmic
increase in sample size and no increase in the privacy budget.

\begin{corollary}[Frobenius-norm guarantee]
\label{cor:lqgem-frobenius}
Fix $0<\varepsilon\le1$, $0<\alpha\le1$, and $0<\beta<1$.
Run the operator-norm algorithm at target $\eta=\alpha/\sqrt d$.
Define
\[
 L_F=C_0\log\left(\frac{C_0d^{3/2}}{\varepsilon\alpha\beta}\right),
 \qquad
 \kappa=\begin{cases}\sqrt d,&\F,\\1,&\HW.
 \end{cases}
\]
The output is $\varepsilon$-pure DP and satisfies
$\Prob(\|\widehat\Sigma-\Sigma\|_F>\sigma^2\alpha)\leq\beta$ if
\begin{equation}
 m\geq C\left\{
 \frac{d(d+L_F)}{\alpha^2}+
 \frac{\kappa d(d+L_F)L_F}{\varepsilon\alpha}\right\}.
 \label{eq:lqgem-fbound}
\end{equation}
In particular,
\begin{equation}
 m_F=\begin{cases}
 \wtO(d^2/\alpha^2+d^{5/2}/(\varepsilon\alpha)),&\F,\\
 \wtO(d^2/\alpha^2+d^2/(\varepsilon\alpha)),&\HW.
 \end{cases}
 \label{eq:lqgem-frates}
\end{equation}
For the expected-error guarantee, run the operator-norm algorithm
at target $\alpha/(2\sqrt d)$ with failure probability
$\alpha/(2\sqrt d)$. The expected Frobenius error is at most
$\sigma^2\alpha$ provided \eqref{eq:lqgem-fbound} is used with
Frobenius accuracy $\alpha/2$ and failure probability
$\alpha/(2\sqrt d)$.
\end{corollary}
\begin{proof}
Operator-norm error $\sigma^2\eta$ implies Frobenius-norm error
$\sigma^2\alpha$. Substituting $\eta$ in \eqref{eq:lqgem-opbound} gives
\[
 C\left\{\frac{d(d+L_F)}{\alpha^2}
 +\frac{d+L_F}{\varepsilon}
 \left(dJ_\eta+\frac{\sqrt d\,a_{L_F}}{\alpha}\right)\right\}.
\]
Here $J_\eta\leq CL_F$. In the sub-Gaussian class,
$\sqrt d\,a_{L_F}=d^{3/2}L_F$; in the Hanson--Wright class,
$\sqrt d\,a_{L_F}=d\sqrt{L_F}+\sqrt d L_F\leq2dL_F$.
Since $\alpha\leq1$, the localization term is absorbed, proving
\eqref{eq:lqgem-fbound}. In particular, in the Gaussian case,
substitution gives
\[
 \wtO\left(d^2/\alpha^2+d^2/\varepsilon+
                                  d^2/(\varepsilon\alpha)\right),
\]
whose middle term is absorbed by the last. No separate Frobenius-norm
mechanism or comparison proof is required.

For the expected guarantee, both $\widehat\Sigma$ and $\Sigma$ lie
in $\Ksig$, so \cref{lem:projection} gives
$\|\widehat\Sigma-\Sigma\|_{\mathrm F}\le\sigma^2\sqrt d$.
The error is at most $\sigma^2\alpha/2$ on the success event, and
the failure event contributes at most
$\sigma^2\sqrt d\cdot\alpha/(2\sqrt d)=\sigma^2\alpha/2$.
The adjusted parameters change the sample rates only by constants
and logarithmic factors.
\end{proof}

For $d\ge2$ and sufficiently small $\alpha$, the expected-error rates
in \eqref{eq:lqgem-frates} are also tight up to logarithmic factors.
The lower bound for $\F$ is proved in \cref{subsec:c-lower}. For the
Hanson--Wright class, the Gaussian subclass gives the nonprivate
term, and \cite{kamath2022lower} establishes the privacy term
$d^2/(\varepsilon\alpha)$ under approximate DP. The same conversion
from mean-square lower bounds applies here.

\subsection{Localized Q-GEM and Its Analysis}
\label{subsec:lqgem-proof}

As in the vertical estimator, we use fixed disjoint pairs of
observations to remove the unknown mean:
\[
 Z_i^\Delta=(Z_{2i}-Z_{2i-1})/\sqrt2,
 \qquad i=1,\ldots,\lfloor m/2\rfloor.
\]
The paired observations are i.i.d. and centered, with covariance
$\Sigma$. By \cref{lem:lqgem-pairing}, they preserve directional
sub-Gaussianity with parameter $\sigma$ and, in the Hanson--Wright
case, preserve \eqref{eq:hw} with constant $C(h+1)$ in place of $h$.
All batches below consist of these paired observations.

Fix a pilot estimate $M\in\Ksig$, a radius $0<r\leq\sigma^2$, and a
fresh batch $D=(Z_1^\Delta,\ldots,Z_b^\Delta)$. The goal of this stage
is to refine $M$ by privately estimating the correction $\Sigma-M$,
rather than estimating $\Sigma$ anew. We form the residual matrices
$W_i=Z_i^\Delta(Z_i^\Delta)^\top-M$. Since $\E[W_i]=\Sigma-M$, the inner
product $\langle u,W_i\rangle$ measures the alignment of a candidate
matrix $u$ with the correction suggested by observation $Z_i^\Delta$.

Set
\begin{equation}
 W_i=Z_i^\Delta(Z_i^\Delta)^\top-M,\quad H=C_H\sqrt{d+L},\quad
 \lambda=\frac{H}{16r},\quad c=\frac{\lambda}{b},\quad
 T=C_T H(dr+\sigma^2a_L).
 \label{eq:lqgem-parameters}
\end{equation}
Equip the space $\Ssym^d$ of real symmetric $d\times d$ matrices with
the Frobenius inner product $\langle A,B\rangle=\tr(A^\top B)$.
Let $G$ be standard Gaussian on this space, with independent $N(0,1)$
coordinates in a Frobenius-orthonormal basis. Choose $C_H$ large enough that
\begin{equation}
 \Prob(\|G\|_\op>H/256)\leq 2e^{-L}.
 \label{eq:lqgem-noise}
\end{equation}
Then choose $C_T$ sufficiently large for the estimates below.

Let $\gamma_H$ be the law of $G$ conditioned on $\|G\|_\op\leq H$.
Localized \qgem~uses the score
$\sum_{i=1}^b\clip_T(\langle u,W_i\rangle)$ to tilt this reference law
by the alignments with the residuals, where $\clip_T$ clips to
$[-T,T]$. Clipping is applied to each record's contribution separately,
so replacing one record changes the score by at most $2T$, regardless
of the size of its residual. We sample $U$ according to
\begin{equation}
 \frac{dP_{M,D}}{d\gamma_H}(u)
 =\frac{1}{Z_{M,D}}\exp\left\{c\sum_{i=1}^b
                 \clip_T(\langle u,W_i\rangle)\right\},
 \qquad M^+=\Proj_{\Ksig}(M+U/\lambda).
 \label{eq:lqgem-mechanism}
\end{equation}
The exponent is measurable and bounded in absolute value by $cbT$.
Thus the normalizing constant is positive and finite, and the law
is well defined for every input batch, independently of the accuracy
of the pilot.

The draw $U$ is a correction in the mechanism's scaled coordinates,
not a covariance estimate. Write $\overline W=b^{-1}\sum_{i=1}^b W_i$.
If the score were not clipped, the exponent would be
$\lambda\langle u,\overline W\rangle$. Completing the square shows
that the resulting law would be that of $\lambda\overline W+G$
conditioned on $\|\lambda\overline W+G\|_\op\leq H$. Thus, in this
unclipped comparison, $U/\lambda$ is a noisy version of the empirical
correction $\overline W$. The actual stage also uses $U/\lambda$ as
its correction: it adds this matrix to $M$ and projects onto $\Ksig$
to obtain the updated covariance estimate $M^+$.

\begin{lemma}[One-stage privacy and refinement]
\label{lem:lqgem-stage}
For sufficiently large $C_b$, suppose
\begin{equation}
 b\geq C_b\left\{
 \frac{\sigma^4(d+L)}{r^2}+
 \frac{d+L}{\varepsilon}\left(d+\frac{\sigma^2a_L}{r}\right)\right\}.
 \label{eq:lqgem-batch}
\end{equation}
For every fixed pilot $M\in\Ksig$, the stage is $\varepsilon$-pure DP
with respect to replacement of one record in the fresh batch $D$.
If the batch consists of independent paired observations from the
specified model and $\|M-\Sigma\|_\op\leq r$, then
\begin{equation}
 \Prob(\|M^+-\Sigma\|_\op>r/2)\leq Cb e^{-L}.
 \label{eq:lqgem-contraction}
\end{equation}
\end{lemma}

\Cref{lem:lqgem-stage} separates privacy from accuracy. Privacy
holds for every fixed pilot, even if it is far from $\Sigma$. Accuracy
is local: if the current pilot is within operator-norm distance $r$
of $\Sigma$, then one release reduces the error bound to $r/2$ with
probability at least $1-Cb e^{-L}$. Thus, on the success event, $M^+$
can serve as the pilot for the next stage, with radius $r/2$ and a
fresh batch. The proof follows the analysis of \qgem~and is given
in \cref{Apx:lqgem}.

We now iterate the one-stage release on predetermined disjoint
batches. Initialize $M_0=0$, set $r_j=\sigma^2 2^{-j}$, and use
$J_\alpha$ batches. For $0\leq j<J_\alpha$, choose
\begin{equation}
 b_j=\left\lceil C_b\left\{
 \frac{\sigma^4(d+L)}{r_j^2}+
 \frac{d+L}{\varepsilon}\left(d+\frac{\sigma^2a_L}{r_j}\right)
 \right\}\right\rceil.
 \label{eq:lqgem-batches}
\end{equation}
Apply \eqref{eq:lqgem-mechanism} on batch $j$ with pilot $M_j$ and
radius $r_j$, obtaining $M_{j+1}$; release $M_{J_\alpha}$.
Even if a stage fails to attain its target accuracy, the pilots remain
in $\Ksig$. Parameters and batch sizes are fixed in advance and do not
depend on private stopping decisions.

\paragraph{Privacy.}
By \cref{lem:lqgem-stage}, for every fixed transcript prefix,
the next release is $\varepsilon$-pure DP with respect to its own batch.
Because the batches are disjoint and each stage accesses earlier
batches only through their released outputs, the parallel composition
principle \cite{mcsherry2009privacy} applies to this adaptive refinement.
Indeed, for neighboring datasets that differ in batch $k$, only the
conditional release at stage $k$ can incur a privacy loss: at every
other stage, fixing the same transcript prefix leaves both the pilot
and the current batch unchanged. Hence the full transcript is
$\varepsilon$-pure DP, and each stage may use the full budget
$\varepsilon$ rather than $\varepsilon/J_\alpha$. The final estimate
inherits this guarantee by post-processing. The argument does not
condition on any utility event. Finally, the fixed pairing maps
neighboring original datasets to paired datasets that differ in at
most one record, so the same guarantee holds for the original data.

\paragraph{Utility and sample size.}
Let $M_j$ denote the pilot at the beginning of stage $j$, and let
$E_j=\{\|M_j-\Sigma\|_\op\leq r_j\}$. The initialization ensures
$E_0$. Conditional on the previous releases, the pilot $M_j$ is
fixed and the fresh batch is independent of the past. For every
such history on which $E_j$ holds, \cref{lem:lqgem-stage} bounds
the conditional probability that $E_{j+1}$ fails by $Cb_j e^{-L}$,
since $r_{j+1}=r_j/2$. Averaging over the previous releases gives
$\Prob(E_j\cap E_{j+1}^{\,c})\leq Cb_j e^{-L}$.
Summing over the possible stages at which the first failure occurs
yields
\begin{equation}
 \Prob\left(\bigcup_{j=1}^{J_\alpha} E_j^{\,c}\right)
 \leq C e^{-L}\sum_{j=0}^{J_\alpha-1} b_j.
 \label{eq:lqgem-failure}
\end{equation}
On the complementary event, the final estimate satisfies
$\|M_{J_\alpha}-\Sigma\|_\op\leq r_{J_\alpha}\leq \sigma^2\alpha$.

By the definition of $J_\alpha$, we have $2^{J_\alpha}\leq2/\alpha$.
The geometric sums therefore satisfy
\[
 \sum_{j=0}^{J_\alpha-1}\frac{\sigma^4}{r_j^2}
 =\frac{4^{J_\alpha}-1}{3}
 \leq \frac{4}{3\alpha^2},
 \qquad
 \sum_{j=0}^{J_\alpha-1}\frac{\sigma^2}{r_j}
 =2^{J_\alpha}-1
 \leq \frac{2}{\alpha}.
\]
Substituting these bounds in \eqref{eq:lqgem-batch} and summing the
rounded batch sizes gives
\[
 \sum_{j=0}^{J_\alpha-1} b_j
 \leq C\left[
 \frac{d+L}{\alpha^2}
 +\frac{d+L}{\varepsilon}
   \left(dJ_\alpha+\frac{a_L}{\alpha}\right)
 \right].
\]
The additive $J_\alpha$ from rounding is absorbed by the term
$(d+L)dJ_\alpha/\varepsilon$, since $d,L\geq1$ and
$\varepsilon\leq1$.

The bound on $\sum_j b_j$ is polynomial in
$d,\alpha^{-1},\varepsilon^{-1},L$ and does not depend on $\sigma$.
Consequently, the logarithmic choice of $L$ in the theorem, with
$C_0$ sufficiently large, ensures that
$C e^{-L}\sum_j b_j\leq\beta$: increasing $C_0$ decreases $e^{-L}$
exponentially while increasing the batch-size bound only polynomially
in $L$. Each paired observation uses two original observations,
so the algorithm requires $2\sum_j b_j$ original observations.
The factor of two is absorbed by the constant $C$ in
\eqref{eq:lqgem-opbound}. Any extra observations are ignored.
This proves \cref{thm:lqgem-operator}.

\subsection{Discussion and Comparison with Related Work}

Directional sub-Gaussianity alone does not imply the Hanson--Wright
condition. Let $g\sim N(0,I_d)$ and let $R$, independently, equal
zero or one with equal probability. Then $Z=\sigma Rg$ is
$\sigma$-sub-Gaussian and has covariance $\sigma^2I_d/2$.
For $V=I_d$,
\[
 Z^\top VZ-\tr(V\Sigma)=\sigma^2R^2\|g\|_2^2-\sigma^2d/2.
\]
With probability $1/2$ this equals $-\sigma^2d/2$. For fixed
$t>\log4$ and fixed $h$, the Hanson--Wright threshold
$h\sigma^2(\sqrt{dt}+t)$ is $o(\sigma^2d)$. Since $1/2>2e^{-t}$,
this contradicts \eqref{eq:hw} for large $d$.
This shows that directional sub-Gaussianity does not provide the
required quadratic-form concentration; it is not an impossibility
result for every estimator. In particular, a one-sided
positive-semidefinite quadratic-form inequality centered at a scale
proxy is not a substitute for the two-sided, expectation-centered
inequality for arbitrary symmetric candidates needed here. The mixture
in this example also motivates the hard family of sub-Gaussian
distributions used in the next section.

Localized \qgem, the high-dimensional Propose-Test-Release (HPTR)
estimator of Liu et al.\ \cite{liu2022differential}, and the estimator
of Hopkins et al.\ \cite{hopkins2023robustness} all use the exponential
mechanism. They differ in how they control the sensitivity of the score.
HPTR projects each observation onto a symmetric matrix direction $V$
through the quadratic form $Z_i^\top VZ_i$, as in localized \qgem.
It then trims the tails and scores a candidate covariance by its
worst standardized discrepancy across directions. Since the
sensitivity of this score depends on the data, HPTR privately tests
whether to release the estimate, obtaining approximate
$(\varepsilon,\delta)$-DP. Hopkins et al.\ instead score a candidate
by the number of record replacements needed to make it consistent
with a robust estimator. This distance changes by at most one under
replacement; their efficient Gaussian algorithm uses sum-of-squares
certificates to implement this idea under pure DP. Localized \qgem~also
obtains pure DP, but clips each record's alignment at each localization
stage rather than certifying consistency with a robust estimator.
Hanson--Wright concentration controls the probability of clipping and
the resulting approximation error, not the sensitivity of the score.

For well-conditioned Gaussians, after pairing and at a fixed public
spectral scale and constant confidence, the three Frobenius bounds have the same
leading dependence on $d,\alpha,\varepsilon$, up to logarithmic factors:
$\widetilde O(d^2/\alpha^2+d^2/(\varepsilon\alpha))$ samples suffice.
Here the comparison uses HPTR's stated approximate-DP regime; relative
and absolute Frobenius errors are comparable up to the fixed scale
factors. Thus the contribution of localized \qgem~is not a sharper
Gaussian Frobenius rate: Hopkins et al.\ already attain that rate under
pure DP with a polynomial-time, corruption-robust algorithm. Rather,
localized \qgem~obtains absolute error without whitening or Gaussian
fourth-moment calibration, so its analysis also covers non-Gaussian
Hanson--Wright laws and singular covariances. The distinction is
clearest for operator-norm loss. The spectral preconditioner of
Hopkins et al.\ establishes resilience over all Frobenius-unit test
matrices, a stronger event than operator-norm accuracy alone requires.
Localized \qgem~instead bounds the operator norm of the sampled
correction directly. For absolute operator-norm error $\alpha\sigma^2$,
this gives the sufficient sample bound
$\widetilde O(d/\alpha^2+d^2/\varepsilon+
d^{3/2}/(\varepsilon\alpha))$. This is a clean-data guarantee under
exact sampling; it does not provide the contamination robustness of
either prior estimator or the runtime guarantee of Hopkins et al.

CoinPress \cite{biswas2020coinpress} also uses iterative confidence-region
refinement in private mean and covariance estimation. Its principal
guarantees are in zCDP and concern a relative covariance error.
Zero-concentrated differential privacy does not in general imply pure
DP at a finite privacy parameter. Here bounded scores give pure DP,
and predetermined disjoint batches give adaptive parallel composition.

For bounded data, d'Orsi and Novikov \cite{dorsi2026pure} analyze
nuclear-norm perturbation for empirical second moments of records
in the unit Euclidean ball. Their perturbation theorem gives
operator-norm error of order $d/(n\varepsilon)$ and Frobenius-norm
error of order $d^{3/2}/(n\varepsilon)$ at constant success probability,
together with computational guarantees. Their projection results
address additional sample-size and trace-sensitive regimes. These
results concern empirical second moments, rather than population
covariances of unbounded distributions.

For a comparison with $\F$, first pair the observations and let
$n=\lfloor m/2\rfloor$ be the number of paired observations. Clip each
paired vector to a public radius $R$, where
$R^2=C\sigma^2(d+\log(n/\beta))$. With probability at least $1-\beta$,
no record is changed. At constant confidence, rescaling a bounded-data
mechanism and adding sampling error gives the baseline errors,
suppressing logarithms,
\begin{align*}
 \text{operator: }&\quad
 \sigma^2\wtO\left(\sqrt{d/n}+d/n+d^2/(n\varepsilon)\right),\\
 \text{Frobenius: }&\quad
 \sigma^2\wtO\left(d/\sqrt n+d^{3/2}/n+
                                    d^{5/2}/(n\varepsilon)\right).
\end{align*}
These give the general-class sample rates in \eqref{eq:lqgem-opbound}
and \eqref{eq:lqgem-fbound} up to logarithmic factors. Thus the
general-class rates also follow from this generic clipping reduction.
Relative to that reduction, Hanson--Wright concentration improves the
privacy term proportional to $1/(\varepsilon\alpha)$ by a factor of
$\sqrt d$, while the operator-norm result retains the localization cost
$d^2/\varepsilon$. This is not a comparison against every
distribution-specific use of a bounded-data algorithm.

\section{Lower Bounds}\label{sec:lower}

We first establish lower bounds for centralized covariance estimation
over $\F$, then turn to the vertically partitioned setting. The
centralized bounds also provide the diagonal-block lower bounds needed
for the vertical Frobenius-norm characterization. The proofs of the
main lower bounds are given in \cref{sec:appendix-lower}.

\subsection{Centralized Covariance Estimation}
\label{subsec:c-lower}

\begin{theorem}[Centralized pure-DP covariance estimation over $\F$] 
\label{Thm:central-pure-minimax}
There exists a universal constant $c>0$ such that, for every $d\ge 2$,
$m\ge 1$, $\sigma>0$, and $\varepsilon>0$,
\begin{align*}
     \mathcal{R}_c(m,\varepsilon;d,\mathrm F,\F)&\ge
    c\sigma^2\min\!\left\{\sqrt{\frac {d^2} m}+\frac{d^{5/2}}{m\varepsilon},\,\sqrt{d}\right\},\\
    \mathcal{R}_c(m,\varepsilon;d,\op,\F)
    &\ge
    c\sigma^2\min\!\left\{\sqrt{\frac d m}+\frac{d^2}{m\varepsilon},\,1\right\}.
\end{align*}
\end{theorem}

Thus, when $m\varepsilon\le d^2$, the worst-case error is bounded below by
a constant fraction of the natural covariance scale: $\sigma^2\sqrt d$
in Frobenius norm and $\sigma^2$ in operator norm. 
\begin{corollary}[Sample complexity lower bounds]
\label{cor:central-pure-sample-complexity}
Let $d\geq 2$, $\varepsilon>0$, and $\sigma>0$, and let $c$ be the
constant in \cref{Thm:central-pure-minimax}. To achieve
worst-case expected error at most $\sigma^2\alpha$ over $\F$, any
centralized $\varepsilon$-DP covariance estimator requires
\[
 m=\Omega\!\left(
 \frac{d^2}{\alpha^2}+\frac{d^{5/2}}{\varepsilon\alpha}
 \right)
 \qquad\text{in Frobenius norm, for }0<\alpha<c\sqrt d,
\]
and
\[
 m=\Omega\!\left(
 \frac{d}{\alpha^2}+\frac{d^2}{\varepsilon\alpha}
 \right)
 \qquad\text{in operator norm, for }0<\alpha<c.
\]
\end{corollary}
\paragraph{Proof idea of \cref{Thm:central-pure-minimax}.}
The proof is given in \cref{sec:appendix-lower}. The sampling terms
follow from the nonprivate lower bounds recalled there, so we focus
on the privacy terms. We use the mixture family in \eqref{eq:mixed-g},
which places mass $1-\tau$ at the origin and
mass $\tau$ on a centered Gaussian. The Gaussian covariance encodes a
parameter $\theta$ in its cross-covariance block, with $\theta$ ranging
over the operator-norm unit ball in
$\mathbb{R}^{\lfloor d/2\rfloor\times\lceil d/2\rceil}$. The mixture
remains in $\F$, and its cross-covariance is
$\tau\sigma^2\theta/2$.

The mixture controls how much the private estimator can learn about
$\theta$. A sample from the mixture differs from the all-zero dataset
in at most the number of observations drawn from the Gaussian
component. Group privacy therefore bounds the mutual information
between the parameter and the estimator's output by $m\tau\varepsilon$.
In contrast, a volume bound for the parameter ball yields a
small-ball probability exponentially small in $d^2$ at Frobenius
radius proportional to $\tau\sigma^2\sqrt d$. Taking
$\tau$ proportional to $\min\{1,d^2/(m\varepsilon)\}$ and applying the
distortion-based Fano inequality gives the Frobenius privacy term. The
operator-norm privacy term then follows from
$\|A\|_{\mathrm{F}}\le \sqrt d\,\|A\|_{\mathrm{op}}$
for $d\times d$ matrices.

\begin{remark}[Gaussian versus sub-Gaussian covariance estimation]\label{re:g-vs-subg}
For $0<\varepsilon\le1$ and $m\varepsilon\gtrsim d^2$, the privacy terms
in \cref{Thm:central-pure-minimax} have an additional factor of $\sqrt d$
compared with the Gaussian lower-bound terms
$\sigma^2 d^2/(m\varepsilon)$ in Frobenius norm and
$\sigma^2 d^{3/2}/(m\varepsilon)$ in operator norm
\citep{kamath2022lower}. These Gaussian bounds are stated for
mean-square loss; the conversion to expected norm loss costs at most
logarithmic factors, as discussed after
\cref{thm:lqgem-operator-expectation}.
When $m\varepsilon\lesssim d^2$, a packing of well-conditioned
Gaussian covariances already gives lower bounds of order
$\sigma^2\sqrt d$ and $\sigma^2$, respectively, under pure DP.
In Frobenius norm the gap also yields a separation in sample
complexity: for fixed $\varepsilon$ and a sufficiently small constant
$\alpha>0$, attaining error $\alpha\sigma^2$ requires
$\Omega(d^{5/2})$ samples over $\F$, whereas
$\widetilde O(d^2)$ samples suffice for well-conditioned centered
Gaussians by private hypothesis selection \cite{bun2019private}.

The gap comes from how much the covariance can change when only
a small fraction of observations carry information about it.
In the sub-Gaussian construction, two distributions share an atom
of mass $1-\tau$, so their total variation distance is at most
$\tau$, even though their covariances can differ by order
$\tau\sigma^2\sqrt d$ in Frobenius norm. By contrast, for
well-conditioned Gaussians at scale $\sigma^2$, a small covariance
perturbation of that Frobenius size gives total variation distance
of order $\tau\sqrt d$ when $\tau\sqrt d$ is sufficiently small.
Pure DP limits distinguishability through the number of records that
must change under a coupling. The
sub-Gaussian class thus permits covariance alternatives that are
farther apart for the same number of differing records.

Without privacy, there is no corresponding gap in the worst-case
rates. For $m\gtrsim d$, the empirical covariance attains expected
errors of order $\sigma^2 d/\sqrt m$ in Frobenius norm and
$\sigma^2\sqrt{d/m}$ in operator norm over $\F$.
Matching lower bounds already hold on the well-conditioned Gaussian
subclass. Thus the larger sub-Gaussian class leaves the non-private
minimax rates unchanged but can increase the cost of pure privacy.
\end{remark}

\subsection{Vertically Partitioned Covariance Estimation}
The following risk lower bounds use a Gaussian subclass, whereas
\cref{thm:upper} holds over all of $\F$.
Throughout this subsection, $p,q,m\ge1$, $d=p+q$, $\sigma>0$, and
$0<\varepsilon_X,\varepsilon_Y\le1$. The vertical lower bounds hold
for $\mathcal C=\F$ and $\mathcal C=\G$. They also hold for
$\mathcal C=\HW$ for every fixed public $h\ge1$, by rescaling the
Gaussian constructions as in \cref{sec:appendix-lower}.
The lower bounds apply to the noninteractive protocols of
\cref{sec:model}. They also remain valid when the parties share an
independent public seed, provided each local privacy guarantee holds
for every seed and every input.
\begin{theorem}[Operator-norm lower bound]\label{thm:lower}
There is $c>0$ such that
\begin{equation}\label{eq:lower}
 \Risk(m,\varepsilon_X,\varepsilon_Y;p,q,\mathrm{op},\mathcal C)
 \ge c\sigma^2\left[\left(\rate\right)\bigwedge 1\right].
\end{equation}
\end{theorem}
Comparing the upper bound in \cref{thm:upper} and the lower bound \eqref{eq:lower} implies the following tight sample complexity.
\begin{corollary}[Tight operator-norm sample complexity]\label{cor:operator-vertical-sc}
For $0<\alpha<c<1$, where $c$ is the constant in \cref{thm:lower},
$0<\varepsilon_X,\varepsilon_Y\le1$, and $\mathcal C\in\{\F,\G,\HW\}$,
the sample complexity of achieving worst-case expected operator-norm
error at most $\sigma^2\alpha$ is given by
\[
 m_v(\alpha,\varepsilon_X,\varepsilon_Y;\op;\mathcal C)=\widetilde{\Theta}\!\left(
 \frac{d}{\alpha^2}
 \left(\frac{p}{\epsX^2}+\frac{q}{\epsY^2}\right)
 \right).
\] 
In particular, for $\varepsilon_X=\varepsilon_Y=\varepsilon$, we have
\[
 m_v(\alpha,\varepsilon,\varepsilon;\op;\mathcal C)=\widetilde{\Theta}\!\left(
 \frac{d^2}{\alpha^2\varepsilon^2}
 \right).
\] 
\end{corollary}
\begin{theorem}[Frobenius-norm lower bound]\label{thm:lower-fr}
There is $c>0$ such that
\begin{equation}\label{eq:lower-fr}
 \Risk(m,\varepsilon_X,\varepsilon_Y;p,q,\mathrm{F},\mathcal C)
 \ge c\sigma^2\left[\left(\frac{d}{\sqrt m}\wedge\sqrt d\right)+\sqrt{\min\{p,q\}}\left(\left(\sqrt{\frac{dp}{m\varepsilon_X^2}}+\sqrt{\frac{dq}{m\varepsilon_Y^2}}\right)\bigwedge 1\right)\right].
\end{equation}

\end{theorem}

\begin{corollary}[Tight Frobenius sample complexity for vertical partitioning]
\label{cor:vertical-frobenius-sample-complexity}
Let $r=\min\{p,q\}$. For a sufficiently small
constant $c_0>0$ and $0<\alpha<c_0\sqrt r$, the sample complexity
of achieving worst-case expected Frobenius error at most
$\sigma^2\alpha$ is given by
\begin{align*}
m_v(\alpha,\varepsilon_X,\varepsilon_Y;\mathrm{F};\HW)
&=
\widetilde{\Theta}
\left(
 \frac{d^2}{\alpha^2}
 +\frac{dr}{\alpha^2}
   \left(\frac{p}{\varepsilon_X^2}+\frac{q}{\varepsilon_Y^2}\right)
 +\frac{1}{\alpha}
   \left(\frac{p^2}{\varepsilon_X}+\frac{q^2}{\varepsilon_Y}\right)
 \right),\\
m_v(\alpha,\varepsilon_X,\varepsilon_Y;\mathrm{F};\F)
&=
\widetilde{\Theta}
\left(
 \frac{d^2}{\alpha^2}
 +\frac{dr}{\alpha^2}
   \left(\frac{p}{\varepsilon_X^2}+\frac{q}{\varepsilon_Y^2}\right)
 +\frac{1}{\alpha}
   \left(\frac{p^{5/2}}{\varepsilon_X}
        +\frac{q^{5/2}}{\varepsilon_Y}\right)
 \right).
\end{align*}
\end{corollary}
\begin{proof}
The Frobenius error of a covariance estimator decomposes across its
blocks. Let
\[
\Sigma=
\begin{bmatrix}
\Sigma_{XX} & \Sigma_{XY}\\
\Sigma_{XY}^{\top} & \Sigma_{YY}
\end{bmatrix},
\qquad
\widehat{\Sigma}=
\begin{bmatrix}
\widehat{\Sigma}_{XX} & \widehat{\Sigma}_{XY}\\
\widehat{\Sigma}_{XY}^{\top} & \widehat{\Sigma}_{YY}
\end{bmatrix}.
\]
Then
\begin{align}
\label{eq:blockwise-frobenius-error}
\|\widehat{\Sigma}-\Sigma\|_{\mathrm F}
&=\sqrt{
\|\widehat{\Sigma}_{XX}-\Sigma_{XX}\|_{\mathrm F}^{2}
+
\|\widehat{\Sigma}_{YY}-\Sigma_{YY}\|_{\mathrm F}^{2}
+
2\|\widehat{\Sigma}_{XY}-\Sigma_{XY}\|_{\mathrm F}^{2}}\\
&\le \|\widehat{\Sigma}_{XX}-\Sigma_{XX}\|_{\mathrm F}
+
\|\widehat{\Sigma}_{YY}-\Sigma_{YY}\|_{\mathrm F}
+
\sqrt 2\|\widehat{\Sigma}_{XY}-\Sigma_{XY}\|_{\mathrm F}
\end{align}
In particular, a full-matrix estimator with expected Frobenius error
at most $\sigma^2\alpha$ yields, by block extraction, estimators with
expected error at most $\sigma^2\alpha$ for each diagonal block and
at most $\sigma^2\alpha/\sqrt2$ for the cross-covariance block.
\Cref{thm:lower-fr} gives the first two terms of both sample
complexities.

For the diagonal-block lower bounds over $\F$, consider distributions
for which the other party's observations are identically zero. Its
message can be simulated using independent
randomness (and the public seed, if present), so block extraction
gives a centralized estimator at the privacy budget of the remaining
party. When the block dimension is at least two,
\cref{Thm:central-pure-minimax} gives the corresponding diagonal
privacy term. For a block of dimension one, that term is already
bounded by the cross-block term. In the Hanson--Wright case, both
diagonal privacy terms $p^2/(\alpha\varepsilon_X)$ and
$q^2/(\alpha\varepsilon_Y)$ are also bounded by the corresponding
cross-block terms, since $\alpha\le r$ and both privacy budgets
are at most one. This proves the lower bounds in the corollary.

Conversely, if the three block estimates each have expected Frobenius
error at most $\sigma^2\alpha/4$, then the assembled estimator has
expected Frobenius error at most $\sigma^2\alpha$. Each party uses
half its privacy budget to estimate its diagonal block via localized
\qgem~and the other half to estimate the cross-covariance block via
matched batch releases from \qgem. Each party sends both outputs
in one message, which satisfies its original privacy budget by
composition.

For the diagonal blocks, the marginal laws belong to the
corresponding distribution class. We apply
\cref{thm:lqgem-operator-expectation} at accuracies
$\alpha/(4\sqrt p)$ and $\alpha/(4\sqrt q)$, respectively, both at
most one. By the relation between the two norms, this gives the
required Frobenius error. The resulting sample requirements have the
rates in \eqref{eq:lqgem-frates}, with the additional terms
$p^2/\varepsilon_X$ and $q^2/\varepsilon_Y$ in the Hanson--Wright
case if $\alpha>1$. These terms are absorbed by the cross-block
sample requirement below because $\alpha^2\le r$.

For the cross-covariance block, let $\widehat\Sigma$ denote the
estimator in \cref{thm:upper} run with the half-budgets. Since the
rank of the cross-block error is at most $r$, we have
\begin{align}
    \sup_{P\in\F}\E_P
 \|\widehat\Sigma_{XY}-\Sigma_{XY}\|_{\mathrm{F}}&\le
 \sup_{P\in\F}\sqrt{r}\E_P
 \|\widehat\Sigma-\Sigma(P)\|_{\op}\\
&\le \sigma^2\widetilde{O}\left(\sqrt{\frac{dr}{m}\left(\frac{p}{\varepsilon_X^2}+\frac{q}{\varepsilon_Y^2}\right)}\bigwedge \sqrt r\right).
\end{align}
This gives the second term of each sample complexity in
\cref{cor:vertical-frobenius-sample-complexity}. Combining the three
block requirements proves the upper bounds.
\end{proof}

\begin{remark}[Unbalanced and balanced splits in the high-accuracy regime]\label{rem:vertical}
Suppose $\varepsilon_X=\varepsilon_Y=\varepsilon<1$. 

For an unbalanced split ($r=1$) and $0<\alpha<c_0<1$,
\begin{align*}
m_v(\alpha,\varepsilon,\varepsilon;\mathrm{F};\HW)
&=\widetilde{\Theta}\!\left(
 \frac{d^2}{\alpha^2\varepsilon^2}
 \right),\\
m_v(\alpha,\varepsilon,\varepsilon;\mathrm{F};\F)
&=\widetilde{\Theta}\!\left(
 \frac{d^2}{\alpha^2\varepsilon^2}
 +\frac{d^{5/2}}{\alpha\varepsilon}
 \right).
\end{align*}

For a balanced split ($r=d/2$) and $0<\alpha<c_0<1$,
\[
 m_v(\alpha,\varepsilon,\varepsilon;\mathrm{F};\mathcal C)
 =\widetilde{\Theta}\!\left(
 \frac{d^3}{\alpha^2\varepsilon^2}
 \right),
 \qquad \mathcal C\in\{\F,\HW\}.
\]

\end{remark}

{\bf Proof idea}. The proofs of \cref{thm:lower,thm:lower-fr} appear in
\cref{sec:appendix-lower}. 
We construct a family of centered Gaussian distributions
with covariance matrices of the form
\[
\Gamma=\frac{\tau^2}{2}
\begin{pmatrix}
I_p & \delta C\\
\delta C^\top & I_q
\end{pmatrix},
\qquad \|C\|_{\mathrm{op}}\leq 1,
\]
where $\tau^2$ is a fixed multiple of $\sigma^2$ and
$0<\delta\leq 1/2$. For the operator-norm lower bound, we further restrict the family of covariance matrices to covariance matrices with rank-one cross covariance, that is, $C=ab^\top$, where $a\in\mathbb{R}^p$ and $b\in\mathbb{R}^q$ are unit vectors. This restriction shows that our operator-norm lower bound is valid even when the estimator knows that the cross covariance is {\em rank one}.

Over this family, the marginal distributions are fixed, and only the cross-covariance varies. Thus, finding a lower bound reduces to finding a minimax lower bound for estimating just the cross-covariance matrix. Also, information about the unknown cross-covariance is available only through the dependence between the two parties' observations.

The zCDP information bound \citep{bun2016concentrated}
limits how much each private message reveals about its
local table. A conditional strong data processing inequality
(CSDPI) \citep{rahmani2025conditional} then bounds how much
this retained information can reveal about the unknown
cross-covariance when combined with the other party's
observations. Finally, a distortion-based Fano inequality
\citep{xu2016information} converts this information limit
into a lower bound on expected covariance error.

For the operator-norm privacy bound when $\min\{p,q\}\ge2$, we use the
rank-one cross-covariance family in \eqref{eq:hardfamily-2}. For the
Frobenius-norm privacy bound, the parameter ranges over the
operator-norm unit ball $K_{p,q}$, as in \eqref{eq:hardfamily-fr}.
When $\min\{p,q\}=1$, the two norms coincide on the cross-covariance
block, so the latter construction also gives the operator-norm bound.

\section{Conclusion}\label{sec:conclusion}

We introduced the Quasi-Gaussian Exponential Mechanism (\qgem),
which satisfies pure DP for every input. Under the sub-Gaussian
model, its release distribution is close in total variation to the
Gaussian target, on average over the batch. Using \qgem~to release
matched batch summaries, we characterized, up to logarithmic factors,
the minimax expected operator-norm risk for noninteractive covariance
estimation from vertically partitioned sub-Gaussian data under separate
pure DP. The lower bound shows that each party's privacy cost persists
even when the analyst observes the other party's entire table.
In the centralized setting, localized \qgem~extends known Gaussian
sample-complexity bounds to the Hanson--Wright class. Our lower bounds
show that the privacy-dependent sample-complexity terms for general
sub-Gaussian data can be larger than those for Gaussian data.

\paragraph{Future work.}
It remains open whether a polynomial-time pure-DP protocol can attain
the same rate for vertically partitioned covariance estimation and
whether interaction can improve the noninteractive rate. Extending the
characterization to more than two parties would clarify how the
minimax risk depends on the number of parties, their feature
dimensions, and their privacy budgets.

In this work, we measured covariance estimation error in absolute
operator and Frobenius norms. Much of the prior work instead measures
relative (Mahalanobis) error. When $\Sigma$ is positive definite, this
amounts to applying either norm to
$\Sigma^{-1/2}\widehat{\Sigma}\Sigma^{-1/2}-I$. Relative Frobenius
error is particularly natural for Gaussian covariance estimation:
in the small-error regime, it is equivalent, up to constant factors,
to the total variation distance between the corresponding centered
Gaussian laws. This motivates studying relative error in both the
centralized and vertical settings.

In the centralized pure-DP setting, existing preconditioning methods
use public upper and lower bounds on the spectrum of $\Sigma$, with
sample complexity depending only logarithmically on their ratio.
A similar preconditioning step may extend localized \qgem~to relative
error. The vertical setting poses a distinct obstacle: even if both
marginal covariances are identity matrices, strong cross-party
correlations can make the joint covariance arbitrarily ill-conditioned.
Separate marginal preconditioning therefore need not control the
condition number of the joint covariance, while existing centralized
preconditioners require access to each individual's full observation.
Designing a private preconditioner that accounts for cross-party
correlations without access to full records remains open.
\section{AI Statement}
AI tools (GPT-6) were used for language polishing, editing, and rephrasing the manuscript. The idea of using \qgem~ in the vertical setting and its analysis were originally developed by the authors. The idea for the lower bound was taken from the second author’s  previous work \cite{rahmani2025conditional}. In the vertical setting, GPT-6 was also used to check correctness and fix typos. GPT-6 Sol and Astra were asked to analyze \qgem~ in the centralized setting using the Hanson–Wright inequality, with a slightly different score function for the exponential mechanism. It turned out that our initial proposal could not directly yield the desired result. GPT-6 Astra then proposed {\em localized }\qgem~ and proved tight bounds for both the general sub-Gaussian class and the Hanson–Wright class using a single framework (\cref{sec:central} and \cref{Apx:lqgem}). The authors checked these proofs in detail and take full responsibility for their correctness.
\bibliography{references}

@article{juhos2024asymptotic,
  title={Asymptotic theory of Schatten classes},
  author={Juhos, Michael and Kabluchko, Zakhar and Prochno, Joscha},
  journal={arXiv preprint arXiv:2404.07145},
  year={2024}
}

@inproceedings{bao2025towards,
  author    = {Bao, Ergute and Wei, Fei and Yang, Yin and Xiao, Xiaokui and Pang, Tianyu and Du, Chao},
  title     = {Towards Learning on Vertically Partitioned Data with Distributed Differential Privacy},
  booktitle = {2025 IEEE 41st International Conference on Data Engineering (ICDE)},
  pages     = {2121--2134},
  year      = {2025},
  publisher = {IEEE},
  doi       = {10.1109/ICDE65448.2025.00161}
}

@inproceedings{alabi2023gaussian,
  author    = {Daniel Alabi and Pravesh K. Kothari and Pranay Tankala and Prayaag Venkat and Fred Zhang},
  title     = {Privately Estimating a Gaussian: Efficient, Robust, and Optimal},
  booktitle = {Proceedings of the 55th Annual ACM Symposium on Theory of Computing},
  pages     = {483--496},
  publisher = {ACM},
  year      = {2023}
}

@inproceedings{liu2022differential,
  title={Differential privacy and robust statistics in high dimensions},
  author={Liu, Xiyang and Kong, Weihao and Oh, Sewoong},
  booktitle={Conference on Learning Theory},
  pages={1167--1246},
  year={2022},
  organization={PMLR}
}

@inproceedings{amin2019covariance,
  author    = {Kareem Amin and Travis Dick and Alex Kulesza and Andr{\'e}s Mu{\~n}oz Medina and Sergei Vassilvitskii},
  title     = {Differentially Private Covariance Estimation},
  booktitle = {Advances in Neural Information Processing Systems},
  volume    = {32},
  year      = {2019}
}

@article{amorino2025componentwise,
  title={Minimax rate for multivariate data under componentwise local differential privacy constraints},
  author={Amorino, Chiara and Gloter, Arnaud},
  journal={The Annals of Statistics},
  volume={53},
  number={3},
  pages={1176--1202},
  year={2025},
  publisher={Institute of Mathematical Statistics}
}

@inproceedings{biswas2020coinpress,
  author    = {Sourav Biswas and Yihe Dong and Gautam Kamath and Jonathan Ullman},
  title     = {{CoinPress}: Practical Private Mean and Covariance Estimation},
  booktitle = {Advances in Neural Information Processing Systems},
  volume    = {33},
  year      = {2020}
}

@inproceedings{brown2023affine,
  author    = {Gavin Brown and Samuel Hopkins and Adam Smith},
  title     = {Fast, Sample-Efficient, Affine-Invariant Private Mean and Covariance Estimation for Subgaussian Distributions},
  booktitle = {Proceedings of the 36th Conference on Learning Theory},
  series    = {Proceedings of Machine Learning Research},
  volume    = {195},
  pages     = {5578--5579},
  publisher = {PMLR},
  year      = {2023}
}

@inproceedings{hopkins2023robustness,
  title={Robustness implies privacy in statistical estimation},
  author={Hopkins, Samuel B and Kamath, Gautam and Majid, Mahbod and Narayanan, Shyam},
  booktitle={Proceedings of the 55th Annual ACM Symposium on Theory of Computing},
  pages={497--506},
  year={2023}
}

@inproceedings{chakraborty2025correlation,
  author    = {Abhinav Chakraborty and Arnab Auddy and T. Tony Cai},
  title     = {When Data Can't Meet: Estimating Correlation Across Privacy Barriers},
  booktitle = {Advances in Neural Information Processing Systems},
  volume    = {38},
  year      = {2025}
}

@inproceedings{dorsi2026pure,
  author    = {Tommaso d'Orsi and Gleb Novikov},
  title     = {On Purely Private Covariance Estimation},
  booktitle = {Proceedings of the 37th International Conference on Algorithmic Learning Theory},
  series    = {Proceedings of Machine Learning Research},
  volume    = {313},
  pages     = {1--11},
  publisher = {PMLR},
  year      = {2026}
}

@inproceedings{dong2022revisited,
  author    = {Wei Dong and Yuting Liang and Ke Yi},
  title     = {Differentially Private Covariance Revisited},
  booktitle = {Advances in Neural Information Processing Systems},
  volume    = {35},
  year      = {2022}
}

@article{duchi2018minimax,
  author  = {John C. Duchi and Michael I. Jordan and Martin J. Wainwright},
  title   = {Minimax Optimal Procedures for Locally Private Estimation},
  journal = {Journal of the American Statistical Association},
  volume  = {113},
  number  = {521},
  pages   = {182--201},
  year    = {2018}
}

@inproceedings{gopi2022privateconvex,
  author    = {Sivakanth Gopi and Yin Tat Lee and Daogao Liu},
  title     = {Private Convex Optimization via Exponential Mechanism},
  booktitle = {Proceedings of the 35th Conference on Learning Theory},
  series    = {Proceedings of Machine Learning Research},
  volume    = {178},
  pages = {1948--1989},
  publisher = {PMLR},
  year      = {2022}
}

@article{hadar2019distributed,
  author  = {Uri Hadar and Ofer Shayevitz},
  title   = {Distributed Estimation of Gaussian Correlations},
  journal = {IEEE Transactions on Information Theory},
  volume  = {65},
  number  = {9},
  pages   = {5323--5338},
  year    = {2019}
}

@inproceedings{hadar2019communication,
  author    = {Uri Hadar and Jingbo Liu and Yury Polyanskiy and Ofer Shayevitz},
  title     = {Communication Complexity of Estimating Correlations},
  booktitle = {Proceedings of the 51st Annual ACM Symposium on Theory of Computing},
  pages     = {792--803},
  publisher = {ACM},
  year      = {2019}
}

@book{polyanskiy2025information,
  title={Information theory: From coding to learning},
  author={Polyanskiy, Yury and Wu, Yihong},
  year={2025},
  publisher={Cambridge university press}
}

@article{xu2016information,
  title={Information-theoretic lower bounds on Bayes risk in decentralized estimation},
  author={Xu, Aolin and Raginsky, Maxim},
  journal={IEEE Transactions on Information Theory},
  volume={63},
  number={3},
  pages={1580--1600},
  year = {2017},
  publisher={IEEE}
}

@article{chen2016bayes,
  title={On Bayes risk lower bounds},
  author={Chen, Xi and Guntuboyina, Adityanand and Zhang, Yuchen},
  journal={Journal of Machine Learning Research},
  volume={17},
  number={218},
  pages={1--58},
  year={2016}
}

@article{liu2017information,
  title={Information-theoretic perspectives on Brascamp-Lieb inequality and its reverse},
  author={Liu, Jingbo and Courtade, Thomas A and Cuff, Paul and Verdu, Sergio},
  journal={arXiv preprint arXiv:1702.06260},
  year={2017}
}

@article{carlen2009subadditivity,
  title={Subadditivity of the entropy and its relation to Brascamp--Lieb type inequalities},
  author={Carlen, Eric A and Cordero--Erausquin, Dario},
  journal={Geometric and Functional Analysis},
  volume={19},
  number={2},
  pages={373--405},
  year={2009},
  publisher={Springer}
}

@inproceedings{kamath2019learning,
  author    = {Gautam Kamath and Jerry Li and Vikrant Singhal and Jonathan Ullman},
  title     = {Privately Learning High-Dimensional Distributions},
  booktitle = {Proceedings of the 32nd Conference on Learning Theory},
  series    = {Proceedings of Machine Learning Research},
  volume    = {99},
  pages     = {1853--1902},
  publisher = {PMLR},
  year      = {2019}
}

@inproceedings{kamath2022unbounded,
  author    = {Gautam Kamath and Argyris Mouzakis and Vikrant Singhal and Thomas Steinke and Jonathan Ullman},
  title     = {A Private and Computationally-Efficient Estimator for Unbounded Gaussians},
  booktitle = {Proceedings of the 35th Conference on Learning Theory},
  series    = {Proceedings of Machine Learning Research},
  volume    = {178},
  pages     = {544--572},
  publisher = {PMLR},
  year      = {2022}
}

@misc{kamath2022lower,
  author       = {Gautam Kamath and Argyris Mouzakis and Vikrant Singhal},
  title        = {New Lower Bounds for Private Estimation and a Generalized Fingerprinting Lemma},
  howpublished = {arXiv preprint arXiv:2205.08532},
  year         = {2022}
}

@article{koltchinskii2017concentration,
  author  = {Vladimir Koltchinskii and Karim Lounici},
  title   = {Concentration Inequalities and Moment Bounds for Sample Covariance Operators},
  journal = {Bernoulli},
  volume  = {23},
  number  = {1},
  pages   = {110--133},
  year    = {2017}
}

@inproceedings{lin2024tractable,
  author    = {Yingyu Lin and Yi-An Ma and Yu-Xiang Wang and Rachel Redberg and Zhiqi Bu},
  title     = {Tractable {MCMC} for Private Learning with Pure and Gaussian Differential Privacy},
  booktitle = {International Conference on Learning Representations},
  year      = {2024}
}

@inproceedings{lin2025purifying,
  author    = {Yingyu Lin and Erchi Wang and Yi-An Ma and Yu-Xiang Wang},
  title     = {Purifying Approximate Differential Privacy with Randomized Post-Processing},
  booktitle = {Advances in Neural Information Processing Systems},
  volume    = {38},
  year      = {2025}
}

@inproceedings{mcsherry2007mechanism,
  author    = {Frank McSherry and Kunal Talwar},
  title     = {Mechanism Design via Differential Privacy},
  booktitle = {Proceedings of the 48th Annual IEEE Symposium on Foundations of Computer Science},
  pages     = {94--103},
  publisher = {IEEE},
  year      = {2007}
}

@article{mohammed2014secure,
  author  = {Noman Mohammed and Dima Alhadidi and Benjamin C. M. Fung and Mourad Debbabi},
  title   = {Secure Two-Party Differentially Private Data Release for Vertically Partitioned Data},
  journal = {IEEE Transactions on Dependable and Secure Computing},
  volume  = {11},
  number  = {1},
  pages   = {59--71},
  year    = {2014}
}

@misc{narayanan2023lower,
  author       = {Shyam Narayanan},
  title        = {Better and Simpler Lower Bounds for Differentially Private Statistical Estimation},
  howpublished = {arXiv preprint arXiv:2310.06289},
  year         = {2023}
}

@inproceedings{portella2025lower,
  author    = {Victor S. Portella and Nicholas J. A. Harvey},
  title     = {Lower Bounds for Private Estimation of Gaussian Covariance Matrices under All Reasonable Parameter Regimes},
  booktitle = {Proceedings of the 38th Conference on Learning Theory},
  series    = {Proceedings of Machine Learning Research},
  volume    = {291},
  pages     = {4640--4667},
  publisher = {PMLR},
  year      = {2025}
}

@inproceedings{rahmani2024distributed,
  author    = {Mohammad Reza Rahmani and Mohammad Hossein Yassaee and Mohammad Ali Maddah-Ali and Mohammad Reza Aref},
  title     = {Fundamental Limits of Distributed Covariance Matrix Estimation under Communication Constraints},
  booktitle = {Proceedings of the 41st International Conference on Machine Learning},
  series    = {Proceedings of Machine Learning Research},
  volume    = {235},
  pages     = {41927--41958},
  publisher = {PMLR},
  year      = {2024}
}

@misc{rahmani2025conditional,
  author       = {Mohammad Reza Rahmani and Mohammad Hossein Yassaee and Mohammad Reza Aref},
  title        = {Fundamental Limits of Distributed Covariance Matrix Estimation via a Conditional Strong Data Processing Inequality},
  howpublished = {arXiv preprint arXiv:2507.16953},
  year         = {2025}
}

@misc{ranbaduge2022vfl,
  author       = {Thilina Ranbaduge and Ming Ding},
  title        = {Differentially Private Vertical Federated Learning},
  howpublished = {arXiv preprint arXiv:2211.06782},
  year         = {2022}
}

@misc{tajeddine2020sharing,
  author       = {Razane Tajeddine and Joonas Jalko and Samuel Kaski and Antti Honkela},
  title        = {Privacy-Preserving Data Sharing on Vertically Partitioned Data},
  howpublished = {arXiv preprint arXiv:2010.09293},
  year         = {2020}
}

@article{tang2021publication,
  author = {Tang, Peng and
          Cheng, Xiang and
          Su, Sen and
          Chen, Rui and
          Shao, Huaxi},
  title   = {Differentially Private Publication of Vertically Partitioned Data},
  journal = {IEEE Transactions on Dependable and Secure Computing},
  volume  = {18},
  number  = {2},
  pages   = {780--795},
  year    = {2021}
}

@article{Rudelson2013,
author = {Mark Rudelson and Roman Vershynin},
title = {{Hanson-Wright inequality and sub-gaussian concentration}},
volume = {18},
journal = {Electronic Communications in Probability},
number = {none},
publisher = {Institute of Mathematical Statistics and Bernoulli Society},
pages = {1 -- 9},
year = {2013},
doi = {10.1214/ECP.v18-2865},
URL = {https://doi.org/10.1214/ECP.v18-2865}
}

@book{vershynin2018high,
  author    = {Roman Vershynin},
  title     = {High-Dimensional Probability: An Introduction with Applications in Data Science},
  publisher = {Cambridge University Press},
  year      = {2018}
}

@article{Adamczak2015,
author = {Radoslaw Adamczak},
title = {{A note on the Hanson-Wright inequality for random vectors with dependencies}},
volume = {20},
journal = {Electronic Communications in Probability},
number = {none},
publisher = {Institute of Mathematical Statistics and Bernoulli Society},
pages = {1 -- 13},
year = {2015},
doi = {10.1214/ECP.v20-3829},
URL = {https://doi.org/10.1214/ECP.v20-3829}
}

@article{adamczak2010quantitative,
  title={Quantitative estimates of the convergence of the empirical covariance matrix in log-concave ensembles},
  author={Adamczak, Rados{\l}aw and Litvak, Alexander and Pajor, Alain and Tomczak-Jaegermann, Nicole},
  journal={Journal of the American Mathematical Society},
  volume={23},
  number={2},
  pages={535--561},
  year={2010}
}

@article{zhivotovskiy2024dimension,
  title={Dimension-free bounds for sums of independent matrices and simple tensors via the variational principle},
  author={Zhivotovskiy, Nikita},
  journal={Electronic Journal of Probability},
  volume={29},
  pages={1--28},
  year={2024},
  publisher={The Institute of Mathematical Statistics and the Bernoulli Society}
}

@inproceedings{wang2015posterior,
  author    = {Yu-Xiang Wang and Stephen E. Fienberg and Alexander J. Smola},
  title     = {Privacy for Free: Posterior Sampling and Stochastic Gradient Monte Carlo},
  booktitle = {Proceedings of the 32nd International Conference on Machine Learning},
  series    = {Proceedings of Machine Learning Research},
  volume    = {37},
  pages     = {2493--2502},
  publisher = {PMLR},
  year      = {2015}
}

@misc{xu2019vertical,
  author       = {Depeng Xu and Shuhan Yuan and Xintao Wu},
  title        = {Achieving Differential Privacy in Vertically Partitioned Multiparty Learning},
  howpublished = {arXiv preprint arXiv:1911.04587},
  year         = {2019}
}

@article{zhang2025verticalpca,
  author  = {Junming Zhang and Jingru Wang and Shigong Long and Guangyuan Liu and Lun Wang and Di Yang},
  title   = {Vertical Partitioned High-Dimensional Data Publishing with Differential Privacy Principal Component Analysis},
  journal = {Neurocomputing},
  volume  = {655},
  pages   = {131415},
  year    = {2025}
}

@inproceedings{mcsherry2009privacy,
  author    = {McSherry, Frank D.},
  title     = {Privacy Integrated Queries: An Extensible Platform
               for Privacy-Preserving Data Analysis},
  booktitle = {Proceedings of the 2009 ACM SIGMOD International
               Conference on Management of Data},
  pages     = {19--30},
  year      = {2009},
  doi       = {10.1145/1559845.1559850}
}

@inproceedings{dwork2006calibrating,
  title={Calibrating noise to sensitivity in private data analysis},
  author={Dwork, Cynthia and McSherry, Frank and Nissim, Kobbi and Smith, Adam},
  booktitle={Theory of cryptography conference},
  pages={265--284},
  year={2006},
  organization={Springer}
}

@article{dwork2014algorithmic,
  author  = {Cynthia Dwork and Aaron Roth},
  title   = {The Algorithmic Foundations of Differential Privacy},
  journal = {Foundations and Trends in Theoretical Computer Science},
  volume  = {9},
  number  = {3--4},
  pages   = {211--407},
  year    = {2014}
}

@article{ashtiani2020near,
  title={Near-optimal sample complexity bounds for robust learning of gaussian mixtures via compression schemes},
  author={Ashtiani, Hassan and Ben-David, Shai and Harvey, Nicholas JA and Liaw, Christopher and Mehrabian, Abbas and Plan, Yaniv},
  journal={Journal of the ACM (JACM)},
  volume={67},
  number={6},
  pages={1--42},
  year={2020},
  publisher={ACM, New York, NY, USA}
}

@inproceedings{bun2016concentrated,
  title={Concentrated differential privacy: Simplifications, extensions, and lower bounds},
  author={Bun, Mark and Steinke, Thomas},
  booktitle={Theory of cryptography conference},
  pages={635--658},
  year={2016},
  organization={Springer}
}

@article{bun2019private,
  title={Private hypothesis selection},
  author={Bun, Mark and Kamath, Gautam and Steinke, Thomas and Wu, Steven Z},
  journal={Advances in Neural Information Processing Systems},
  volume={32},
  year={2019}
}
\bibliographystyle{alpha}
\clearpage
\appendix
\section{Probabilistic Preliminaries}\label{app:probability}
This appendix collects the concentration bounds used in our proofs.
We first give estimates for sub-Gaussian sums, vector norms, averaged
outer products, and quadratic forms, including Hanson--Wright
concentration after pairing. The second subsection gives a
spherical-coordinate bound used in the lower-bound analysis.
\\
Throughout, $c,C>0$ denote universal constants whose values may
change from line to line.

\subsection{Sub-Gaussian estimates}\label{app:concentration}

\begin{lemma}[Scalar sub-Gaussian tails, cf. \cite{vershynin2018high}]
\label[lemma]{lem:sgsum}
Let $V$ be centered and $s$-sub-Gaussian. If $s>0$, then
\[
 \max\{\PP(V>t),\PP(V<-t)\}\le e^{-t^2/(2s^2)},
 \qquad
 \PP(|V|>t)\le 2e^{-t^2/(2s^2)}
 \qquad(t\ge 0).
\]

\end{lemma}

\begin{lemma}[Independent sub-Gaussian sums, \cite{vershynin2018high}]
\label[lemma]{lem:sg-independent-sum}
For independent centered $s_i$-sub-Gaussian variables
$V_i$ and real numbers $a_i$, the sum $S=\sum_i a_iV_i$ is
sub-Gaussian with parameter
$\bigl(\sum_i a_i^2s_i^2\bigr)^{1/2}$.
\end{lemma}

\begin{remark}[Gaussian case]
For a centered Gaussian scalar $G\sim N(0,\tau^2)$ with $\tau\ge0$,
\begin{equation}\label{eq:gausspsi}
 \E e^{\lambda G}=e^{\lambda^2\tau^2/2}
 \qquad(\lambda\in\R).
\end{equation}
For a centered Gaussian vector with covariance $\Gamma$,
each projection onto a unit vector $v$ is Gaussian with variance
$v^\top\Gamma v$. The identity above therefore shows that the
vector is directionally $s$-sub-Gaussian exactly when
$\Gamma\preceq s^2I$.
\end{remark}

The scalar tail bound controls each fixed projection of a
sub-Gaussian vector. To control its Euclidean norm, we combine
these bounds over a finite net of the unit sphere.

\begin{lemma}[Norm bound from directional tails]
\label[lemma]{lem:sgnorm}
Let $W\in\R^r$ be a centered, directionally $s$-sub-Gaussian
vector in the sense of \eqref{eq:psi-vec}. Then, for $t\ge0$,
\[
 \PP\bigl(\|W\|_2>4s(\sqrt r+t)\bigr)\le e^{-t^2}.
\]
Consequently, if $W_1,\ldots,W_b$ are independent centered,
directionally $s$-sub-Gaussian vectors, then
\[
 \PP\!\left(\left\|\sum_{i=1}^bW_i\right\|_2
 >4s\sqrt b(\sqrt r+t)\right)\le e^{-t^2}.
\]
\end{lemma}

\begin{proof}

Let $\mathcal N$ be a $1/2$-net of the unit sphere
$\mathbb{S}^{r-1}$ with $|\mathcal N|\le5^r$.
By \cite[Exercise 4.4.2]{vershynin2018high}, for every $w\in\R^r$,
\begin{equation}\label{eq:netvector}
 \|w\|_2\le2\max_{v\in\mathcal N}\langle v,w\rangle.
\end{equation}
Each projection $\langle v,W\rangle$ is $s$-sub-Gaussian.
A union bound and \cref{lem:sgsum} therefore give, for $u>0$,
\[
 \PP(\|W\|_2>2u)
 \le\sum_{v\in\mathcal N}\PP(\langle v,W\rangle>u)
 \le5^r e^{-u^2/(2s^2)}.
\]
Taking $u=s\sqrt{2(r\log5+t^2)}$ makes the right-hand side
equal to $e^{-t^2}$. Since
$2u\le2\sqrt{2\log5}s(\sqrt r+t)<4s(\sqrt r+t)$,
this proves the first claim.

For the second claim, fix $v\in\R^r$.
The variables $\langle v,W_i\rangle$ are independent and
$s\|v\|_2$-sub-Gaussian.
By \cref{lem:sg-independent-sum}, their sum is
$s\sqrt b\,\|v\|_2$-sub-Gaussian. Thus $\sum_{i=1}^bW_i$
is directionally $s\sqrt b$-sub-Gaussian, and the first claim
applies with this parameter.
\end{proof}

We next give concentration bounds for products of sub-Gaussian
variables.

\begin{lemma}[Concentration of averaged outer products]
\label[lemma]{lem:lqgem-crossconcentration}
Let $n,a,b$ be positive integers, and let
$(A_\ell,D_\ell)\in\R^a\times\R^b$, $\ell=1,\ldots,n$,
be independent copies of $(A,D)$.
Suppose $A$ and $D$ are centered and directionally $s_A$- and
$s_D$-sub-Gaussian, respectively, with $s_A,s_D\ge0$.
Dependence within each pair is allowed. Then, for every $t\ge0$,
\begin{equation}\label{eq:lqgem-crossconcentration}
 \PP\left(
 \left\|\frac1n\sum_iA_iD_i^\top-\E[AD^\top]\right\|_\op
 >Cs_As_D\left[\sqrt{\frac{a+b+t}{n}}
 +\frac{a+b+t}{n}\right]\right)
 \le e^{-t}
\end{equation}
for a universal constant $C$.
\end{lemma}

\begin{proof}

The following inequality is shown in  \citep[Proposition~C.1]{rahmani2024distributed},
\[
 \PP\left(
 \left\|\frac1n\sum_iA_iD_i^\top-\E[AD^\top]\right\|_\op
 \ge 10s_As_Du\right)
 \le\exp\left((a+b)\log9-n\min\{u,u^2\}\right).
\]
Taking
\[
 u=\sqrt{\frac{(a+b)\log9+t}{n}}
   +\frac{(a+b)\log9+t}{n}
\]
and adjusting the universal constant $C$ gives
\eqref{eq:lqgem-crossconcentration}.
\end{proof}
\subsection{Sub-exponential random variables}
 The $\psi_1$ sub-exponential norm of a real random variable $X$ is
\[
 \|X\|_{\psi_1}
 :=\inf\bigl\{s>0:\E\exp(|X|/s)\le2\bigr\},
\]
with $\inf\varnothing=\infty$.
We call $X$ \emph{sub-exponential} with parameter $s$ if
$\|X\|_{\psi_1}\le s$; no centering is required.
\begin{lemma}[Sub-exponential bound for quadratic forms]
Let $Y\in\R^d$ be centered and directionally $\sigma$-sub-Gaussian,
with $\Sigma=\Cov(Y)$.
Then, for every deterministic matrix $B\in\R^{d\times d}$,
the centered quadratic form $Y^\top BY-\tr(B\Sigma)$ is
sub-exponential. More precisely,
\begin{equation}
 \|\langle B,YY^\top-\Sigma\rangle\|_{\psi_1}
 \le C\sigma^2\|B\|_*,
 \label{eq:nuclear}
\end{equation}
where the inner product is the Frobenius inner product and
$\|B\|_*$ is the nuclear norm of $B$, namely the sum of its
singular values.
\end{lemma}

\begin{proof}
Since $YY^\top-\Sigma$ is symmetric, only the symmetric part
$S=(B+B^\top)/2$ contributes to the inner product. Moreover,
$\|S\|_*\le(\|B\|_*+\|B^\top\|_*)/2=\|B\|_*$.
Write $S=\sum_{i=1}^d\lambda_i u_i u_i^\top$ with orthonormal
eigenvectors $u_i$. Then
\[
 \langle B,YY^\top-\Sigma\rangle
 =\sum_{i=1}^d\lambda_i
 \bigl((u_i^\top Y)^2-\E(u_i^\top Y)^2\bigr).
\]
Each $u_i^\top Y$ is $\sigma$-sub-Gaussian, so
$\|(u_i^\top Y)^2\|_{\psi_1}\le C\sigma^2$
\citep{vershynin2018high}.
Also, Jensen's inequality gives
$\|\E W\|_{\psi_1}\le\|W\|_{\psi_1}$, so the triangle inequality
yields $\|W-\E W\|_{\psi_1}\le2\|W\|_{\psi_1}$.
Applying these bounds term by term gives
\[
 \|\langle B,YY^\top-\Sigma\rangle\|_{\psi_1}
 \le2\sum_{i=1}^d|\lambda_i|\|(u_i^\top Y)^2\|_{\psi_1}
 \le2C\sigma^2\|S\|_*
 \le2C\sigma^2\|B\|_*.
\]
\end{proof}
\subsection{Closedness of Hanson-Wright family under pairing}
For the centralized estimator, we use predetermined disjoint pairs
\begin{equation}
 Z_i^\Delta=(Z_{2i}-Z_{2i-1})/\sqrt2,
 \qquad i=1,\ldots,\lfloor m/2\rfloor.
 \label{eq:lqgem-pairing}
\end{equation}
These vectors are independent and centered, have covariance $\Sigma$,
and preserve directional sub-Gaussianity \eqref{eq:psi-vec} with
the same $\sigma$. Replacing one original record changes at most
one paired record. Pairing therefore preserves replacement adjacency
and costs a factor of two in sample size.
The following lemma shows that the Hanson--Wright condition is
also preserved, up to a dimension-independent constant.

\begin{lemma}[Bilinear concentration and pairing]
\label{lem:lqgem-pairing}
For independent centered vectors $Z,Z'\in\R^d$ satisfying
\eqref{eq:psi-vec}, any deterministic matrix $B\in\R^{d\times d}$,
and $t\ge1$,
\begin{equation}
 \PP\left(|Z^\top BZ'|>
 C\sigma^2(\|B\|_F\sqrt t+\|B\|_\op t)\right)\le2e^{-t}.
 \label{eq:lqgem-bilinear}
\end{equation}
If $Z,Z'$ are independent copies from a law in $\HW$, not
necessarily centered, then $(Z-Z')/\sqrt2$ satisfies
\eqref{eq:hw} with constant $C(h+1)$.
\end{lemma}

\begin{proof}
For the first claim, the cases $B=0$ or $\sigma=0$ are immediate.
Otherwise, condition on $Z'$ and apply \eqref{eq:psi-vec}.
Introducing an independent standard Gaussian $g\sim N(0,I_d)$
and applying \eqref{eq:psi-vec} again gives, for
$|\theta|<1/(\sigma^2\|B\|_\op)$,
\begin{align*}
 \E e^{\theta Z^\top BZ'}
 &\le\E e^{\sigma^2\theta^2\|BZ'\|_2^2/2}
 =\E_g\E_{Z'}e^{\sigma\theta\langle g,BZ'\rangle}\\
 &\le\E_g e^{\sigma^4\theta^2\|B^\top g\|_2^2/2}
 =\det(I-\sigma^4\theta^2BB^\top)^{-1/2}.
\end{align*}
For $|\theta|\le c/(\sigma^2\|B\|_\op)$, the logarithm of
the last expression is at most
$C\sigma^4\theta^2\|B\|_F^2$.
Chernoff bounds for both signs prove \eqref{eq:lqgem-bilinear}.

For the second claim, we may assume that $Z,Z'$ are centered,
since subtracting their common mean leaves their difference
unchanged and preserves the concentration assumptions.
Let $\Sigma=\Cov(Z)=\Cov(Z')$.
For symmetric $B$ and $Y=(Z-Z')/\sqrt2$,
\[
 Y^\top BY-\tr(B\Sigma)
 =\tfrac12(Z^\top BZ-\tr(B\Sigma))
 +\tfrac12({Z'}^\top BZ'-\tr(B\Sigma))-Z^\top BZ'.
\]
Apply \eqref{eq:hw} to the two quadratic forms and
\eqref{eq:lqgem-bilinear} to the bilinear form, all at
$t+\log3$. A union bound gives \eqref{eq:hw} with constant
$C(h+1)$.
\end{proof}

\subsection{Spherical coordinate bounds}

By rotational invariance, a bound on the first coordinate of a
uniform spherical direction also bounds its alignment with any
fixed unit vector.

\begin{lemma}\label{le:first-coordinate}
Let $d\ge2$, and let $X=(X_1,\ldots,X_d)$ be uniformly
distributed on the unit sphere $\mathbb{S}^{d-1}\subset\R^d$.
For any $t\in(0,1)$,
\begin{equation}
 \PP(|X_1|>t)
 \le2\exp\left(-\frac{(d-1)t^2}{2}\right).
\end{equation}
In particular, for $t\ge1/\sqrt2$,
\begin{equation}
 \PP(|X_1|>t)
 \le\min\left\{
 2\exp\left(-\frac{(d-1)t^2}{2}\right),\frac12
 \right\}.
\end{equation}
\end{lemma}

\begin{proof}
Let $g=(g_1,\ldots,g_d)\sim N(0,I_d)$.
By rotational invariance, we may take $X=g/\|g\|_2$.
By symmetry around zero,
$\PP(|X_1|>t)=2\PP(X_1>t)$.

For $t\in(0,1)$, the event $\{X_1>t\}$ is equivalent to
\begin{equation}
 g_1>\frac{t}{\sqrt{1-t^2}}\sqrt{Y},
 \qquad Y=\sum_{i=2}^d g_i^2.
\end{equation}
Since $g_1$ is independent of $Y$, conditioning on $Y$ and
applying the standard Gaussian tail bound
$\PP(g_1>x)\le e^{-x^2/2}$ for $x\ge0$ gives
\begin{equation}
 \PP(X_1>t\mid Y)
 \le\exp\left(-\frac{t^2}{2(1-t^2)}Y\right).
\end{equation}
Taking the expectation over $Y$ and using
$\E[e^{-\lambda g_i^2}]=(1+2\lambda)^{-1/2}$
for $\lambda\ge0$, we obtain
\begin{align}
 \PP(X_1>t)
 &\le\E\left[
 \exp\left(-\frac{t^2}{2(1-t^2)}
 \sum_{i=2}^d g_i^2\right)\right]\notag\\
 &=\prod_{i=2}^d\E\left[
 \exp\left(-\frac{t^2}{2(1-t^2)}g_i^2\right)\right]\notag\\
 &=\left(1+\frac{t^2}{1-t^2}\right)^{-(d-1)/2}
 =(1-t^2)^{(d-1)/2}.
\end{align}
Using $1-u\le e^{-u}$ and symmetry proves the first bound.

For $t\ge1/\sqrt2$, the same spherical representation gives
\begin{align}
 \PP(|X_1|>t)
 &\le\PP\left(|X_1|^2>\frac12\right)\notag\\
 &=\PP\left(g_1^2>\sum_{i=2}^d g_i^2\right)\notag\\
 &\le\PP(g_1^2>g_2^2)
 =\frac12,
\end{align}
where the final equality follows because $g_1^2$ and $g_2^2$
are independent and identically distributed continuous random
variables.
\end{proof}

\section{Spherical Laplace baseline}\label{app:baselines}

To cover distributions in $\F$ with arbitrary means, we use the
paired observations $Z_i^\Delta=(X_i^\Delta,Y_i^\Delta)$ defined
in \eqref{eq:lqgem-pairing}. These observations are independent
and centered, have covariance $\Sigma$, and preserve directional
sub-Gaussianity with parameter $\sigma$. Each party forms its
block of the paired observations locally.
Throughout, $m$ denotes the number of original records.
We assume $\sigma>0$; if $\sigma=0$, the covariance is zero
and constant messages suffice.

For the centered matched observations, the outer product of
the two unclipped batch sums, divided by the batch size, is
unbiased for the cross-covariance.

\subsection{Laplace releases and covariance estimation}

For a local batch $W=(W_1,\ldots,W_b)\in(\R^r)^b$ and a fixed
radius $R>0$, define
\[
 \bar W_i=\frac{W_i}{\max\{1,\|W_i\|_2/R\}},
 \qquad S_R=\sum_{i=1}^b\bar W_i.
\]
Replacing one record changes $S_R$ by at most $2R$ in Euclidean norm.

\begin{proposition}[Privacy of the Laplace release]
\label{prop:baseline-laplace}
For $0<\varepsilon\le1$, release $S_R+E$, where $E\in\R^r$ is sampled
independently of the data from the spherical Laplace distribution
with density
\[
 f(z)\propto e^{-\varepsilon\|z\|_2/(2R)},
 \qquad z\in\R^r.
\]
The release satisfies pure $\varepsilon$-DP.
\end{proposition}

\begin{proof}
Put $\lambda=\varepsilon/(2R)$. For neighboring input batches,
the triangle inequality gives
\[
 \frac{f(y-S_R)}{f(y-S_R')}
 \le e^{\lambda\|S_R-S_R'\|_2}\le e^\varepsilon.
\]
\end{proof}

Let $V=(S_R+E)/\sqrt b$ be the normalized release.
For each fixed batch, averaging over the centered noise gives
\[
 \E_E[VV^\top]
 =\frac{S_RS_R^\top}{b}+\Cov(E/\sqrt b).
\]
For the diagonal-block estimates, we therefore subtract
this known noise covariance. The following lemma computes it.

\begin{lemma}[Covariance of the normalized Laplace noise]
\label{lem:baseline-laplace-covariance}
For the noise $E$ in \cref{prop:baseline-laplace},
\begin{equation}\label{eq:laplace-batch-variance}
 \Cov(E/\sqrt b)
 =\frac{4(r+1)R^2}{b\varepsilon^2}I_r.
\end{equation}
\end{lemma}

\begin{proof}
Put $\lambda=\varepsilon/(2R)$.
Integrating over directions gives the radius $T=\|E\|_2$
a density proportional to $t^{r-1}e^{-\lambda t}$ for $t>0$.
Thus $T$ has a Gamma distribution with shape $r$ and rate
$\lambda$. Therefore,
\[
 \E T^2=\Var(T)+(\E T)^2
 =\frac r{\lambda^2}+\frac{r^2}{\lambda^2}.
\]
Symmetry and rotational invariance give
$\Cov(E)=(\E T^2/r)I_r$. Dividing by $b$ proves
\eqref{eq:laplace-batch-variance}.
\end{proof}

A radius of order $\sigma\sqrt r$, up to logarithmic factors,
makes record clipping rare under the sub-Gaussian model.
The normalized noise variance is then of order
$\sigma^2r^2/(b\varepsilon^2)$ in each unit direction.
Keeping it at the data scale $\sigma^2$ calls for batches of order
$r^2/\varepsilon^2$, up to logarithmic factors.

Use $L$ from \eqref{eq:L}, with $m$ denoting the number of original
records, and set
\begin{equation}\label{eq:baseline-calibration}
 R_r=C_R\sigma(\sqrt r+L),
 \qquad
 B_0=\left\lceil C_0\left(
 1+\frac{(p+L^2)^2}{\varepsilon_X^2}
   +\frac{(q+L^2)^2}{\varepsilon_Y^2}
 \right)\right\rceil,
\end{equation}
with sufficiently large universal constants $C_R,C_0$.

If $\rho=\sqrt{dB_0/m}\ge1/4$, both parties release constants
and the analyst sets $\widehat\Sigma_{\mathrm{Lap}}=0$.
Otherwise, partition the paired observations into the fixed batches
\[
 n=\lfloor m/(2B_0)\rfloor,
 \qquad
 I_\ell=\{(\ell-1)B_0+1,\ldots,\ell B_0\},
 \quad \ell=1,\ldots,n.
\]
Let $U_\ell,V_\ell$ be the spherical Laplace releases of the
corresponding batches of $X_i^\Delta$ and $Y_i^\Delta$, with
parameters $(p,R_p,\varepsilon_X)$ and $(q,R_q,\varepsilon_Y)$,
respectively. All noises are mutually independent and independent
of the data. The local messages are
$T_X=(U_1,\ldots,U_n)$ and $T_Y=(V_1,\ldots,V_n)$.
Define
\[
 W_\ell^{\mathrm{Lap}}
 =\begin{pmatrix}
 U_\ell/\sqrt{B_0}\\
 V_\ell/\sqrt{B_0}
 \end{pmatrix},
 \qquad
 D_{\mathrm{Lap}}
 =\diag\!\left(
 \frac{4(p+1)R_p^2}{B_0\varepsilon_X^2}I_p,
 \frac{4(q+1)R_q^2}{B_0\varepsilon_Y^2}I_q
 \right),
\]
and, using the eigenvalue clipping in \eqref{eq:projection}, set
\[
 \widehat\Sigma_{\mathrm{Lap}}
 =\Proj_{\Ksig}\!\left(
 \frac1n\sum_{\ell=1}^n
 W_\ell^{\mathrm{Lap}}(W_\ell^{\mathrm{Lap}})^\top
 -D_{\mathrm{Lap}}\right).
\]

\begin{proposition}[Covariance error with Laplace noise]
\label{prop:baseline-laplace-risk}
The protocol is noninteractive, and its local messages satisfy
pure $\varepsilon_X$-DP and pure $\varepsilon_Y$-DP, respectively.
Moreover,
\[
 \sup_{P\in\F}\E_P
 \|\widehat\Sigma_{\mathrm{Lap}}-\Sigma(P)\|_{\op}
 \le C\sigma^2\left(\sqrt{\frac{dB_0}{m}}\wedge1\right).
\]
Consequently,
\begin{equation}\label{eq:baseline-laplace-risk}
 \sup_{P\in\F}\E_P
 \|\widehat\Sigma_{\mathrm{Lap}}-\Sigma(P)\|_{\op}
 \le \widetilde O\!\left(
 \sigma^2\left[
 \sqrt{\frac dm}
 +\sqrt{\frac{dp^2}{m\varepsilon_X^2}}
 +\sqrt{\frac{dq^2}{m\varepsilon_Y^2}}
 \right]\wedge\sigma^2\right).
\end{equation}
\end{proposition}

\begin{proof}
Replacing one original record affects at most one paired record
in each local table, and hence at most one batch per party.
Privacy follows from \cref{prop:baseline-laplace} and parallel
composition over the disjoint batches. The constant messages
in the zero-estimator branch also satisfy both privacy budgets.

Fix $P\in\F$ and write $\Sigma=\Sigma(P)$. For $\rho\ge1/4$,
the zero estimate has loss at most
$\sigma^2\le4\sigma^2(\rho\wedge1)$. Suppose $\rho<1/4$.
Then
\begin{equation}\label{eq:laplace-baseline-batchcount}
 \frac{m}{4B_0}\le n\le\frac{m}{2B_0},
 \qquad \frac dn\le\frac{4dB_0}{m}<\frac14.
\end{equation}

Laplace noise is not sub-Gaussian. Put $r_X=p$, $r_Y=q$ and
$\lambda_J=\varepsilon_J/(2R_{r_J})$ for $J\in\{X,Y\}$.
To construct comparison noises, realize each Laplace noise as
\[
 E_{J,\ell}=\sqrt{A_{J,\ell}}\,G_{J,\ell},
 \qquad
 G_{J,\ell}\sim N(0,I_{r_J}),
 \qquad
 A_{J,\ell}\sim\operatorname{Gamma}\!\left(
 \frac{r_J+1}{2},\ \text{rate}=\frac{\lambda_J^2}{2}\right).
\]
All latent variables are mutually independent and independent
of the data. In the mixture density, the powers of $a$ from
the Gaussian and Gamma densities combine to $a^{-1/2}$.
The representation follows from the identity
\[
 \int_0^\infty a^{-1/2}
 e^{-(\lambda_J^2a+\|z\|_2^2/a)/2}\,da
 =\frac{\sqrt{2\pi}}{\lambda_J}e^{-\lambda_J\|z\|_2}.
\]
Set
\[
 a_J=\frac{8(r_J+L^2)}{\lambda_J^2},
 \qquad
 \bar A_{J,\ell}=\min\{A_{J,\ell},a_J\},
 \qquad
 E_{J,\ell}^*=\sqrt{\bar A_{J,\ell}}\,G_{J,\ell}.
\]
The Gamma MGF gives
$\PP(A_{J,\ell}>t)\le2^{(r_J+1)/2}e^{-\lambda_J^2t/4}$.
Evaluating and integrating this bound above $a_J$ yields
\[
 \PP(A_{J,\ell}>a_J)\le e^{-2L^2},
 \qquad
 \E(A_{J,\ell}-\bar A_{J,\ell})
 \le\frac4{\lambda_J^2}e^{-2L^2}.
\]
By \eqref{eq:baseline-calibration}, $a_J/B_0\le C\sigma^2$.
For $v\in\R^{r_J}$ and $t\in\R$, the conditional Gaussian MGF
therefore gives
\[
 \E e^{t\langle v,E_{J,\ell}^*/\sqrt{B_0}\rangle}
 =\E e^{t^2\bar A_{J,\ell}\|v\|_2^2/(2B_0)}
 \le e^{C\sigma^2t^2\|v\|_2^2/2}.
\]

Use the unclipped paired observations and these capped noises
to form
\[
 W_\ell^*
 =\frac1{\sqrt{B_0}}\left(
 \sum_{i\in I_\ell}Z_i^\Delta+
 \begin{pmatrix}E_{X,\ell}^*\\E_{Y,\ell}^*\end{pmatrix}\right),
 \qquad
 D_*=\diag\!\left(
 \frac{\E\bar A_{X,1}}{B_0}I_p,
 \frac{\E\bar A_{Y,1}}{B_0}I_q\right).
\]
The vectors are centered, directionally $C\sigma$-sub-Gaussian,
and independent across batches, with covariance $\Sigma+D_*$.
Since $\E A_{J,1}=(r_J+1)/\lambda_J^2$, the correction
$D_{\mathrm{Lap}}$ corresponds to the uncapped noise covariance.
Using this correction for the capped noises leaves a bias
bounded by
\[
 \|D_*-D_{\mathrm{Lap}}\|_{\op}
 =\max_J\frac{\E(A_{J,1}-\bar A_{J,1})}{B_0}
 \le C\sigma^2e^{-2L^2}.
\]
For
\[
 \widehat\Sigma_*^{\raw}
 =\frac1n\sum_{\ell=1}^nW_\ell^*(W_\ell^*)^\top-D_{\mathrm{Lap}},
 \qquad
 \widehat\Sigma_*=\Proj_{\Ksig}(\widehat\Sigma_*^{\raw}),
\]
\cref{lem:crossconcentration} thus gives
\begin{equation}\label{eq:laplace-comparison-risk}
 \E\|\widehat\Sigma_*^{\raw}-\Sigma\|_{\op}
 \le C\sigma^2\left(
 \sqrt{\frac dn}+\frac dn+e^{-2L^2}\right).
\end{equation}

The actual and comparison releases coincide on
\[
 \mathcal G=
 \bigcap_{i=1}^{nB_0}
 \{\|X_i^\Delta\|_2\le R_p,\ \|Y_i^\Delta\|_2\le R_q\}
 \cap
 \bigcap_{\ell=1}^n\bigcap_{J\in\{X,Y\}}
 \{A_{J,\ell}\le a_J\}.
\]
By \cref{lem:sgnorm} and the Gamma tail bound,
\[
 \PP(\mathcal G^c)
 \le4nB_0e^{-L^2}+2ne^{-2L^2}
 \le6me^{-L^2}\le m^{-2}.
\]

If $\delta=\|\widehat\Sigma_*^{\raw}-\Sigma\|_{\op}$,
every eigenvalue of $\widehat\Sigma_*^{\raw}$ lies in
$[-\delta,\sigma^2+\delta]$. Clipping changes the raw estimate
by at most $\delta$:
\[
 \|\widehat\Sigma_*-\widehat\Sigma_*^{\raw}\|_{\op}\le\delta.
\]
The triangle inequality gives
$\|\widehat\Sigma_*-\Sigma\|_{\op}\le2\delta$.
Both projected estimates have loss at most $\sigma^2$ and
agree on $\mathcal G$, so
\[
 \begin{aligned}
 \E\|\widehat\Sigma_{\mathrm{Lap}}-\Sigma\|_{\op}
 &\le2\E\|\widehat\Sigma_*^{\raw}-\Sigma\|_{\op}
       +\sigma^2\PP(\mathcal G^c)\\
 &\le C\sigma^2\sqrt{\frac{dB_0}{m}}.
 \end{aligned}
\]
The last step uses \eqref{eq:laplace-baseline-batchcount} and
the choice of $L$. Combining the two branches and substituting
\eqref{eq:baseline-calibration} proves the result uniformly over
$P\in\F$.
\end{proof}

The privacy terms in the Laplace upper bound contain $p^2$ and
$q^2$, rather than the $p$ and $q$ in the Q-GEM upper bound:
larger batches leave fewer independent products to average.
For $p=q=d/2$ and $\varepsilon_X=\varepsilon_Y=\varepsilon$,
the privacy contribution in \eqref{eq:baseline-laplace-risk} is
$\widetilde O(\sigma^2d^{3/2}/(\varepsilon\sqrt m))$,
compared with $\widetilde O(\sigma^2d/(\varepsilon\sqrt m))$
for Q-GEM. This is a comparison of the two upper bounds,
not a lower bound for all estimators using spherical Laplace releases.

\subsection{Motivation for Q-GEM}
\label{subsec:baseline-obstacle}

The spherical Laplace release incurs normalized noise variance
of order $\sigma^2r^2/(b\varepsilon^2)$ in each direction, up to
logarithmic factors.
Subtracting the known noise covariance removes its contribution
to the expected outer product, but the random noise terms still
fluctuate from batch to batch. Indeed, the normalized Laplace
release $V=(S_R+E)/\sqrt b$ satisfies
\[
 VV^\top-\Cov(E/\sqrt b)
 =\frac{S_RS_R^\top}{b}
  +\frac{S_RE^\top+ES_R^\top}{b}
  +\frac{EE^\top-\Cov(E)}{b}.
\]
The last two terms have expectation zero over the noise for each
fixed batch, but remain random.
The preceding analysis controls these fluctuations by using large
batches, leaving fewer independent products to average.
The goal is to retain useful batch summaries with smaller batches
while maintaining pure DP.

For a local batch $W=(W_1,\ldots,W_b)$ of independent centered
records drawn from a common distribution, write
$S_W=\sum_{i=1}^bW_i$ for its unclipped sum.
Under the sub-Gaussian model, $S_W/\sqrt b$ has the same covariance
as one record and remains directionally $\sigma$-sub-Gaussian.
Our statistical target is a release that behaves like this
normalized sum plus independent, centered noise with standard
deviation at most $C\sigma$ in every unit direction.

Writing the Gaussian density as an exponential tilt makes each
record's contribution explicit. Start with a standard Gaussian
density on candidate outputs $u$, and multiply it by
$\exp(c\langle u,W_i\rangle)$ for each record, where
$c>0$ is fixed independently of the data. For a fixed batch,
\[
 \exp\!\left(-\frac12\|u\|_2^2
             +c\sum_{i=1}^b\langle u,W_i\rangle\right)
 \propto
 \exp\!\left(-\frac12\|u-cS_W\|_2^2\right).
\]
Thus the tilt shifts the Gaussian mean to $cS_W$ while keeping
its conditional covariance equal to $I_r$. Each record contributes
to the sampling density through the scalar alignment
$\langle u,W_i\rangle$.

The ideal Gaussian release is $\widetilde U=cS_W+\xi$, with
$\xi\sim N(0,I_r)$ independent of the batch. After normalization,
\[
 \frac{\widetilde U}{c\sqrt b}
 =\frac{S_W}{\sqrt b}+\frac{\xi}{c\sqrt b},
 \qquad
 \E\left[\frac{\widetilde U\widetilde U^\top}{bc^2}\right]
 =\Cov(W_1)+\frac{1}{bc^2}I_r.
\]
The noise correction is explicit. If $1/(c\sqrt b)\le C\sigma$,
the normalized output is also directionally
$C\sigma$-sub-Gaussian.
For the ideal Gaussian releases, independent noises at the two
parties preserve the expected matched cross-products.
After subtracting the known noise covariance from the diagonal
blocks, averaging $n$ independent matched summaries gives
expected operator-norm error at most
$C\sigma^2(\sqrt{d/n}+d/n)$ by \cref{lem:crossconcentration}.
A larger admissible $c$ therefore allows this noise scale to
be attained with fewer records per batch.

The ideal Gaussian release does not satisfy pure DP, because
distinct Gaussian shifts have unbounded likelihood ratios.
To obtain privacy, we restrict candidate outputs to a public
ball $\|u\|_2\le H$ and clip each alignment before adding the
scores. For fixed $u$ in this ball, $\langle u,W_i\rangle$ has
sub-Gaussian parameter at most $\sigma H$.
This motivates the threshold $\sigma HL$, rather than the
deterministic bound $RH$ obtained by clipping the whole record.
Clipping bounds each record's score contribution for every input;
calibrating $c$ to this bound gives pure DP.
The smaller alignment threshold allows a larger coefficient
at a given output radius.

The remaining difficulty is to control clipping for the sampled
output, which depends on the record whose alignment is being tested.
A fixed-direction tail bound alone is insufficient.
The analysis uses privacy to compare the actual output with one
obtained after replacing the tested record by zero, making the
comparison output independent of that record.
It also controls clipping and the output restriction under the
Gaussian target. Choosing $H$ and $c$ jointly keeps the private
release close to the target on average over the data and ensures
$1/(c\sqrt b)\le C\sigma$ with batches of order
$r/\varepsilon^2$, up to logarithmic factors.
This leaves more matched products to average and replaces the
$p^2,q^2$ terms in the Laplace upper bound by $p,q$.

\section{Analysis of Q-GEM and Its Applications}
\label{app:channel}

We first establish the Gaussian approximation and normalized-noise
guarantee of \qgem~(\cref{prop:linear,le:overall}).
We then complete the proof of the upper bound for vertically
partitioned covariance estimation (\cref{thm:upper}) and prove
the one-stage refinement guarantee of localized \qgem~for
centralized covariance estimation (\cref{lem:lqgem-stage}).

\subsection{Analysis of Q-GEM}
\label{app:design}
\label{app:batchalgebra}
\label{subsec:clipping}\label{subsec:extreme_regimes}
\label{subsec:batched_architecture}\label{subsec:dp_vs_zcdp}

Fix positive integers $r,b$, a public scale $\sigma>0$,
a clipping parameter $L\ge1$, and a privacy budget
$0<\varepsilon\le1$.
Let $W=(W_1,\ldots,W_b)$ consist of independent centered,
directionally $\sigma$-sub-Gaussian vectors in $\R^r$, and write
$S_W=\sum_{i=1}^bW_i$ for their sum. Let $\xi\sim N(0,I_r)$
be independent of the batch. The output radius $H>0$ and signal
coefficient $c>0$ depend only on public parameters, not on the
realized batch.

For each realized $W$, let $P^{(W)}$ denote the conditional
clipped-alignment release distribution in \eqref{eq:qgem},
and let $R^{(W)}=N(cS_W,I_r)$ denote the conditional Gaussian
target. Thus the ideal output is $cS_W+\xi$.
The notation $\E_W$ denotes expectation over the random batch;
probabilities under $P^{(W)}$ and $R^{(W)}$ already average
over the release randomness.

Each alignment is clipped to $[-\sigma HL,\sigma HL]$.
The coefficient in \eqref{eq:Hc} makes its contribution to the
exponent at most $\varepsilon/4$ in absolute value, as used in
\cref{lem:channelprivacy}. The radius in \eqref{eq:Hc} also ensures
$H\ge8(\sqrt r+L)$ and
$c\sigma\sqrt b=\varepsilon\sqrt b/(4LH)\le1$.
These bounds control the norm of the Gaussian target and the
sub-Gaussian scale of its random shift.

We compare the two distributions on outputs for which no
alignment is clipped and the output restriction is satisfied.
For a fixed realized batch, define
\[
 \begin{aligned}
 A(W)&=\{u\in\R^r:|\langle u,W_i\rangle|\le \sigma HL
                  \text{ for every }i\},\\
 D_H&=\{u\in\R^r:\|u\|_2\le H\},\qquad E_W=A(W)\cap D_H.
 \end{aligned}
\]
On $E_W$, no alignment is clipped, so the contribution of the
records to the exponent in \eqref{eq:qgem} equals
$c\langle u,S_W\rangle$. Completing the square gives
\[
 -\tfrac12\|u\|_2^2+c\langle u,S_W\rangle
 =-\tfrac12\|u-cS_W\|_2^2+\tfrac12\|cS_W\|_2^2.
\]
Thus the densities of $P^{(W)}$ and $R^{(W)}$ are proportional
on $E_W$, and their conditional distributions given $E_W$
coincide:
\[
 P^{(W)}(\cdot\mid E_W)=R^{(W)}(\cdot\mid E_W).
\]
The set $E_W$ has positive probability under both distributions
because it contains a neighborhood of zero.

Let $p^{(W)}$ and $r^{(W)}$ be the densities of $P^{(W)}$ and
$R^{(W)}$, respectively. Then
\begin{align}
 1-\TV(P^{(W)},R^{(W)})
 &=\int_{\R^r}\min\{p^{(W)}(u),r^{(W)}(u)\}\,du\notag\\
 &\ge\int_{E_W}\min\{p^{(W)}(u),r^{(W)}(u)\}\,du\notag\\
 &=\min\{P^{(W)}(E_W),R^{(W)}(E_W)\},
\end{align}
where the last equality follows from the equality of the
conditional distributions on $E_W$.
This yields
\begin{equation}\label{eq:three-errors}
 \begin{aligned}
 \TV(P^{(W)},R^{(W)})
 &\le\max\{P^{(W)}(E_W^c),R^{(W)}(E_W^c)\}\\
 &\le P^{(W)}(A(W)^c)+R^{(W)}(A(W)^c)+R^{(W)}(D_H^c).
 \end{aligned}
\end{equation}
The first two terms measure alignment clipping under the private
release and the Gaussian target, respectively. The third measures
the Gaussian target leaving the output ball. There is no
corresponding term for the private release because
$P^{(W)}(D_H)=1$. We bound these three terms in turn, after
averaging over the batch.

\paragraph{Clipping under the private release.}
An output drawn from $P^{(W)}$ depends on the same record whose
alignment we want to bound. To remove this dependence, replace
that record by zero and use privacy to bound the cost of the
replacement.

Fix $i\in\{1,\ldots,b\}$ and let $W^{(i=0)}$ be the batch
obtained by replacing $W_i$ by zero. For $w\in\R^r$, define
$\mathcal{E}(w)=\{u\in\R^r:|\langle u,w\rangle|>\sigma HL\}$.
For each realized batch, \cref{lem:channelprivacy} gives
\[
 P^{(W)}(\mathcal{E}(W_i))
 \le e^\varepsilon
 P^{(W^{(i=0)})}(\mathcal{E}(W_i)).
\]
The event is held fixed in this comparison, even though it uses
the realized value of $W_i$. The replacement batch need not follow
the statistical model, because privacy holds for every input batch.

Draw the batch from the model, then draw $U^{(i)}$ conditionally
from $P^{(W^{(i=0)})}$ using fresh randomness. This conditional
distribution depends only on the other records
$\{W_j:j\neq i\}$, so $U^{(i)}$ is independent of $W_i$.
Also, $\|U^{(i)}\|_2\le H$ almost surely.
For any fixed $u$ in this ball, $\langle u,W_i\rangle$ is
centered and has sub-Gaussian parameter at most
$\sigma\|u\|_2\le\sigma H$. Applying the two-sided scalar
sub-Gaussian tail bound in \cref{lem:sgsum} yields
\[
 \PP(|\langle u,W_i\rangle|>\sigma HL)\le2e^{-L^2/2}.
\]
Independence lets us average this bound over $U^{(i)}$:
\[
 \E_W P^{(W^{(i=0)})}(\mathcal{E}(W_i))
 =\PP\bigl(|\langle U^{(i)},W_i\rangle|>\sigma HL\bigr)
 \le2e^{-L^2/2}.
\]
Multiplying this bound by $e^\varepsilon$ in the privacy comparison
and taking a union bound over
$A(W)^c=\bigcup_{i=1}^b\mathcal{E}(W_i)$ gives
\begin{equation}\label{eq:actual-clipping}
 \E_W P^{(W)}(A(W)^c)\le2be^\varepsilon e^{-L^2/2}.
\end{equation}
The privacy comparison thus allows us to use a fixed-direction
tail bound for the data-dependent private output.

\paragraph{Clipping under the Gaussian target.}
Fix $i$ and condition on $W_i=w$. Write
\[
 \langle cS_W+\xi,w\rangle=\mu_w+V_w,\qquad
 \mu_w=c\|w\|_2^2,\qquad
 V_w=c\sum_{j\ne i}\langle W_j,w\rangle+\langle\xi,w\rangle.
\]
The terms in $V_w$ are conditionally independent and centered, so
$V_w$ is sub-Gaussian with parameter
\[
 \nu_w=\|w\|_2\sqrt{1+c^2\sigma^2(b-1)}
 \le\|w\|_2(1+c\sigma\sqrt b).
\]
By \cref{lem:sgnorm},
\[
 \PP(\|W_i\|_2>4\sigma(\sqrt r+L))\le e^{-L^2}.
\]
For $\|w\|_2\le4\sigma(\sqrt r+L)$, \eqref{eq:Hc} gives
\[
 \frac{\mu_w}{\sigma HL}
 \le\frac{4\varepsilon(\sqrt r+L)^2}{L^2H^2}
 \le\frac1{16},
 \qquad
 \frac{\nu_w}{\sigma H}
 \le\frac{4(\sqrt r+L)}{H}
       \left(1+\frac{\varepsilon\sqrt b}{4LH}\right)
 \le1.
\]
Thus clipping implies $|V_w|>15\sigma HL/16$. By
\cref{lem:sgsum}, the conditional clipping probability is at most
$2\exp(-225L^2/512)\le2e^{-L^2/3}$. If $\nu_w=0$, this
probability is zero for such $w$.

Averaging over $W_i$ gives
\[
 \E_W R^{(W)}(\mathcal E(W_i))
 \le e^{-L^2}+2e^{-L^2/3}
 \le3e^{-L^2/3}.
\]
Taking a union bound over the $b$ records yields
\begin{equation}\label{eq:ideal-clipping}
 \E_W R^{(W)}(A(W)^c)\le3be^{-L^2/3}.
\end{equation}

\paragraph{The Gaussian target outside the output ball.}
It remains to bound the probability of the Gaussian target
leaving $D_H$:
\begin{equation}\label{eq:radial-error-0}
 \E_W R^{(W)}(D_H^c)
 =\PP(\|cS_W+\xi\|_2>H).
\end{equation}
Here $S_W$ and $\xi$ are independent, and are directionally
sub-Gaussian with parameters $\sigma\sqrt b$ and $1$,
respectively. Thus $cS_W+\xi$ is centered and directionally
sub-Gaussian with parameter
\[
 \sqrt{1+b(c\sigma)^2}
 \le1+\frac{\varepsilon\sqrt b}{4LH}\le2.
\]
Since $H\ge8(\sqrt r+L)$, applying the vector norm bound in
\cref{lem:sgnorm} with $t=L$ yields
\begin{equation}\label{eq:radial-error}
 \PP(\|cS_W+\xi\|_2>H)
 \le\PP\left(\|cS_W+\xi\|_2>8(\sqrt r+L)\right)
 \le e^{-L^2}.
\end{equation}

Averaging \eqref{eq:three-errors} over $W$ and substituting
\eqref{eq:actual-clipping},\eqref{eq:ideal-clipping} and \eqref{eq:radial-error}
in it, gives
\[
 \begin{aligned}
 \E_W\TV(P^{(W)},R^{(W)})
 &\le 2be^\varepsilon e^{-L^2/2}
       +3be^{-L^2/3}+e^{-L^2}\\
 &\le (2e+4)be^{-L^2/3}
 <10be^{-L^2/3},
 \end{aligned}
\]
where we used $\varepsilon\le1$ and $b\ge1$.
This proves \eqref{eq:linear}.

\paragraph{Scale of the normalized Gaussian target.}
The normalized Gaussian target is
$(cS_W+\xi)/(c\sqrt b)=S_W/\sqrt b+\xi/(c\sqrt b)$.
By \cref{lem:sg-independent-sum}, applied to each unit projection,
$S_W/\sqrt b$ is centered and directionally
$\sigma$-sub-Gaussian. The independent Gaussian term has
directional sub-Gaussian parameter $1/(c\sqrt b)$.

The condition $b\ge32L^2(r+L^2)/\varepsilon^2$ implies
$\varepsilon\sqrt b\ge4L(\sqrt r+L)$, since
$(\sqrt r+L)^2\le2(r+L^2)$. Substituting \eqref{eq:Hc} gives
\[
 \frac{1}{c\sqrt b}
 =\sigma\left(1+\frac{32L(\sqrt r+L)}{\varepsilon\sqrt b}\right)
 \le9\sigma.
\]
Multiplying the moment-generating functions of the two independent
terms shows that the normalized target is directionally
sub-Gaussian with parameter at most
$\sqrt{82}\,\sigma\le10\sigma$. This proves
\cref{le:overall}.

\subsection{Vertically partitioned covariance estimation}
\label{app:upper}

We complete the proof of \cref{thm:upper} for the estimator in
\cref{sec:estimator}, using the common batch size $B$ from
\eqref{eq:B}. The paired observations in \eqref{eq:lqgem-pairing}
are centered, so the Gaussian approximation established above
applies to each local batch. As in the Laplace baseline,
$m$ denotes the number of original records.

\paragraph{The zero estimator and privacy.}
Write $d=p+q$ and $\rho=\sqrt{dB/m}$.
If $\rho\ge1/4$, outputting zero gives
\[
 \sup_{P\in\F}\E_P\|0-\Sigma(P)\|_{\op}
 \le\sigma^2\le4\sigma^2(\rho\wedge1).
\]
Constant releases are $0$-DP. Henceforth suppose $\rho<1/4$ and
fix $P\in\F$, writing $\Sigma=\Sigma(P)$.
Since $m/B>16d$, the inequality $\lfloor t\rfloor\ge t/2$ for
$t\ge2$ gives
\[
 \frac{m}{4B}\le n=\left\lfloor\frac{m}{2B}\right\rfloor
 \le\frac{m}{2B},
 \qquad
 \frac dn\le4\rho^2<\frac14.
\]
The fixed sets $I_1,\ldots,I_n$ from \cref{sec:estimator}
partition the first $nB$ paired observations into batches of size
$B$.

A replacement of one original record affects at most one paired
record in each local table, and hence at most one full-budget
release per party.
By \cref{lem:channelprivacy} and parallel composition across
disjoint batches, the local messages satisfy $\varepsilon_X$-DP
and $\varepsilon_Y$-DP, respectively. The releases are
noninteractive, and all analyst operations are post-processing.
These guarantees hold for every input table.

\paragraph{Projection and bounded loss.}
Projection preserves the risk rate and gives a uniform loss bound,
which is needed to transfer accuracy using total variation.
The projection $\Proj_{\Ksig}$ clips eigenvalues to $[0,\sigma^2]$.

\begin{lemma}[Projection and bounded loss]
\label[lemma]{lem:projection}
For every symmetric $M\in\R^{d\times d}$ and every $\Sigma\in\Ksig$,
\[
 \|\Proj_{\Ksig}(M)-\Sigma\|_{\op}
 \le2\|M-\Sigma\|_{\op}.
\]
If also $A\in\Ksig$, then $\|A-\Sigma\|_{\op}\le\sigma^2$.
\end{lemma}

\begin{proof}
Set $\delta=\|M-\Sigma\|_{\op}$. The operator-norm bound means
$-\delta I_d\preceq M-\Sigma\preceq\delta I_d$.
Combining this with $0\preceq\Sigma\preceq\sigma^2I_d$ yields
\[
 -\delta I_d\preceq M\preceq(\sigma^2+\delta)I_d.
\]
Every eigenvalue of $M$ is therefore at distance at most $\delta$
from $[0,\sigma^2]$. Clipping changes $M$ by at most $\delta$
in operator norm, and the triangle inequality gives
\[
 \|\Proj_{\Ksig}(M)-\Sigma\|_{\op}
 \le\|\Proj_{\Ksig}(M)-M\|_{\op}+\|M-\Sigma\|_{\op}
 \le2\delta.
\]
For the loss bound, $A,\Sigma\in\Ksig$ imply
$-\sigma^2I_d\preceq A-\Sigma\preceq\sigma^2I_d$, so
$\|A-\Sigma\|_{\op}\le\sigma^2$.
\end{proof}

Let $\widetilde\Sigma=\Proj_{\Ksig}(\widetilde\Sigma^{\raw})$.
The lemma applies to the ideal risk bound in
\eqref{eq:rawrisk-app} and bounds both the actual and ideal
losses by $\sigma^2$.

\paragraph{Transfer to the private transcript.}
Let $\Pi$ and $\widetilde\Pi$ denote the actual and ideal
transcripts, each consisting of the $2n$ local batch releases.
Conditional on the original dataset $D=(Z_1,\ldots,Z_m)$,
the independent release randomness makes each transcript's
distribution factor into $2n$ release distributions. Write
$P_j(\cdot\mid D)$ and $R_j(\cdot\mid D)$ for the actual and
ideal distributions of release $j$.
When two product laws differ in only one factor, their total
variation distance equals the distance between those two factor
laws. Replacing the $2n$ factors one at a time and using the
triangle inequality gives
\begin{equation}\label{eq:product-TV}
 \TV\bigl(\Dist(\Pi\mid D),\Dist(\widetilde\Pi\mid D)\bigr)
 \le\sum_{j=1}^{2n}
 \TV\bigl(P_j(\cdot\mid D),R_j(\cdot\mid D)\bigr).
\end{equation}
Both experiments use the same distribution for $D$.
Averaging the conditional bound and applying the average
total variation estimate in \eqref{eq:linear} to each local batch
of size $B$, with its corresponding dimension and privacy budget,
therefore yields
\begin{equation}\label{eq:mixture-TV}
 \begin{split}
 \TV(\Dist(\Pi),\Dist(\widetilde\Pi))
 &\le\E_D\sum_{j=1}^{2n}
 \TV\bigl(P_j(\cdot\mid D),R_j(\cdot\mid D)\bigr)\\
 &\le20nBe^{-L^2/3}
 \le20me^{-L^2/3}
 \le m^{-2}.
 \end{split}
\end{equation}
The last inequality follows from the choice of $L$ in
\eqref{eq:L}, which gives $L^2\ge9\log(3m)$.

For any transcript value $t$, let $\widehat\Sigma(t)$ be the
projected estimator computed from that transcript.
For the fixed covariance $\Sigma$, its loss
$f(t)=\|\widehat\Sigma(t)-\Sigma\|_{\op}$ lies in $[0,\sigma^2]$
by \cref{lem:projection}.
For any two transcript laws $\mu,\nu$, the variational formula
\citep{polyanskiy2025information}
\[
 \TV(\mu,\nu)
 =\sup_{0\le g\le1}\bigl(\E_\mu g-\E_\nu g\bigr)
\]
therefore gives
\[
 \E_\mu f-\E_\nu f
 \le\sigma^2\TV(\mu,\nu).
\]
Applying this bounded-loss inequality to the actual and ideal
transcript laws, and using \cref{lem:projection},
\eqref{eq:mixture-TV}, and \eqref{eq:rawrisk-app}, gives
\begin{equation}\label{eq:transfer}
 \begin{aligned}
 \E\|\widehat\Sigma-\Sigma\|_{\op}
 &\le\E\|\widetilde\Sigma-\Sigma\|_{\op}
       +\sigma^2\TV(\Dist(\Pi),\Dist(\widetilde\Pi))\\
 &\le2\E\|\widetilde\Sigma^{\raw}-\Sigma\|_{\op}
       +\sigma^2m^{-2}\\
 &\le C\sigma^2\sqrt{d/n}+\sigma^2m^{-2}\\
 &\le C\sigma^2\rho+\sigma^2m^{-2}
 \le C\sigma^2\rho.
 \end{aligned}
\end{equation}
The last two inequalities use $d/n\le4\rho^2$ and
$m^{-2}\le m^{-1/2}\le\rho$, since $dB\ge1$.
All bounds are uniform over $P\in\F$. Combining this estimate with
the zero-estimator regime proves \cref{thm:upper}.

\subsection{Centralized covariance estimation}
\label{Apx:lqgem}

We prove \cref{lem:lqgem-stage}.
Fix a pilot $M\in\Ksig$, a radius $0<r\le\sigma^2$,
and a fresh batch $D=(Z_1^\Delta,\ldots,Z_b^\Delta)$ of
paired observations. Use $a_L$ from \eqref{eq:tailfactor}
and the parameters in \eqref{eq:lqgem-parameters}, with
$L\ge1$ and $0<\varepsilon\le1$.
Assume that $b$ satisfies \eqref{eq:lqgem-batch}.
Recall that $W_i=Z_i^\Delta(Z_i^\Delta)^\top-M$.
Throughout the proof, $\E_D$ denotes expectation over the
fresh batch.

\paragraph{Privacy.}
Replacing one record in $D$ changes the exponent in
\eqref{eq:lqgem-mechanism} by at most $2cT$.
The normalizing constant contributes at most another $2cT$
to the log-likelihood ratio, so the release is $4cT$-DP.
The updated estimate $M^+$ inherits this guarantee by post-processing.
The sufficient condition
\begin{equation}
 b\geq4\lambda T/\varepsilon
 =\frac{C_T H^2}{4\varepsilon}
       \left(d+\frac{\sigma^2a_L}{r}\right)
 \label{eq:lqgem-privacycal}
\end{equation}
follows from \eqref{eq:lqgem-batch}.
Privacy requires the pilot to be fixed, but does not require
any bound on its error.

For the utility analysis, write $\Sigma=\Sigma(P)$ and assume
$\|M-\Sigma\|_\op\le r$.
For a deterministic symmetric matrix $u$ with
$\|u\|_\op\le H$, the pilot drift is bounded by
\begin{equation}
 |\langle u,\Sigma-M\rangle|
 \le\|u\|_\op\|\Sigma-M\|_*
 \le dHr.
 \label{eq:lqgem-drift}
\end{equation}
The centered alignment is
$\langle u,W_i\rangle-\langle u,\Sigma-M\rangle
=\langle u,Z_i^\Delta(Z_i^\Delta)^\top-\Sigma\rangle$.
For the general sub-Gaussian class, \eqref{eq:nuclear} and
$\|u\|_*\le dH$ give a tail threshold of $C\sigma^2dHL$,
with probability of exceeding this threshold at most $2e^{-L}$.
For the Hanson--Wright class, \cref{lem:lqgem-pairing}
preserves the Hanson--Wright condition up to a constant
depending only on $h$. Hence \eqref{eq:hw} and
$\|u\|_F\le\sqrt dH$ give the corresponding threshold
$C_h\sigma^2H(\sqrt{dL}+L)$.
Combining these bounds with \eqref{eq:lqgem-drift}, the choice
of a sufficiently large $C_T$ in \eqref{eq:lqgem-parameters}
ensures that
\[
 \PP(|\langle u,W_i\rangle|>T)\le2e^{-L}
 \qquad\text{for every deterministic $u$ with $\|u\|_\op\le H$}.
\]

\paragraph{Agreement with the Gaussian target.}
Let $R_{M,D}$ be the conditional law of
\begin{equation}
 U^*=c\sum_iW_i+G,
 \label{eq:lqgem-ideal}
\end{equation}
where $G$ is independent of $D$.
Its raw estimate satisfies the exact identity
\begin{equation}
 M+U^*/\lambda=b^{-1}\sum_iZ_i^\Delta(Z_i^\Delta)^\top+G/\lambda.
 \label{eq:lqgem-cancellation}
\end{equation}
Define the agreement region
\[
 E_D=\{u:\|u\|_\op\le H,\quad
                    |\langle u,W_i\rangle|\le T\text{ for all }i\}.
\]
Completing the square shows that the densities of $P_{M,D}$
and $R_{M,D}$ are proportional on $E_D$, so their conditional
distributions given $E_D$ coincide. This region contains a
neighborhood of zero in the space of symmetric matrices and
therefore has positive probability under both distributions.
The same overlap argument as in \eqref{eq:three-errors} gives
\begin{equation}
 \TV(P_{M,D},R_{M,D})\le P_{M,D}(E_D^c)+R_{M,D}(E_D^c).
 \label{eq:lqgem-agreement}
\end{equation}
Both terms must be controlled; a bound on the Gaussian target
alone is not sufficient.

\paragraph{Clipping under the private release.}
Replace $Z_i^\Delta$ by zero and draw the corresponding private
release $U^{(i)}$ using fresh randomness.
Since the pilot is fixed and the records are independent,
$U^{(i)}$ is independent of $W_i$.
Moreover, $\|U^{(i)}\|_\op\le H$.
Conditioning on $U^{(i)}$ and using the alignment bound gives
\[
 \PP(|\langle U^{(i)},W_i\rangle|>T)\le2e^{-L}.
\]
For each realized dataset, apply privacy to the fixed event
$\{u:|\langle u,W_i\rangle|>T\}$, and then average over the batch.
Thus
\[
 \E_D P_{M,D}(|\langle U,W_i\rangle|>T)
 \le2e^{\varepsilon-L}.
\]
The private release already satisfies the output restriction, so
a union bound over the $b$ records gives
\begin{equation}
 \E_D P_{M,D}(E_D^c)\le2be^{\varepsilon-L}.
 \label{eq:lqgem-privateclip}
\end{equation}
The replacement dataset need not satisfy the statistical model,
since privacy holds for every input dataset.

\paragraph{Clipping under the Gaussian target.}
Write $U^*=V_i+cW_i$, where
$V_i=c\sum_{j\ne i}W_j+G$ is independent of $W_i$.
The statistical term in \eqref{eq:lqgem-batch} and
\eqref{eq:lqgem-crossconcentration}, applied to identical
pairs $(Z_j^\Delta,Z_j^\Delta)$, imply
\begin{equation}
 \begin{aligned}
 \left\|b^{-1}\sum_j
 \left(Z_j^\Delta(Z_j^\Delta)^\top-\Sigma\right)\right\|_\op
 &\le r/16,\\
 \left\|b^{-1}\sum_{j\ne i}
 \left(Z_j^\Delta(Z_j^\Delta)^\top-\Sigma\right)\right\|_\op
 &\le r/16,
 \end{aligned}
 \label{eq:lqgem-empirical-small}
\end{equation}
each except with probability $2e^{-L}$.
For the second inequality, apply the concentration bound to
$b-1$ observations and multiply by $(b-1)/b$, so the denominator
remains $b$. The bound is immediate when the sum is empty.
The linear Bernstein term is also controlled because
$r\le\sigma^2$.

Combining the first empirical bound with the Gaussian noise
bound in \eqref{eq:lqgem-noise} gives
\[
 \|U^*\|_\op
 \le\lambda(r+r/16)+H/256
 =18H/256<H/2
\]
on the corresponding event.
The same estimate applies to $V_i$, whose pilot contribution
is $\lambda(b-1)(\Sigma-M)/b$.
Therefore,
\begin{equation}
 \PP(\|U^*\|_\op>H)+\PP(\|V_i\|_\op>H/2)
 \le Ce^{-L}.
 \label{eq:lqgem-support}
\end{equation}
Conditioning on $V_i$ and using its independence of $W_i$,
we apply the alignment bound to $2V_i$ whenever
$\|V_i\|_\op\le H/2$. This gives
\begin{equation}
 \PP(|\langle V_i,W_i\rangle|>T/2,\ \|V_i\|_\op\le H/2)
 \le2e^{-L}.
 \label{eq:lqgem-loo}
\end{equation}

The contribution of $W_i$ to its own alignment is
\[
 \langle U^*,W_i\rangle
 =\langle V_i,W_i\rangle+c\|W_i\|_F^2.
\]
Since $M\in\Ksig$, \cref{lem:sgnorm} gives
\begin{equation}
 \|W_i\|_F\le\|Z_i^\Delta\|_2^2+\|M\|_F
 \le C\sigma^2(d+L),
 \label{eq:lqgem-recordnorm}
\end{equation}
except with probability $2e^{-L}$.
In both classes, $a_L^2\ge(d+L)/2$ for $d,L\ge1$.
Since $H=C_H\sqrt{d+L}$, we have
\[
 T\ge C_T\sigma^2Ha_L
 \ge\frac{C_TC_H}{\sqrt2}\sigma^2(d+L).
\]
Thus a sufficiently large $C_T$ ensures
$\|W_i\|_F^2\le T^2$ on the event in
\eqref{eq:lqgem-recordnorm}.
Using \eqref{eq:lqgem-privacycal} and $\varepsilon\le1$ gives
\begin{equation}
 c\|W_i\|_F^2\le\frac{\varepsilon}{4T}\|W_i\|_F^2
 \le T/4.
 \label{eq:lqgem-self}
\end{equation}
The existing choice of parameters therefore controls the
self-interaction without an additional sample-size requirement.

If $\|V_i\|_\op\le H/2$,
$|\langle V_i,W_i\rangle|\le T/2$, and
$c\|W_i\|_F^2\le T/4$, then
$|\langle U^*,W_i\rangle|\le 3T/4<T$.
Combining \eqref{eq:lqgem-support}--\eqref{eq:lqgem-self}
and taking a union bound over the records therefore gives
$\E_D R_{M,D}(E_D^c)\le Cbe^{-L}$.
Together with \eqref{eq:lqgem-agreement} and
\eqref{eq:lqgem-privateclip}, this yields
\begin{equation}
 \E_D\TV(P_{M,D},R_{M,D})\le Cbe^{-L}.
 \label{eq:lqgem-tv}
\end{equation}
This is a statistical approximation; the Gaussian target
itself does not satisfy pure DP.

\paragraph{Contraction.}
By \eqref{eq:lqgem-cancellation}, \eqref{eq:lqgem-noise},
and \eqref{eq:lqgem-empirical-small}, the ideal raw estimate
has operator-norm error at most $r/16+r/16=r/8$,
except with probability $Ce^{-L}$.
Projection gives error at most $r/4$ by \cref{lem:projection}.
The private and ideal releases use the same post-processing map
$u\mapsto\Proj_{\Ksig}(M+u/\lambda)$.
The averaged conditional total variation bound therefore gives
\[
 \begin{aligned}
 \PP(\|M^+-\Sigma\|_\op>r/2)
 &\le Ce^{-L}+\E_D\TV(P_{M,D},R_{M,D})\\
 &\le Cbe^{-L}.
 \end{aligned}
\]
This proves \cref{lem:lqgem-stage}.

\section{Proofs of the Lower Bounds}
\label{sec:appendix-lower}

We first collect the information inequalities and small-ball bounds
used in the proofs. We then establish the vertical lower bounds using
Gaussian families with fixed marginal distributions, followed by the
centralized lower bounds using a sub-Gaussian mixture family.

\subsection{Information Inequalities}

\subsubsection{Information and differential privacy.}
We use the following mutual-information bound for private mechanisms
with independent inputs.
\begin{lemma}[{\citep[Lemma 29]{bun2016concentrated}}]\label{lem:DPinfo}
Let $V_1,\ldots,V_m$ be independent random variables and let $W$ be the
output of an $\frac{\varepsilon^2}{2}$-zCDP mechanism (or an
$\varepsilon$-DP mechanism) $\mathcal{M}:\mathcal{V}^m\rightarrow\mathcal{Z}$
under replacement of one record. Then
\begin{equation}\label{eq:DPinfo-app}
 I(V^m;W)\le \frac{m\varepsilon^2}{2}.
\end{equation}
\end{lemma}

\subsubsection{Conditional strong data processing inequality (CSDPI)}
The strong data processing inequality (SDPI)
\citep{polyanskiy2025information} quantifies the contraction of mutual
information along a Markov chain. For a pair $(X,Y)$ with joint law
$P_{XY}=P_XP_{Y|X}$, the strong data processing coefficient is
\begin{equation}
 \eta(P_X,P_{Y|X})\coloneqq
 \sup_{\substack{P_{U|X}:\\ U\mathbin{-}X\mathbin{-}Y,\\
                         0<I(U;X)<\infty}}
 \frac{I(U;Y)}{I(U;X)}.
\end{equation}

The conditional strong data processing inequality (CSDPI)
\citep{rahmani2025conditional} extends this framework to state-dependent
channels and is related to entropic Brascamp--Lieb-type inequalities
\citep{carlen2009subadditivity,liu2017information}. Consider the joint law
$P_{VXY}=\pi_VP_XP_{Y|X,V}$, where the channel state $V\sim\pi_V$ is
independent of the input $X\sim P_X$.

\begin{definition}[Conditional strong data processing coefficient]
For a joint distribution $P_{VXY}=\pi_VP_XP_{Y|X,V}$, define
\begin{equation}
 \eta(\pi_V,P_X,P_{Y|X,V})\coloneqq
 \sup_{\substack{P_{U|X}:\\ U\mathbin{-}X\mathbin{-}(Y,V),\\
                         0<I(U;X)<\infty}}
 \frac{I(U;Y\mid V)}{I(U;X)},
\end{equation}
where $I(U;Y\mid V)=\E_{V\sim\pi_V}[I(U;Y\mid V=v)]$.
\end{definition}

\begin{lemma}[Tensorization of CSDPI \citep{rahmani2025conditional}]\label{lem:tensorization}
Conditioned on a common state $V=v$, let the input have law
$P_X^{\otimes n}$ and let the channel have transition kernel
$P_{Y|X,V=v}^{\otimes n}$. Then
\begin{equation}
 \eta\big(\pi_V,P_X^{\otimes n},P_{Y|X,V}^{\otimes n}\big)
 =\eta(\pi_V,P_X,P_{Y|X,V}).
\end{equation}
\end{lemma}

We use the CSDPI for vector Gaussian state-dependent channels. Let
$X\sim\mathcal{N}(0,I_{d_X})$ be independent of $V$. Conditional on
$V=v$, the output $Y\in\R^{d_Y}$ is generated by
\begin{equation}\label{eqn:G-contraction}
 Y=A_vX+Z,\qquad Z\sim\mathcal{N}(0,I_{d_Y}-A_vA_v^\top),
\end{equation}
where $A_v\in\R^{d_Y\times d_X}$ satisfies
$A_vA_v^\top\preceq I_{d_Y}$, and the noise is independent of $X$
conditional on $V=v$. Thus, conditional on the state, $(X,Y)$ is
centered Gaussian with covariance
\begin{equation}\label{eqn:sdpi-cov}
 \operatorname{Cov}\begin{pmatrix}X\\Y\end{pmatrix}
 =\begin{bmatrix}I_{d_X}&A_v^\top\\A_v&I_{d_Y}\end{bmatrix}.
\end{equation}

\begin{theorem}[Information contraction over Gaussian state-dependent channels
\citep{rahmani2025conditional}]\label{thm:csdpi-gaussian}
For the channel in \eqref{eqn:G-contraction},
\begin{equation}
 \eta(\pi_V,P_X,P_{Y|X,V})
 =\big\|\E_{V\sim\pi_V}[A_V^\top A_V]\big\|_{\op}.
\end{equation}
\end{theorem}

\subsubsection{Distortion-based Fano inequality}
Let $\Theta$ take values in a parameter space $\mathbf{\Theta}$, and
let $\widehat{\mathbf{\Theta}}$ denote the reproduction space. Let
$d:\mathbf{\Theta}\times\widehat{\mathbf{\Theta}}\to[0,\infty)$ be a
nonnegative measurable distortion. Consider a joint distribution
$P_{\Theta W}=\pi_\Theta P_{W|\Theta}$, where $W$ is the observation.
The observation may be a private transcript; it need not consist of
independent records.

\begin{lemma}[Distortion-based Fano inequality \citep{xu2016information, chen2016bayes}]
\label{lem:distortion_fano}
Let $\eta>0$, and define the maximal prior probability of a {\em small ball} of radius $\eta$ 
by
\begin{equation}
 \beta(\eta)\coloneqq
 \sup_{a\in\widehat{\mathbf{\Theta}}}\PP\big(d(\Theta,a)\le\eta\big).
\end{equation}
If $\beta(\eta)\in(0,1/2]$, then for every estimator
$\widehat{\Theta}=\widehat{\Theta}(W)$,
\begin{equation}\label{eqn:fano_tail_bound}
 \PP\big(d(\Theta,\widehat{\Theta})>\eta\big)
 \ge 1-\frac{I(\Theta;W)+\log 2}{\log(1/\beta(\eta))}.
\end{equation}
\end{lemma}

The tail bound \eqref{eqn:fano_tail_bound} gives a lower bound on the
Bayes risk for every prior satisfying its small-ball condition:
\begin{align}
 \E\big[d(\Theta,\widehat{\theta}(W))\big]
 &\ge \eta\,\PP\big(d(\Theta,\widehat{\theta}(W))>\eta\big)\notag\\
 &\ge \eta\left(1-\frac{I(\Theta;W)+\log 2}
                         {\log(1/\beta(\eta))}\right).
\end{align}
Since the worst-case risk is at least the Bayes risk, for a fixed
observation channel $P_{W|\Theta}$ we obtain
\begin{equation}\label{eqn:metric-fano-method}
 \inf_{\widehat{\theta}}\sup_{\theta\in\mathbf{\Theta}}
 \E_\theta\big[d(\theta,\widehat{\theta}(W))\big]
 \ge \eta\sup_{\substack{\pi_\Theta:\\0<\beta(\eta)\le1/2}}
 \left\{1-\frac{I(\Theta;W)+\log 2}{\log(1/\beta(\eta))}\right\},
\end{equation}
where $\beta(\eta)$ is computed under the prior in the supremum.
In the private setting, we first fix an admissible protocol and then
derive an information bound uniform over all such protocols, before
taking the infimum over protocols.

\subsubsection{Small ball probability}
\paragraph{Operator-norm small-ball bound.}
Let $A$ and $B$ be independent random vectors distributed uniformly
on $\mathbb{S}^{p-1}\subset\R^p$ and $\mathbb{S}^{q-1}\subset\R^q$,
respectively. Consider $\Theta=(A,B)\sim\pi_\Theta$ and its associated
rank-one matrix $C_\Theta=AB^\top\in\R^{p\times q}$.

\begin{lemma}\label{lem:smallball}
Assume $\min\{p,q\}\ge2$ and $d=p+q$. Let $\eta\in[0,\eta_0]$, where
$\eta_0=\frac12-\frac1{2\sqrt2}$. Then
\begin{equation}\label{eq:smallball}
 \sup_{U\in\R^{p\times q}}\pi_\Theta
 \big(\|C_\Theta-U\|_{\op}\le\eta\big)
 \le \beta(\eta)\coloneqq
 \min\left\{\frac14,4\exp\left(-\frac{(d-2)(1-2\eta)^2}{2}\right)\right\}.
\end{equation}
\end{lemma}
\begin{proof}
Fix an arbitrary center $U\in\R^{p\times q}$. If the closed
operator-norm ball of radius $\eta$ around $U$ contains no realization
of $C_\Theta$, the probability is zero. Otherwise, fix
$\theta_0=(a_0,b_0)$ with $\|a_0b_0^\top-U\|_{\op}\le\eta$.
By the triangle inequality, any $(A,B)$ in the same ball satisfies
\begin{equation}\label{eqn:triangle_ineq_step}
 \|AB^\top-a_0b_0^\top\|_{\op}\le2\eta.
\end{equation}

Write $R=\langle A,a_0\rangle$ and $S=\langle B,b_0\rangle$.
The singular values of $AB^\top-a_0b_0^\top$, listing at most two
and padding with zeros if necessary, are $\sqrt{(1+R)(1-S)}$ and
$\sqrt{(1-R)(1+S)}$, as follows by writing the difference in terms of
the orthogonal pairs $A+a_0,A-a_0$ and $B+b_0,B-b_0$.
Consequently,
\[
 \|AB^\top-a_0b_0^\top\|_{\op}
 =\sqrt{(1+\max\{R,S\})(1-\min\{R,S\})}
 \ge1-\min\{|R|,|S|\}.
\]
Set $t=1-2\eta$. By independence,
\begin{equation}\label{eqn:prob_min_bound}
 \begin{aligned}
 \PP\big(\|AB^\top-a_0b_0^\top\|_{\op}\le2\eta\big)
 &\le \PP(|R|\ge t,\ |S|\ge t)\\
 &=\PP(|R|\ge t)\PP(|S|\ge t).
 \end{aligned}
\end{equation}

For $0<\eta\le\eta_0$, we have $1/\sqrt2\le t<1$.
By rotational invariance, $R$ and $S$ have the laws of the first
coordinates of uniform spherical directions in dimensions $p$ and
$q$, respectively. Since $p,q\ge2$, \cref{le:first-coordinate}
bounds each absolute-coordinate tail at $t$ by
$\min\{1/2,2\exp(-(k-1)t^2/2)\}$, with $k=p$ or $k=q$.
Thus the right-hand side of \eqref{eqn:prob_min_bound} is at most $1/4$.
Using the exponential bounds also gives
\[
 \PP(|R|\ge t)\PP(|S|\ge t)
 \le 4\exp\left(-\frac{(d-2)t^2}{2}\right).
\]
For $\eta=0$, both spherical directions have non-atomic laws,
so the right-hand side of \eqref{eqn:prob_min_bound} with $t=1$ is zero.
These bounds prove the lemma.
\end{proof}

\paragraph{Frobenius-norm small-ball bound.}
Equip $\R^{p\times q}$ with Lebesgue measure and define
\[
 K_{p,q}=\{A\in\R^{p\times q}:\|A\|_{\op}\le1\},
 \qquad
 B_{\mathrm F}(\eta)=\{A\in\R^{p\times q}:\|A\|_{\mathrm F}\le\eta\}.
\]
Suppose $\Theta$ is uniformly distributed on $K_{p,q}$. For $\eta>0$,
set
\[
 \beta_{p,q}(\eta)=\sup_{U\in\R^{p\times q}}
 \PP\big(\|\Theta-U\|_{\mathrm F}\le\eta\big).
\]

\begin{proposition}
Let $\eta\in(0,\sqrt{\min\{p,q\}})$. Then
\begin{equation}\label{eq:simple-bound}
 \beta_{p,q}(\eta)\le
 \min\left\{1,\left(\frac{\sqrt{2e}\,\eta}{\sqrt{\min\{p,q\}}}\right)^{pq}\right\}.
\end{equation}
The supremum defining $\beta_{p,q}(\eta)$ is attained at $U=0$.
Moreover, $\beta_{p,q}(\eta)=1$ when $\eta\ge\sqrt{\min\{p,q\}}$.
\end{proposition}
\begin{proof}
We first show that the supremum is attained at zero. For nonempty
compact sets $A,B\subseteq\R^n$, the Brunn--Minkowski inequality gives
\[
 \vol\left(\frac{A+B}{2}\right)^{1/n}
 \ge\frac{\vol(A)^{1/n}+\vol(B)^{1/n}}{2}.
\]
Consequently, if $K,L\subseteq\R^n$ are convex bodies symmetric
about the origin, then
\begin{equation}\label{eq:centering}
 \vol\big(K\cap(u+L)\big)\le\vol(K\cap L)
 \qquad\text{for every }u\in\R^n.
\end{equation}
Indeed, let $A_u=K\cap(u+L)$. Symmetry gives $A_{-u}=-A_u$, and
convexity implies
\[
 \frac{A_u+A_{-u}}{2}\subseteq K\cap L.
\]
Applying Brunn--Minkowski proves \eqref{eq:centering} whenever $A_u$
is nonempty; otherwise the conclusion is immediate.

By uniformity,
\[
 \PP\big(\|\Theta-U\|_{\mathrm F}\le\eta\big)
 =\frac{\vol\big(K_{p,q}\cap(U+B_{\mathrm F}(\eta))\big)}{\vol(K_{p,q})}.
\]
Applying \eqref{eq:centering} shows that this probability is maximized
at $U=0$. Since every $A\in K_{p,q}$ satisfies
$\|A\|_{\mathrm F}\le\sqrt{\min\{p,q\}}$, the probability equals one
when the radius is at least $\sqrt{\min\{p,q\}}$.

For the volume ratio,
\[
 \beta_{p,q}(\eta)\le
 \min\left\{1,\frac{\vol(B_{\mathrm F}(\eta))}{\vol(K_{p,q})}\right\}.
\]
The Frobenius ball has volume
\[
 \vol(B_{\mathrm F}(\eta))
 =\frac{\pi^{pq/2}\eta^{pq}}{\Gamma(pq/2+1)}.
\]
The exact volume of the real rectangular operator-norm unit ball
is given by Juhos, Kabluchko, and Prochno
\cite[Theorem~A]{juhos2024asymptotic}. Writing $r=\min\{p,q\}$ and
$s=\max\{p,q\}$,
\[
 \vol(K_{p,q})=\pi^{pq/2}\prod_{j=1}^{r}
 \frac{\Gamma((j+1)/2)}{\Gamma((s+j+1)/2)}.
\]
Thus the volume ratio gives the sharper bound
\[
 \beta_{p,q}(\eta)\le
 \min\left\{1,\eta^{pq}\left(\frac{1}{\Gamma(pq/2+1)}
 \prod_{j=1}^{r}\frac{\Gamma((s+j+1)/2)}{\Gamma((j+1)/2)}\right)\right\}.
\]
For the simpler bound \eqref{eq:simple-bound}, the recurrence and
log-convexity of $\Gamma$ give, for $1\le j\le r\le s$,
\[
 \frac{\Gamma((s+j+1)/2)}{\Gamma((j+1)/2)}\le s^{s/2}.
\]
Indeed, if $s=2k$, the ratio is a product of $k$ factors, each at
most $s$. If $s=2k+1$, log-convexity bounds the ratio by the geometric
mean of the products with $k$ and $k+1$ factors, again each at most
$s$. Using also
\[
 \Gamma(pq/2+1)\ge\left(\frac{pq}{2e}\right)^{pq/2}
\]
and $pq=rs$ proves the stated bound.
\end{proof}

\paragraph{Nonprivate sampling lower bounds.}
For $d\ge2$, the nonprivate minimax expected errors over $\G$ are
lower bounded by
\[
 c\sigma^2\left(\sqrt{\frac{d}{m}}\wedge1\right),
 \qquad
 c\sigma^2\left(\frac{d}{\sqrt m}\wedge\sqrt d\right)
\]
in operator and Frobenius norms, respectively. The non-private operator norm is folklore, while the Frobenius norm was obtained in
\citep[Appendix~E.1.2]{rahmani2025conditional} and indirectly in \citep{ashtiani2020near}.
\subsection{Vertically Partitioned Covariance Estimation}

We prove \cref{thm:lower,thm:lower-fr}. Throughout, $p,q,m\ge1$,
$d=p+q$, $\sigma>0$, and $0<\varepsilon_X,\varepsilon_Y\le1$.
Since pure DP implies zCDP at the corresponding budgets, it suffices to consider local messages
that are $(\varepsilon_X^2/2)$-zCDP and $(\varepsilon_Y^2/2)$-zCDP.
Fix an admissible noninteractive protocol. 
Let $\Pi=(T_X,T_Y)$ be the transcript.

\subsubsection{Operator-norm lower bound.}
We first assume $\min\{p,q\}\ge2$. The remaining case follows from the
Frobenius-norm proof below. Let $A$ and $B$ be independent uniform unit vectors in $\R^p$ and
$\R^q$, respectively, and let $\Theta=(A,B)\sim\pi_\Theta$. For each
$\theta=(a,b)$, consider the centered Gaussian distribution
$P_{XY}^{(\theta)}\in\G\subseteq\F$ with covariance
\begin{equation}\label{eq:hardfamily-2}
 \Sigma^{(\theta)}=\frac{\sigma^2}{2}
 \begin{bmatrix}I_p&\delta ab^\top\\\delta ba^\top&I_q\end{bmatrix},
\end{equation}
where $0<\delta\le1/2$. Since $\|ab^\top\|_{\op}=1$, we have
$0\prec\Sigma^{(\theta)}\preceq\sigma^2 I_d$.

Conditioned on $\Theta=\theta$, the records
$Z^m=(X_i,Y_i)_{i=1}^m$ have law $(P_{XY}^{(\theta)})^{\otimes m}$.
Each marginal law is fixed:
$X^m\sim\mathcal{N}(0,\frac{\sigma^2}{2}I_p)^{\otimes m}$ and
$Y^m\sim\mathcal{N}(0,\frac{\sigma^2}{2}I_q)^{\otimes m}$.
Thus $X^m$ and $Y^m$ are each marginally independent of $\Theta$.
For an estimator $\widehat\Sigma(\Pi)$, we have
\[
 \|\widehat\Sigma-\Sigma^{(\theta)}\|_{\op}
 \ge\left\|\widehat\Sigma_{XY}-\frac{\sigma^2\delta}{2}ab^\top\right\|_{\op}.
\]
Thus our problem is reduced to finding a minimax lower bound for the cross-covariance matrix.
For the fixed protocol and estimator, \cref{lem:distortion_fano}
with this cross-block loss gives
\begin{equation}\label{eqn:fano-lower-LB}
 \sup_{\theta\in\mathbb S^{p-1}\times\mathbb S^{q-1}}
 \E_\theta\left\|\widehat\Sigma_{XY}-\frac{\sigma^2\delta}{2}ab^\top\right\|_{\op}
 \ge\eta\left(1-\frac{I(\Theta;\Pi)+\log2}{\log(1/\beta(\eta))}\right),
\end{equation}
where
\[
 \beta(\eta)=\sup_{U\in\R^{p\times q}}
 \PP\left(\left\|\frac{\sigma^2\delta}{2}AB^\top-U\right\|_{\op}\le\eta\right).
\]
We apply this bound for radii with $0<\beta(\eta)\le1/2$.

The fixed marginals imply that each local message is independent of
$\Theta$ for a fixed seed. The mutual-information chain rule gives
\begin{align}\label{eqn:MI-to-conditional}
 I(\Theta;T_X,T_Y)
 &=I(\Theta;T_Y|T_X)\le I(\Theta,T_X;T_Y)\notag\\
 &= I(T_X;T_Y\mid\Theta)\le I(T_X;Y^m\mid\Theta).
\end{align}
 After normalizing both marginal vectors
by $\sqrt2/\sigma$, the conditional Gaussian channel from $X$ to $Y$ has
matrix $A_\theta=\delta ba^\top$.  The Gaussian CSDPI (\cref{thm:csdpi-gaussian}) and tensorization property  of CSDPI (\cref{lem:tensorization}) yield

\[
 I(T_X;Y^m\mid\Theta)
 \le\big\|\E_\Theta[\delta^2(AB^\top)(BA^\top)]\big\|_{\op}
       I(X^m;T_X).
\]
Observe $\E[AA^\top]=I_p/p$ and $\|B\|_2=1$, hence
\[
 \E[\delta^2 A(B^\top B)A^\top]=\frac{\delta^2}{p}I_p.
\]
Combining this with \cref{lem:DPinfo} gives
$$I(\Theta;T_X,T_Y)\le m\delta^2\varepsilon_X^2/(2p).$$  Reversing the roles of $X$ and $Y$ gives the symmetric bound. In summary, we have
\begin{equation}\label{eqn:MI_upper_bound}
 I(\Theta;\Pi)=I(\Theta;T_X,T_Y)
 \le\frac{m\delta^2}{2}
     \min\left\{\frac{\varepsilon_X^2}{p},\frac{\varepsilon_Y^2}{q}\right\}.
\end{equation}

To bound the small-ball probability, rescale to obtain
\[
 \PP\left(\left\|\frac{\sigma^2\delta}{2}AB^\top-U\right\|_{\op}\le\eta\right)
 =\PP\left(\left\|AB^\top-\frac{2U}{\sigma^2\delta}\right\|_{\op}
             \le\frac{2\eta}{\sigma^2\delta}\right).
\]
Take $\eta=\frac{\sigma^2\delta}{2}\eta_0$, with the
constant $\eta_0$ from \cref{lem:smallball}. Then
\begin{equation}\label{eqn:smallball_log_bound}
 \log(1/\beta(\eta))\ge L_d
 \coloneqq\max\left\{2\log2,\frac{d-2}{4}-\log4\right\}.
\end{equation}
Set $a_{\mathrm{priv}}=\min\{\varepsilon_X^2/p,\varepsilon_Y^2/q\}$ and choose
\[
 \delta^2=\min\left\{\frac14,\frac{L_d}{2ma_{\mathrm{priv}}}\right\}.
\]
By \eqref{eqn:MI_upper_bound}, the mutual information is at most
$L_d/4$. Since $L_d\ge2\log2$, the parenthesis in
\eqref{eqn:fano-lower-LB} is at least $1/4$. Also $L_d\ge c d$ for a
universal constant $c>0$.

The bound holds uniformly over admissible protocols
and estimators. Taking their infimum gives
\begin{equation}\label{eqn:fano-lower-LB-final}
 \inf_{T_X,T_Y,\widehat\Sigma_{XY}}
 \sup_{\theta\in\mathbb S^{p-1}\times\mathbb S^{q-1}}
 \E_\theta\left\|\widehat\Sigma_{XY}-\frac{\sigma^2\delta}{2}ab^\top\right\|_{\op}
 \ge c\sigma^2\left(\sqrt{\frac{d}{ma_{\mathrm{priv}}}}\wedge1\right).
\end{equation}
Since $1/a_{\mathrm{priv}}=\max\{p/\varepsilon_X^2,q/\varepsilon_Y^2\}$, combining
this bound with the nonprivate sampling lower bound proves
\cref{thm:lower} when $\min\{p,q\}\ge2$.

\subsubsection{Frobenius-norm lower bound.}
Let $\Theta$ be uniform on $K_{p,q}$. For each realization
$\theta\in K_{p,q}$, consider the centered Gaussian distribution
$P_{XY}^{(\theta)}\in\G\subseteq\F$ with covariance
\begin{equation}\label{eq:hardfamily-fr}
 \Sigma^{(\theta)}=\frac{\sigma^2}{2}
 \begin{bmatrix}I_p&\delta\theta\\\delta\theta^\top&I_q\end{bmatrix},
\end{equation}
where $0<\delta\le1/2$. Since $\|\theta\|_{\op}\le1$, we again have
$0\prec\Sigma^{(\theta)}\preceq\sigma^2 I_d$. The data are
conditionally i.i.d. given $\Theta$, and the two marginal laws are
fixed as in the operator-norm proof.

For the symmetric covariance estimators in the model, the loss
satisfies
\[
 \|\widehat\Sigma-\Sigma^{(\theta)}\|_{\mathrm F}
 \ge\sqrt2\left\|\widehat\Sigma_{XY}-\frac{\sigma^2\delta}{2}\theta\right\|_{\mathrm F}.
\]
Let $r=\min\{p,q\}$ and define
\[
 \beta(\eta)=\sup_{U\in\R^{p\times q}}
 \PP\left(\left\|\frac{\sigma^2\delta}{2}\Theta-U\right\|_{\mathrm F}\le\eta\right).
\]
For the fixed protocol and estimator, \cref{lem:distortion_fano} gives,
whenever $\beta(\eta)\in(0,1/2]$,
\begin{equation}\label{eqn:fano-lower-LB-fr}
 \sup_{\theta\in K_{p,q}}
 \E_\theta\left\|\widehat\Sigma_{XY}-\frac{\sigma^2\delta}{2}\theta\right\|_{\mathrm F}
 \ge\eta\left(1-\frac{I(\Theta;\Pi)+\log2}{\log(1/\beta(\eta))}\right).
\end{equation}

As in the proof of operator case, we have
give $I(\Theta;T_X,T_Y)\le I(T_X;Y^m\mid\Theta)$. After rescaling
both marginals to identity covariance, the conditional channel from
$X$ to $Y$ has matrix $\delta\Theta^\top$. Applying the Gaussian
CSDPI to the full-data channel gives
\[
 I(T_X;Y^m\mid\Theta)
 \le\delta^2\|\E[\Theta\Theta^\top]\|_{\op}I(T_X;X^m).
\]
By invariance of the uniform law on $K_{p,q}$ under left and right
orthogonal multiplication,
\[
 \E[\Theta\Theta^\top]
 =\frac{\E\|\Theta\|_{\mathrm F}^2}{p}I_p\preceq\frac{r}{p}I_p,
 \qquad
 \E[\Theta^\top\Theta]\preceq\frac{r}{q}I_q.
\]
Here $\|\Theta\|_{\mathrm F}^2\le r\|\Theta\|
_\op\le r$ on $K_{p,q}$. Applying
\cref{lem:DPinfo} and exchanging the parties yield
\begin{equation}\label{eqn:MI_upper_bound-fr}
 I(\Theta;\Pi)\le\frac{mr\delta^2}{2}
 \min\left\{\frac{\varepsilon_X^2}{p},\frac{\varepsilon_Y^2}{q}\right\}.
\end{equation}

For $\eta_0=2\eta/(\sigma^2\delta)$, rescaling and
\eqref{eq:simple-bound} give
\begin{equation}\label{eq:s-f-same-reason}
 \beta(\eta)=\beta_{p,q}(\eta_0)
 \le\min\left\{1,\left(\frac{\sqrt{2e}\,\eta_0}{\sqrt r}\right)^{pq}\right\}.
\end{equation}
Taking $\eta=\sigma^2\delta\sqrt r/(32\sqrt{2e})$ yields
\begin{equation}\label{eqn:smallball_log_bound-fr}
 \log(1/\beta(\eta))\ge pq\log16.
\end{equation}
Set $a_{\mathrm{priv}}=\min\{\varepsilon_X^2/p,\varepsilon_Y^2/q\}$ and choose
$\delta^2=\min\{1/4,pq/(mra_{\mathrm{priv}})\}$. Then
\eqref{eqn:MI_upper_bound-fr} gives $I(\Theta;\Pi)\le pq/2$.
Together with \eqref{eqn:smallball_log_bound-fr}, this makes the
parenthesis in \eqref{eqn:fano-lower-LB-fr} at least $1/2$.
The blockwise loss bound and the uniformity of the argument over
admissible protocols give
\begin{equation}\label{eqn:fano-lower-LB-final-fr}
 \inf_{T_X,T_Y,\widehat\Sigma}\sup_{\theta\in K_{p,q}}
 \E_\theta\|\widehat\Sigma-\Sigma^{(\theta)}\|_{\mathrm F}
 \ge c\sigma^2\left(\sqrt{\frac{pq}{ma_{\mathrm{priv}}}}\wedge\sqrt r\right).
\end{equation}
Since $pq=r\max\{p,q\}$ and $d\le2\max\{p,q\}$, this gives the
privacy term in \cref{thm:lower-fr}. Combining it with the nonprivate
sampling term $c\sigma^2(d/\sqrt m\wedge\sqrt d)$, recalled above,
completes the proof. The maximum of the two lower bounds is at least
half their sum.
\subsubsection{Completion of the operator norm lower bound}
It remains to prove \cref{thm:lower} when $r=1$. In this case every
$p\times q$ matrix has equal operator and Frobenius norms. By block
extraction and \eqref{eqn:fano-lower-LB-fr}, with the same choices of
$\eta$ and $\delta$ as above,
\[
 \sup_{\theta\in K_{p,q}}
 \E_\theta\|\widehat\Sigma-\Sigma^{(\theta)}\|_{\op}
 \ge c\sigma^2\left(\sqrt{\frac{pq}{ma_{\mathrm{priv}}}}\wedge1\right).
\]
Since $pq=d-1\ge d/2$ when $r=1$, this gives the required privacy
lower bound. Combining it with the nonprivate sampling lower bound
proves \cref{thm:lower} for the remaining case.


\subsection{Centralized Covariance Estimation}

We prove \cref{Thm:central-pure-minimax} for $d\ge2$, $m\ge1$,
$\sigma>0$, and $\varepsilon>0$. Let
$p'=\lfloor d/2\rfloor$, $q'=\lceil d/2\rceil$, $r'=\min\{p',q'\}$,
where $d\ge2$, and take $\Theta$ uniformly distributed on $K_{p',q'}$.
Let $\tau\in(0,1]$ be a parameter to be chosen below. For each
$\theta\in K_{p',q'}$, define
\begin{equation}\label{eq:hardfamily-fr-central}
 \Gamma^{(\theta)}=\frac{\sigma^2}{2}
 \begin{bmatrix}I_{p'}&\theta\\\theta^\top&I_{q'}\end{bmatrix}.
\end{equation}
Consider the mixture of a point mass at zero and a centered Gaussian,
\begin{equation}\label{eq:mixed-g}
 P_Z^{(\theta)}=(1-\tau)\delta_{\{Z=0\}}+\tau N(0,\Gamma^{(\theta)}).
\end{equation}
Since $0\preceq\Gamma^{(\theta)}\preceq\sigma^2 I_d$, for every unit
vector $v$ and $t\in\R$ the directional moment generating function is
bounded by
\[
 (1-\tau)+\tau\exp\left(\frac{t^2v^\top\Gamma^{(\theta)}v}{2}\right)
 \le\exp(t^2\sigma^2/2).
\]
Thus the mixture belongs to $\F$ and has covariance
$\Sigma^{(\theta)}=\tau\Gamma^{(\theta)}$. Conditioned on
$\Theta=\theta$, the observations $Z^m$ are i.i.d. from
$P_Z^{(\theta)}$. Equivalently, write $Z_i=B_iG_i$, where
$B^m\sim\mathrm{Ber}(\tau)^{\otimes m}$ is independent of $\Theta$, and
conditional on $\Theta=\theta$, $G^m\sim N(0,\Gamma^{(\theta)})^{\otimes m}$
is independent of $B^m$.

Fix an arbitrary $\varepsilon$-DP estimator $\widehat\Sigma(Z^m)$.
We may assume it is symmetric, since symmetrization is post-processing
and does not increase either norm loss against a symmetric covariance.
The Frobenius error satisfies
\[
 \|\widehat\Sigma-\Sigma^{(\theta)}\|_{\mathrm F}
 \ge\sqrt2\left\|\widehat\Sigma_{XY}-\frac{\tau\sigma^2}{2}\theta\right\|_{\mathrm F}.
\]
We apply \cref{lem:distortion_fano} to the cross-block loss
$d(\theta,\widehat\Sigma_{XY})=\|\widehat\Sigma_{XY}-\frac{\tau\sigma^2}{2}\theta\|_{\mathrm F}$.
For the fixed estimator and a radius satisfying $0<\beta(\eta)\le1/2$,
\begin{equation}\label{eqn:fano-lower-LB-fr-central}
 \sup_{\theta\in K_{p',q'}}
 \E_\theta\left\|\widehat\Sigma_{XY}-\frac{\tau\sigma^2}{2}\theta\right\|_{\mathrm F}
 \ge\eta\left(1-\frac{I(\Theta;\widehat\Sigma)+\log2}{\log(1/\beta(\eta))}\right).
\end{equation}
The small-ball probability is
\[
 \beta(\eta)=\sup_{U\in\R^{p'\times q'}}
 \PP\left(\left\|\frac{\tau\sigma^2}{2}\Theta-U\right\|_{\mathrm F}\le\eta\right).
\]
Rescaling as in \eqref{eq:s-f-same-reason} and applying
\eqref{eq:simple-bound}, we obtain
\[
 \beta(\eta)=\beta_{p',q'}\left(\frac{2\eta}{\tau\sigma^2}\right)
 \le\min\left\{1,\left(\frac{\sqrt{2e}\,2\eta}
                              {\tau\sigma^2\sqrt{r'}}\right)^{p'q'}\right\}.
\]

The mutual information is bounded by
\begin{align}
 I(\Theta;\widehat\Sigma)
 &\le I(\Theta;\widehat\Sigma,B^m)\label{eqn:cent-mi-0}\\
 &=I(\Theta;\widehat\Sigma\mid B^m)\label{eqn:cent-mi-1}\\
 &\le I(Z^m;\widehat\Sigma\mid B^m)\label{eqn:cent-mi-2}\\
 &\le\E_{B^m}[\omega(B^m)\varepsilon]\label{eqn:cent-mi-3}\\
 &=m\tau\varepsilon,\label{eqn:cent-mi-4}
\end{align}
where $\omega(b^m)$ denotes the Hamming weight of $b^m$.
Equality~\eqref{eqn:cent-mi-1} follows from the independence of
$\Theta$ and $B^m$. Inequality~\eqref{eqn:cent-mi-2} follows from
conditional data processing, since
$\Theta\mathbin{-}Z^m\mathbin{-}\widehat\Sigma$ is a Markov chain
conditional on $B^m$.

To establish \eqref{eqn:cent-mi-3}, let $K(\cdot\mid z^m)$ denote the
law of the mechanism's output on input $z^m$. Then
\begin{align}
 I(Z^m;\widehat\Sigma\mid B^m)
 &\le\E_{B^m,Z^m}\left[
 \KL\big(K(\cdot\mid Z^m)\,\|\,K(\cdot\mid0^m)\big)\right]\\
 &\le\E_{B^m}[\omega(B^m)\varepsilon].
\end{align}
The first inequality uses the general bound
\[
 I(A;Y\mid C)\le\E_{A,C}\left[
 \KL\big(P_{Y|A,C}\,\|\,Q_{Y|C}\big)\right],
\]
valid for any reference conditional distribution $Q_{Y|C}$.
The second inequality follows from group privacy: conditional on
$B^m=b^m$, the datasets $Z^m$ and $0^m$ differ in at most
$\omega(b^m)$ records. Finally, $\E[\omega(B^m)]=m\tau$ yields
\eqref{eqn:cent-mi-4}.

Set
\[
 \eta=\frac{\tau\sigma^2\sqrt{r'}}{32\sqrt{2e}},
 \qquad\tau=\min\left\{1,\frac{p'q'}{2m\varepsilon}\right\}.
\]
Then $\beta(\eta)\le16^{-p'q'}$ and
$I(\Theta;\widehat\Sigma)\le p'q'/2$, so the parenthesis in
\eqref{eqn:fano-lower-LB-fr-central} is at least $1/2$ for all
$p'q'\ge1$. Since $r'\asymp d$ and $p'q'\asymp d^2$, taking the
infimum over admissible estimators gives
\begin{equation}\label{eqn:fano-lower-LB-fr-central-f}
 \inf_{\widehat\Sigma_{XY}}\sup_{\theta\in K_{p',q'}}
 \E_\theta\left\|\widehat\Sigma_{XY}-\frac{\tau\sigma^2}{2}\theta\right\|_{\mathrm F}
 \ge c\sigma^2\min\left\{\frac{d^{5/2}}{m\varepsilon},\sqrt d\right\},
\end{equation}
where the infimum ranges over cross-block estimates induced by
$\varepsilon$-DP covariance estimators. Using
$\|A\|_{\op}\ge\|A\|_{\mathrm F}/\sqrt d$ for the cross-block matrix,
we also obtain
\begin{equation}\label{eqn:fano-lower-LB-fr-central-op}
 \inf_{\widehat\Sigma_{XY}}\sup_{\theta\in K_{p',q'}}
 \E_\theta\left\|\widehat\Sigma_{XY}-\frac{\tau\sigma^2}{2}\theta\right\|_{\op}
 \ge c\sigma^2\min\left\{\frac{d^2}{m\varepsilon},1\right\}.
\end{equation}
Block extraction transfers these bounds to the full covariance loss.
The nonprivate sampling bounds recalled above also apply to $\F$.
Taking the maximum of the sampling and privacy bounds, and using
$\max\{x\wedge s,y\wedge s\}\ge\frac12((x+y)\wedge s)$ for
$x,y,s\ge0$, proves both inequalities in \cref{Thm:central-pure-minimax}.

\end{document}